\PassOptionsToPackage{preprint}{icml2027}
\documentclass{article}
\usepackage{microtype}
\usepackage{graphicx,float}
\usepackage{booktabs,tabularx}
\usepackage{tikz}
\usepackage{amsmath,amssymb,amsthm,bm}
\usepackage{hyperref}
\usepackage{bookmark}
\usepackage{enumitem}
\usepackage{bbm}
\hypersetup{bookmarksnumbered=true}
\let\papercontentsline\addcontentsline

\newcommand{\Ind}{\operatorname{Ind}}
\newcommand{\im}{\operatorname{im}}
\IfFileExists{icml2027.sty}{\usepackage{icml2027}\newcommand{\venueBst}{icml2027}}{\IfFileExists{icml2026.sty}{\usepackage{icml2026}\newcommand{\venueBst}{icml2026}}{\usepackage{icml2025}\newcommand{\venueBst}{icml2025}}}
\usepackage{titlesec}
\titlespacing*{\paragraph}{0pt}{0pt}{1em}
\let\addcontentsline\papercontentsline
\newtheorem{theorem}{Theorem}
\newtheorem{proposition}[theorem]{Proposition}
\newtheorem{corollary}{Corollary}

\newtheorem{assumption}{Assumption}
\newenvironment{restatedtheorem}[1]{\begin{trivlist}\item[\hskip\labelsep\bfseries Theorem~#1.]\itshape}{\end{trivlist}}
\theoremstyle{definition}
\newtheorem{example}{Example}
\newtheorem{examplepart}{Example}[example]
\newenvironment{examplefirst}[1][]{%
  \stepcounter{example}\begin{examplepart}[#1]%
}{\end{examplepart}}
\newenvironment{examplecontinued}{%
  \begin{examplepart}[continued]%
  \parfillskip=0pt plus .25\linewidth\relax
}{\end{examplepart}}

\theoremstyle{plain}
\newcommand{\R}{\mathbb{R}}

\newcommand{\rank}{\operatorname{rank}}
\newcommand{\Stab}{\operatorname{Stab}}
\newcommand{\mat}[1]{\mathbf{#1}}
\renewcommand{\vec}[1]{\bm{#1}}
\newcommand{\fn}[1]{\mathsf{#1}}
\newcommand{\namedset}[1]{\mathcal{#1}}
\newcommand{\rin}{\rho_{\mathrm{in}}}
\newcommand{\rout}{\rho_{\mathrm{out}}}
\newcommand{\phin}{\rho_{\mathrm{in}}^{\mathrm{aff}}}
\newcommand{\phout}{\rho_{\mathrm{out}}^{\mathrm{aff}}}
\newcommand{\suppM}{\namedset{M}}

\icmltitlerunning{Equivariance and Minimum Head Counts in Looped Self-Attention}
\makeatletter
\g@addto@macro\normalsize{%
  \setlength\abovedisplayskip{3.5pt plus 1pt minus 1.5pt}%
  \setlength\belowdisplayskip{3.5pt plus 1pt minus 1.5pt}%
  \setlength\abovedisplayshortskip{2pt plus 1pt minus 1pt}%
  \setlength\belowdisplayshortskip{2pt plus 1pt minus 1pt}%
}
\renewcommand\paragraph{\@startsection{paragraph}{4}{\z@}{0.35ex plus 0.15ex minus 0.1ex}{-1em}{\normalsize\bf}}

\makeatletter
\renewenvironment{proof}[1][\proofname]{\par
  \pushQED{\qed}%
  \normalfont \topsep0pt\relax 
  \trivlist
  \item[\hskip\labelsep
        \itshape
    #1\@addpunct{.}]\ignorespaces
}{%
  \popQED\endtrivlist\@endpefalse
}
\makeatother

\begin{document}
\addtocontents{toc}{\protect\setcounter{tocdepth}{-1}}
\twocolumn[
\icmltitle{Equivariance and Minimum Head Counts in Looped Self-Attention}
\begin{icmlauthorlist}
\icmlauthor{Yihang Chen}{ucla-cs}
\icmlauthor{Jiahe Wang}{ucla-math}
\end{icmlauthorlist}
\icmlaffiliation{ucla-cs}{Department of Computer Science, University of California, Los Angeles}
\icmlaffiliation{ucla-math}{Department of Mathematics, University of California, Los Angeles}
\icmlcorrespondingauthor{Yihang Chen}{yhangchen@cs.ucla.edu}
\icmlkeywords{self-attention, equivariance, recurrent depth, weight sharing, minimum head count, identifiability, biases}
\vskip 0.3in
]
% The venue notice has no footnote mark to link back to.
\begingroup
\let\noticefootnotetext\footnotetext
\renewcommand{\footnotetext}[1]{\noticefootnotetext[0]{\raggedright #1}}
\printAffiliationsAndNotice{}
\endgroup

\begin{abstract}
Self-attention is \emph{equivariant} under a symmetry
group if transforming the input by any group element induces
the corresponding transformation of the output.
We study equivariance in \emph{looped self-attention},
in which the same layer is applied repeatedly. We prove
an identification theorem showing that the endpoint function uniquely determines
the accumulated drift (the map on constant sequences) and
the effective layer, even when the depth is unknown.
If the drift is invertible and the layer satisfies a
non-degenerate image condition, the endpoint also determines
the depth and the normalized stages.
We use this identification result to characterize looped
equivariance.
For finite groups, we derive a depth-dependent lower bound
on the number of \emph{real-analytic equivariant families}
needed to cover all realizable equivariant looped self-attention functions.
Moreover, we investigate the notion of \emph{minimum head count}, defined as the minimum number of attention heads required to realize a given function at a fixed value width, for both general and equivariant self-attention in the single layer and looped settings.
We use experiments to validate our theoretical predictions for equivariance and minimum head counts. Code and Lean formalizations are available at
\url{https://github.com/yhangchen/looped-equivariance}.
\end{abstract}

\section{Introduction}\label{sec:intro}

Consider a sequence of $n$ tokens. Each token is a feature
vector whose coordinates we call \emph{channels}.
A \emph{channel action} of a symmetry group $\namedset G$
assigns each group element a linear transformation of the
channel space that acts in the same way on each of the
$n$ tokens.
A self-attention map is \emph{equivariant} if transforming
the input by any group element induces the corresponding
transformation of the output.

For single-layer softmax self-attention,
\citet{ong2026inherent} showed that, with at least three
tokens, the function realized by a bias-free layer uniquely
determines its \emph{canonical table}. This table records,
for each query--key score matrix, the sum of the
output--value matrices of all heads sharing that score.
They used this identification result to characterize
single-layer equivariance.
More generally, \citet{shahverdi2026identifiable} studied
the relationship between end-to-end and layerwise
equivariance in deep neural networks under identifiability
assumptions.

In this paper, we study identifiability and characterize
equivariance in \emph{looped self-attention}, in which the
same softmax self-attention layer $\fn B$ is applied
repeatedly with shared weights. After $r$ calls, we obtain
the \emph{endpoint function} $\fn F_r=\fn B^{\circ r}$.
Looped Transformers have attracted growing interest as a
way to increase depth without adding parameters
\citep{dehghani2019universal,giannou2023looped,fan2025looped,geiping2025scaling}.

\emph{If $\fn F_r$ is $\namedset G$-equivariant for $r>1$,
we ask
what properties the shared layer $\fn B$ must satisfy. }

In particular, $\fn B$ need not be $\namedset G$-equivariant.
Consider one token representing an image patch whose four channels
record responses to arrows pointing $(\uparrow,\rightarrow,\downarrow,\leftarrow)$.
A clockwise $90^\circ$ rotation shifts these to
$(\leftarrow,\uparrow,\rightarrow,\downarrow)$, and equivariance
requires the output channels to be permuted in the same way as the
input channels. In our vision experiments (Section~\ref{sec:exp-vision}),
we construct an analogous two-call loop in which each call applies a
reflection, like swapping the first and third channels here. We design the shared layer so that, on the reflected channels, a clockwise input rotation appears counterclockwise after one call and clockwise again after two. Hence, the loop is rotation-equivariant even though a single call is not.

To characterize the equivariance of $\fn F_r$, we study
how the channel action changes from one call of $\fn B$ to the next. The key is to examine constant sequences.
If all tokens equal $\vec x$, a bias-free layer $\fn B$
maps each to $\mat V\vec x$, where $\mat V$ is the linear
\emph{drift}. After $t$ calls, each token equals
$\mat V^t\vec x$.
When $\mat V$ is invertible, $\rho_t(g)=\mat V^t\rin(g)\mat V^{-t}$
defines the unique \emph{channel action} on the state after
call~$t$ for which the first $t$ calls are
$(\rin,\rho_t)$-equivariant on constant sequences.
We call the sequence of actions
$\rin=\rho_0\to\rho_1\to\cdots\to\rho_r$
\emph{symmetry transport}. Under the hypotheses of
Theorem~\ref{thm:loop}, our identification theorem shows that
$\fn F_r$ is $(\rin,\rout)$-equivariant if and only if
$\rho_r=\rout$ and each call respects this transport on all
token sequences, including nonconstant ones.

\paragraph{Our contributions.}
For sequences of at least three tokens, we study looped
softmax self-attention.
\begin{itemize}[nosep,leftmargin=*]\setlength{\itemsep}{2pt}\setlength{\parskip}{0pt}
 \item \textbf{Identification and equivariance.}
 The endpoint determines the accumulated drift $\mat V^r$
 and the canonical table of the effective layer
 $\fn B_{\mathrm{eff}}=\mat V^{r-1}\fn B$ even when $r$ is unknown.
 If $\mat V$ is invertible and Assumption~\ref{assump:image}
 holds, it also determines the depth $r$ and the canonical
 tables of the normalized stages in order. We then prove
 the equivariance criterion above (Section~\ref{sec:character}).

 \item \textbf{Architecture coverage.}
 We prove a depth-dependent lower bound
 on the number of real-analytic equivariant families
 needed to cover all realizable equivariant looped
 self-attention functions at fixed head count and width on finite groups.
 For the specific action of independent coordinate sign
 changes, we obtain the exact count for regular endpoints
 at full width (Section~\ref{sec:architecture-cover}).

 \item \textbf{Minimum head counts.}
 The \emph{minimum head count} is the smallest number of heads
 needed to realize a given function at a fixed value width.
 For a fixed function with invertible drift, the ranks of the
 aggregate output--value matrices determine the minimum head count.
 We then let the function vary and determine the minimum head count
 for an equivariant single layer with invertible drift and one
 prescribed score orbit. Moreover, we show that when the
 endpoint may vary, the orbit of a required score and hence
 the minimum head count can grow
 exponentially with loop depth (Section~\ref{sec:theory}).
\end{itemize}

\paragraph{Experiments.}
We recover the normalized layer from endpoint evaluations.
On Outex, we test symmetry transport and OV balance in frozen
attention layers and in models trained end to end. On
synthetic data, we test the predicted minimum head counts
for fixed functions and the exponential growth of score
orbits under cyclic transport (Section~\ref{sec:experiments}).
Appendix~\ref{app:experiments} reports additional tests on
depth invariance and architecture coverage.

\section{Looped Identification and Characterization~of~Equivariance}\label{sec:character}
For $n\geq3$, \citet{ong2026inherent} showed that two bias-free
self-attention layers realize the same function exactly when
their \emph{canonical tables} (defined below) agree.
Equivariance therefore amounts to checking whether each
group element preserves the table. In a loop, we observe
only the endpoint. We prove an identification theorem for
looped self-attention and use it to characterize looped equivariance.

\subsection{Preliminaries}\label{sec:model}

\paragraph{Single-layer bias-free self-attention.}
Let $\namedset E=\R^{d_c}$ be the channel space and $n\geq3$ the
sequence length. Consider a bias-free layer $\fn B$ with $H$ heads of query/key
width $d_k$ and value width $d_v$. For each head $h$, let
$\mat W_{\mathrm Q,h},\mat W_{\mathrm K,h}\in\R^{d_k\times d_c}$,
$\mat W_{\mathrm V,h}\in\R^{d_v\times d_c}$, and
$\mat W_{\mathrm O,h}\in\R^{d_c\times d_v}$ denote the query, key,
value, and output projection matrices, respectively. We define the
\emph{query--key (QK) matrix}, or \emph{score}, by
$\mat M_h=\mat W_{\mathrm Q,h}^{\top}\mat W_{\mathrm K,h}$
and the \emph{output--value (OV) matrix} by
$\mat R_h=\mat W_{\mathrm O,h}\mat W_{\mathrm V,h}$.
In particular, $\mat M_h,\mat R_h\in\R^{d_c\times d_c}$ satisfy
$\rank\mat M_h\leq d_k$ and $\rank\mat R_h\leq d_v$.

Write the input $\mat X=(\vec x_1,\ldots,\vec x_n)\in\namedset X=\namedset E^n$
as a $d_c\times n$ matrix with one token per column.
For a score matrix $\mat M$, applying softmax to the logits
$\vec x_i^\top\mat M\vec x_\ell$ over $\ell$ gives the
\emph{attention weights} for token $i$. The softmax attention map
$\fn A_{\mat M}$ uses these coefficients to average the
input tokens,
\begin{equation}
 \fn A_{\mat M}(\mat X)_i
 =\sum_{\ell=1}^n
 \frac{\exp(\vec x_i^\top\mat M\vec x_\ell)}
 {\sum_{k=1}^n\exp(\vec x_i^\top\mat M\vec x_k)}
 \,\vec x_\ell.
 \label{eq:attention}
\end{equation}
The layer combines these averages using the OV matrices,
giving $\fn B(\mat X)=\sum_{h=1}^H\mat R_h\fn A_{\mat M_h}(\mat X)$.\footnote{For $n=2$, negating the logits swaps the two softmax weights, so $\fn A_{\mat M}+\fn A_{-\mat M}=2\fn A_{\mat 0}$. Thus distinct canonical tables can realize the same function.}

\paragraph{Canonical table.}
Several heads may share a score matrix $\mat M$.
The \emph{canonical table} assigns to each score $\mat M$
the aggregate OV matrix
$\mat R_{\mat M}:=\sum_{h:\,\mat M_h=\mat M}\mat R_h$,
with zero for an empty sum. We say that a score $\mat M$
is \emph{active} if $\mat R_{\mat M}\ne0$. Let $\suppM$ denote
the set of active scores. Summing their contributions gives
\begin{equation}
  \fn B(\mat X)
  =\sum_{\mat M\in\suppM}
  \mat R_{\mat M}\fn A_{\mat M}(\mat X).
  \label{eq:block}
\end{equation}

\paragraph{Linear drift, effective table, and normalized~table.}
On a sequence of identical tokens, every attention map returns
the input sequence. Equation~\eqref{eq:block} therefore gives
\[
  \fn B(\vec x,\ldots,\vec x)
  =(\mat V\vec x,\ldots,\mat V\vec x),
\]
where $\mat V:=\sum_{h=1}^H\mat R_h
=\sum_{\mat M\in\suppM}\mat R_{\mat M}$ is the
\emph{linear drift} of $\fn B$.

For a loop of depth $r\geq1$, define the \emph{effective layer}
$\fn B_{\mathrm{eff}}:=\mat V^{r-1}\fn B$. Its canonical table,
called the \emph{effective table}, is
$\mat M\mapsto\mat D_{\mat M}:=\mat V^{r-1}\mat R_{\mat M}$.
Thus
\(
  \fn B_{\mathrm{eff}}(\mat X)=\sum_{\mat M\in\suppM}
  \mat D_{\mat M}\fn A_{\mat M}(\mat X).
\)

When $\mat V$ is invertible,
factoring it out gives the \emph{normalized layer}
$\fn C=\mat V^{-1}\fn B$, which fixes every constant sequence.
Its canonical table
\(
  \mat M\mapsto\mat U_{\mat M}:=\mat V^{-1}\mat R_{\mat M}
\)
is the \emph{normalized table} of $\fn B$. Thus
\(
  \fn C(\mat X)=\sum_{\mat M\in\suppM}
  \mat U_{\mat M}\fn A_{\mat M}(\mat X).
\)

\paragraph{Bias-free looped self-attention.}
A depth-$r$ loop applies a single bias-free layer $\fn B$
with the same weights at each of its $r\geq1$ calls.
Its endpoint function is $\fn F_r:=\fn B^{\circ r}$.
Since each call maps constant sequences to constant sequences,
the \emph{accumulated drift} is $\mat W:=\mat V^r$. In particular,
\(
  \fn F_r(\vec x,\ldots,\vec x)
  =(\mat W\vec x,\ldots,\mat W\vec x).
\)

When $\mat V$ is invertible, define the \emph{normalized stages}
by $\fn C_t:=\mat V^{-t}\fn C\mat V^t$ for $0\leq t<r$. Then
\[
 \fn F_r=\mat W\bigl(\fn C_{r-1}\circ\cdots\circ\fn C_0\bigr).
\]
\paragraph{Single-layer and looped equivariance.}
A group $\namedset G$ consists of symmetries we can compose and
invert. A linear \emph{representation} $\rho$ on the channel
space $\namedset E=\R^{d_c}$ assigns each $g\in\namedset G$
an invertible matrix $\rho(g)$ such that $\rho(gh)=\rho(g)\rho(h)$.
Thus applying $h$ and then $g$ has the same effect as applying
$gh$.
Let $\rin$ and $\rout$ denote the
input and output representations of the same group $\namedset G$.
For each $g\in\namedset G$,
the input transformation $\mat P=\rin(g)$ acts on every token by
$\mat P\mat X=(\mat P\vec x_1,\ldots,\mat P\vec x_n)$.
The matrix $\mat Q=\rout(g)$ acts analogously on the output.
The endpoint $\fn F_r$ is $(\rin,\rout)$-\emph{equivariant} if
\[
  \fn F_r(\rin(g)\mat X)=\rout(g)\fn F_r(\mat X)
\]
for every $g\in\namedset G$ and $\mat X\in\namedset X$.
Setting $r=1$ gives the usual equivariance condition for a
single self-attention layer $\fn B$.

\paragraph{Actions on QK and OV matrices.}
Fix $g\in\namedset G$ and write $\mat P=\rin(g)$ and $\mat Q=\rout(g)$.
By~\eqref{eq:block},
\[
 \mat Q\fn B(\mat P^{-1}\mat X)
 =\sum_{\mat M\in\suppM}
 \mat Q\mat R_{\mat M}\mat P^{-1}
 \fn A_{\mat P^{-\top}\mat M\mat P^{-1}}(\mat X).
\]
Thus applying $\mat P^{-1}$ to each input token and
$\mat Q$ to each output token is equivalent to keeping
$\mat X$ fixed and transforming the QK and OV matrices by
\begin{equation}
 \begin{aligned}
  \mat P\cdot\mat M
  :=\mat P^{-\top}\mat M\mat P^{-1},\quad
  (\mat P,\mat Q)\cdot\mat R
  :=\mat Q\mat R\mat P^{-1}.
 \end{aligned}
 \label{eq:score-action}
\end{equation}
The \emph{score orbit} of $\mat M$ under the input representation
$\rin$ is the set \({\namedset G\cdot\mat M:=\{\rin(g)\cdot\mat M:g\in\namedset G\}}\).

\subsection{Single-layer identifiability and equivariance}\label{sec:single-layer}
\paragraph{Single-layer identification.}
For $n\geq3$, \citet[Theorem~3]{ong2026inherent} show that
the function realized by a bias-free layer $\fn B$ uniquely
determines its canonical table $\mat M\mapsto\mat R_{\mat M}$.
The same result holds if we know $\fn B$ only on the subspace
$\namedset X_2:=\{(\vec a,\vec b,\ldots,\vec b):
\vec a,\vec b\in\R^{d_c}\}$.

\paragraph{Single-layer equivariance.}
In our notation, the criterion of
\citet[Theorem~1]{ong2026inherent} takes the following form
for linear actions. For $n\geq3$, a bias-free layer $\fn B$
is $(\rin,\rout)$-equivariant if and only if
\begin{equation}
 \mat R_{\rin(g)\cdot\mat M}
 =\rout(g)\,\mat R_{\mat M}\,\rin(g)^{-1}
 \label{eq:single}
\end{equation}
for every $g\in\namedset G$ and every score matrix $\mat M$.

\begin{proof}[Proof sketch]
Write $\mat P=\rin(g), \mat Q=\rout(g)$.
Equivariance for $g$ means that
$\fn B=\mat Q\fn B\mat P^{-1}$. By~\eqref{eq:score-action},
the transformed layer has entry $\mat Q\mat R_{\mat M}\mat P^{-1}$
at score $\mat P\cdot\mat M$. By single-layer identification,
$\fn B$ and $\mat Q\fn B\mat P^{-1}$ realize the same function
exactly when their canonical tables agree, which
gives~\eqref{eq:single}.
\end{proof}

\subsection{Looped identifiability and equivariance}\label{sec:transport}
Given only the endpoint function $\fn F_r=\fn B^{\circ r}$
of a looped self-attention network, what can we recover
about the shared layer $\fn B$ and the depth $r$?
For example, even two calls can hide the sign of the layer:
$(-\fn B)^{\circ 2}=\fn B^{\circ 2}$. Thus the endpoint need
not determine $\fn B$ uniquely. However, we observe that negating $\fn B$ also negates
its drift $\mat V$, leaving the normalized layer
$\fn C=\mat V^{-1}\fn B$ unchanged when $\mat V$ is invertible.

In general, the endpoint determines the accumulated drift
and the effective table. If the drift is invertible, it also
determines the normalized table. If, in addition, the following
assumption holds, we can identify the depth $r$ and the
normalized stages in order.

\begin{assumption}[Non-degenerate image]\label{assump:image}
For at least one of the spaces $\namedset Y=\namedset X$ or $\namedset Y=\namedset X_2$,
the image $\fn B(\namedset Y)$ contains a nonempty subset that
is open relative to the chosen space $\namedset Y$.
\end{assumption}

\begin{theorem}[Identification]\label{thm:loop-id}
Let $n\geq3$, let $\fn B$ be a bias-free self-attention layer
with drift $\mat V$, and let $\fn F_r=\fn B^{\circ r}$ for some
unknown $r\geq1$.
\begin{enumerate}[label=(\roman*),leftmargin=*,nosep]
\item For arbitrary $\mat V$, the endpoint determines the
accumulated drift $\mat W=\mat V^r$ and the canonical table
of the effective layer $\fn B_{\mathrm{eff}}=\mat V^{r-1}\fn B$,
given by $\mat M\mapsto\mat D_{\mat M}=\mat V^{r-1}\mat R_{\mat M}$.
\item If $\mat V$ is invertible, the endpoint also determines
the canonical table of the normalized layer $\fn C=\mat V^{-1}\fn B$.
\item If, in addition, $\fn B$ satisfies Assumption~\ref{assump:image},
the normalized endpoint $\mat W^{-1}\fn F_r$ alone determines
the depth $r$ and the canonical tables of the normalized
stages $\fn C_0,\ldots,\fn C_{r-1}$ in order.
\end{enumerate}
\end{theorem}

\begin{proof}[Proof sketch]
Fix an input sequence $\mat X=(\vec x_1,\ldots,\vec x_n)$ and
a position $i$. To recover column $i$ of $\fn B_{\mathrm{eff}}(\mat X)$
from $\fn F_r$, consider the probe
$\mat Y_\lambda=(\lambda\vec x_i+\lambda^{-1}\vec x_\ell)_{\ell=1}^n$
for $\lambda>0$. As $\lambda\to\infty$, the rescaled probe
$\lambda^{-1}\mat Y_\lambda$ approaches the constant sequence
$(\vec x_i,\ldots,\vec x_i)$. In each head, every attention
row on $\mat Y_\lambda$ converges to row $i$ on $\mat X$.
After the first call to $\fn B$, the output tokens agree
up to $O(\lambda^{-3})$. Since each attention row averages
these tokens, each subsequent call applies the linear drift
$\mat V$ to their common part and preserves this error order.
More precisely, for every position $k$, we have
\begin{equation}
 \fn F_r(\mat Y_\lambda)_k
 =\lambda\mat V^r\vec x_i
 +\lambda^{-1}\mat V^{r-1}\fn B(\mat X)_i
 +O(\lambda^{-3}).
 \label{eq:probe}
\end{equation}
Constant inputs determine the accumulated drift $\mat W=\mat V^r$.
Knowing $\mat W$, we recover
$\fn B_{\mathrm{eff}}(\mat X)_i=\mat V^{r-1}\fn B(\mat X)_i$
from~\eqref{eq:probe}. Single-layer identification then gives
the effective table. If $\mat V$ is invertible, we also recover
the normalized table.

Undoing the drift gives
$\mat W^{-1}\fn F_r=\fn C_{r-1}\circ\cdots\circ\fn C_0$.
The same probe recovers $\fn C_0$, so we know the remaining
composition $\fn C_{r-1}\circ\cdots\circ\fn C_1$ on
$\fn C_0(\namedset Y)$. By Assumption~\ref{assump:image},
this image contains a nonempty relatively open subset of
$\namedset Y$, so analyticity determines the composition on
all of $\namedset Y$. Repeating this argument recovers the
stages in order (Appendix~\ref{app:loop-id-proof}).
\end{proof}

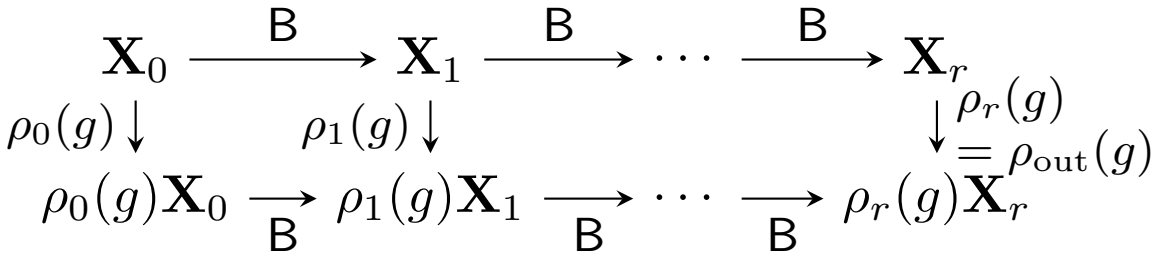
\begin{figure}[H]
\centering
\begin{tikzpicture}[>=stealth]
 \node (x0) at (0,0.92) {$\mat X_0$};
 \node (x1) at (1.95,0.92) {$\mat X_1$};
 \node (xd) at (3.65,0.92) {$\cdots$};
 \node (xr) at (5.3,0.92) {$\mat X_r$};
 \node (y0) at (0,0) {$\rho_0(g)\mat X_0$};
 \node (y1) at (1.95,0) {$\rho_1(g)\mat X_1$};
 \node (yd) at (3.65,0) {$\cdots$};
 \node (yr) at (5.3,0) {$\rho_r(g)\mat X_r$};
 \draw[->] (x0) -- node[above,font=\footnotesize] {$\fn{B}$} (x1);
 \draw[->] (x1) -- node[above,font=\footnotesize] {$\fn{B}$} (xd);
 \draw[->] (xd) -- node[above,font=\footnotesize] {$\fn{B}$} (xr);
 \draw[->] (y0) -- node[below,font=\footnotesize] {$\fn{B}$} (y1);
 \draw[->] (y1) -- node[below,font=\footnotesize] {$\fn{B}$} (yd);
 \draw[->] (yd) -- node[below,font=\footnotesize] {$\fn{B}$} (yr);
 \draw[->] (x0) -- node[left,font=\footnotesize] {$\rho_0(g)$} (y0);
 \draw[->] (x1) -- node[left,font=\footnotesize] {$\rho_1(g)$} (y1);
 \draw[->] (xr) -- node[right,font=\footnotesize,align=left] {$\rho_r(g)$\\$=\rout(g)$} (yr);
\end{tikzpicture}
\caption{With $\mat X_0=\mat X$ and $\mat X_{t+1}=\fn B(\mat X_t)$, symmetry transport means that every square commutes.}
\label{fig:transport}
\end{figure}

\paragraph{Characterization of looped equivariance.}
Suppose that the endpoint $\fn F_r$ is
$(\rin,\rout)$-equivariant. Do there exist intermediate
linear actions $\rho_1,\ldots,\rho_{r-1}$ such that call~$t$
is $(\rho_{t-1},\rho_t)$-equivariant for $1\leq t\leq r$,
where $\rho_0=\rin$ and $\rho_r=\rout$?
We call the evolution of the channel action from
$\rho_0=\rin$ through the intermediate actions
$\rho_1,\ldots,\rho_{r-1}$ to $\rho_r=\rout$
across the $r$ calls \emph{symmetry transport}.
Each square in Figure~\ref{fig:transport} expresses the equivariance of one call.

If such actions exist, constant sequences determine them
uniquely when $\mat V$ is invertible. Indeed, after $t$
calls, each token $\vec x$ of a constant sequence becomes
$\mat V^t\vec x$. Transforming the input first must give
the same result as applying $\rho_t(g)$ after these calls.
Thus
\[
 \mat V^t\rin(g)\vec x=\rho_t(g)\mat V^t\vec x
 \quad\text{for every }\vec x\in\namedset E.
\]
As $\mat V^t\vec x$ ranges over the entire channel space
$\namedset E=\R^{d_c}$, this identity forces the stage actions
to be
\[
 \rho_t(g):=\mat V^t\rin(g)\mat V^{-t},\qquad 0\leq t\leq r.
\]

We will see that when $\mat V$ is invertible and
Assumption~\ref{assump:image} holds, the endpoint is
$(\rin,\rout)$-equivariant if and only if $\rho_r=\rout$
and each call respects symmetry transport on every input
sequence, including nonconstant ones.

\begin{theorem}[Equivariance]\label{thm:loop}\looseness=-1
Let $n\geq3, r\geq 1$. Suppose that $\mat V$ is invertible
and Assumption~\ref{assump:image} holds. Then $\fn F_r$ is
$(\rin,\rout)$-equivariant if and only if both conditions hold.
\begin{enumerate}[nosep,leftmargin=*]\setlength{\itemsep}{1pt}\setlength{\parskip}{0pt}
 \item (Endpoint compatibility). $\rho_r=\rout$,
 or equivalently,
 \begin{equation}
  \mat V^r\rin(g)=\rout(g)\mat V^r
  \quad\text{for all }g\in\namedset G.
  \label{eq:end}
 \end{equation}
 \item (Equivariance at each stage). For $1\leq t\leq r$,
 call~$t$ of $\fn B$ is $(\rho_{t-1},\rho_t)$-equivariant.
 By~\eqref{eq:single}, this means that for every $g\in\namedset G$
 and every score matrix $\mat M$,
 \begin{equation}
  \mat R_{\rho_{t-1}(g)\cdot\mat M}
  =\rho_t(g)\mat R_{\mat M}\rho_{t-1}(g)^{-1}.
  \label{eq:raw}
 \end{equation}
This condition is equivalent to $\namedset K_r$-equivariance
of the normalized layer $\fn C=\mat V^{-1}\fn B$, where
we define the \emph{stage group} by
\begin{equation}
 \namedset K_r:=\big\langle\rho_j(\namedset G)\mid 0\leq j<r\big\rangle .
 \label{eq:phases}
\end{equation}
% Keep the number of the normalized OV identity displayed in the proof of Theorem 2.
\begingroup
\refstepcounter{equation}%
\makeatletter
\edef\@currentHref{\getrefbykeydefault{app:transport}{anchor}{\@currentHref}}%
\label{eq:normalized}%
\makeatother
\endgroup
\end{enumerate}
The two conditions are sufficient without
Assumption~\ref{assump:image}.
\end{theorem}

\begin{proof}[Proof sketch]
Sufficiency follows by composition. Conversely, suppose
$\fn F_r$ is equivariant and fix $\mat P=\rin(g)$. Evaluating
equivariance on constant sequences gives
$\mat W\mat P=\rout(g)\mat W$, proving~\eqref{eq:end}.
It remains to show that $\fn C$ is $\namedset K_r$-equivariant.
Since $\mat W\mat P=\rout(g)\mat W$, the normalized endpoint
$\fn T:=\mat W^{-1}\fn F_r$ satisfies $\mat P\fn T\mat P^{-1}=\fn T$.
Thus
\[
 \begin{aligned}
 \fn T&=\fn C_{r-1}\circ\cdots\circ\fn C_0\\
 &=(\mat P\fn C_{r-1}\mat P^{-1})\circ\cdots\circ
   (\mat P\fn C_0\mat P^{-1}).
 \end{aligned}
\]
By Theorem~\ref{thm:loop-id}(iii), $\fn T$ uniquely determines
the normalized stages in order. Hence
$\mat P\fn C_j\mat P^{-1}=\fn C_j$ for every $0\leq j<r$.
Substituting $\fn C_j=\mat V^{-j}\fn C\mat V^j$ shows that
$\fn C$ commutes with every generator $\rho_j(g)$ of $\namedset K_r$.
\end{proof}

Appendix~\ref{app:transport} gives a detailed proof of
Theorem~\ref{thm:loop}.

\paragraph{Checking the non-degenerate image assumption.}
At full value width $d_c=Hd_v$, assume that $\mat V$ is
invertible. Proposition~\ref{prop:full-width-image} shows that $\fn B(\namedset X_2)$ contains a nonempty relatively
open subset of $\namedset X_2$ if and only if \(\mat M_h+\mat M_h^\top\ne 0\) for every head $h$. 
Thus, to verify Assumption~\ref{assump:image}, it suffices to check
that no score matrix is skew-symmetric. For general head widths,
Appendix~\ref{app:image} gives a sufficient condition based on
the Jacobian of $\fn B$ restricted to $\namedset X_2$.
\subsection{Extension to self-attention with biases}
\label{sec:bias}

We allow query, key, value, and output biases. The key bias
cancels in the softmax. In head $h$, the query bias adds
$\vec c_h^\top\vec x_\ell$ to the logit for key $\ell$, where
$\vec c_h=\mat W_{\mathrm K,h}^\top\vec b_{\mathrm Q,h}$.
The canonical table therefore groups heads by the pair
$(\mat M_h,\vec c_h)$. The value and output biases combine into a shift
$\vec b=\vec b_{\mathrm O}+\sum_h\mat W_{\mathrm O,h}\vec b_{\mathrm V,h}$.
On constant sequences, the drift is now affine,
$\psi(\vec x)=\mat V\vec x+\vec b$. 

We study equivariance under affine group actions because
transporting a linear action through the affine drift $\psi$
can introduce a translation. Theorems~\ref{thm:bias-extract}
and~\ref{thm:bias-transport} extend our identification theorem
and characterization of looped equivariance to this setting.
% Replace the start of Section 3 through the end of Section 3.1.
% Leave Section 3.2 and all subsequent text in place.
\section{Architecture Coverage for~Looped~Self-Attention}
\label{sec:families}\label{sec:architecture-cover}

Section~\ref{sec:character} characterizes equivariance in looped
self-attention. We now ask how many real-analytic families
are needed to cover all realizable equivariant endpoint
functions.

Fix the sequence length $n\geq3$, looped depth
$r\geq1$, head count $H$, and head width $d=d_k=d_v$.
Let a finite group $\namedset G$ act on the channel space
$\namedset E$ through the same representation $\rho=\rin=\rout$
at the input and output.
Let $\namedset W$ be the weight space of a bias-free layer
$\fn B_w$. An \emph{equivariant architecture} is a real-analytic
family of weights $\fn a:\R^{d_a}\to\namedset W$ for which
$\fn B_{\fn a(\vec\theta)}^{\circ r}$ is $\rho$-equivariant
for every $\vec\theta\in\R^{d_a}$.
Let $\namedset F$ be any subclass of the realizable
$\rho$-equivariant endpoints. A collection of such families
\emph{covers} $\namedset F$ if every function in $\namedset F$
equals $\fn B_{\fn a(\vec\theta)}^{\circ r}$ for some family
$\fn a$ in the collection and some $\vec\theta$. The families
may also realize equivariant endpoints outside $\namedset F$.
Let $A_r$ be the minimum number of families needed to cover
all realizable equivariant endpoints, and let $A_r^{\mathrm{inv}}$
denote the corresponding minimum for endpoints with
invertible drift, equivalently those with invertible $\mat V^r$.

\emph{Can one family cover all these equivariant endpoint functions?}
The following example shows that two endpoints can require
separate families.

\begin{examplefirst}[Independent sign flips]
Take a loop of depth $r=2$ with $H=2$ heads and $d_c=2$
channels. Each head has query/key and value widths
$d_k=d_v=d=1$. Each token $(x_i,y_i)^\top$ lies in
$\namedset E=\R^2$, with channels $x$ and $y$.
The group $\namedset G=\{\pm1\}^2$ acts on every token by
$(x_i,y_i)\mapsto(\epsilon_1x_i,\epsilon_2y_i)$.
Let
\[
 \mat E_x=\begin{pmatrix}1&0\\0&0\end{pmatrix},
 \qquad
 \mat E_y=\begin{pmatrix}0&0\\0&1\end{pmatrix}.
\]
Define the normalized layer by
\[
 \fn C(\mat X)
 =\mat E_x\fn A_{\mat E_x}(\mat X)
 +\mat E_y\fn A_{\mat E_y}(\mat X).
\]
The score and OV matrices are both $\mat E_x$ for head~1
and both $\mat E_y$ for head~2. Thus each head applies
scalar self-attention to its own channel.
The layer $\fn C$ fixes constant sequences and commutes
with both sign flips. Set $\fn B_j=\mat V_j\fn C$ for $j=1,2$,
where
\[
 \mat V_1=\begin{pmatrix}1&0\\0&2\end{pmatrix},
 \qquad
 \mat V_2=\begin{pmatrix}0&-2\\1&0\end{pmatrix}.
\]
Conjugation by $\mat V_1$ preserves each sign flip, while
conjugation by $\mat V_2$ exchanges them. After two calls
each flip returns to itself, so both endpoints are equivariant.
Suppose one family realized both. On constant sequences,
equivariance forces $\mat V(\vec\theta)^2$ to commute with
both flips and hence to be diagonal for every $\vec\theta$.
At any parameter realizing the first endpoint, this square
is $\mat V_1^2=\operatorname{diag}(1,4)$. Its eigenvalues
remain distinct nearby, so $\mat V(\vec\theta)$ is diagonal
there because it commutes with its square. Its off-diagonal
entries are real analytic and therefore vanish throughout
$\R^{d_a}$. But no real diagonal matrix squares to
$\mat V_2^2=-2\mat I$, as the second endpoint requires.
Thus $A_2\geq A_2^{\mathrm{inv}}\geq2$.
\end{examplefirst}

\subsection{A lower bound for equivariant looped functions}
\label{sec:cover-bound}
To bound $A_r$ from below, we construct explicit equivariant
endpoint functions that require separate real-analytic
families. We first vary the \emph{head
configuration}, which records the representation types paired
by each head. 
Looping allows distinct \emph{drift permutations}
for the same head configuration.

Recall from Theorem~\ref{thm:loop-id}(i) that any endpoint
$\fn F_r$ determines $\mat W=\mat V^r$ and the table
$\mat M\mapsto\mat D_{\mat M}=\sum_{h:\mat M_h=\mat M}\mat D_h$
of effective OVs $\mat D_h=\mat V^{r-1}\mat R_h$, even for
singular $\mat V$. We construct endpoints with $H$ distinct
scores and nonzero effective OVs.

\paragraph{Maximal head configurations.}
We work in an orthonormal basis for a $\namedset G$-invariant inner
product, so the score action in~\eqref{eq:score-action} reduces to conjugation.
We choose $\mat M_h$ and $\mat D_h$ to commute with every $\rho(g)$.
Their images $\im\mat M_h$ and $\im\mat D_h$ are therefore
\emph{invariant} subspaces of $\namedset E$, meaning that
each $\rho(g)$ maps them onto themselves.

Under the action of $\namedset G$, the channel space
$\namedset E$ splits into
\emph{irreducible} subspaces, namely nonzero invariant
subspaces with no proper nonzero invariant subspace.
Choose one representative $\namedset U_i$ of each equivalence
class of irreducible summands. The sum of the $m_i$ summands
equivalent to $\namedset U_i$ is its \emph{isotypic component}
$\namedset E_i\simeq\namedset U_i^{\oplus m_i}$. Thus
$\namedset E=\bigoplus_i\namedset E_i$.
The \emph{type} $[\namedset S]_{\namedset G}:=(t_i)_i$ of an
invariant subspace counts its copies of each $\namedset U_i$.
Thus $[\namedset E]_{\namedset G}=(m_i)_i$. For either nonzero
image $\im\mat M_h$ or $\im\mat D_h$, the rank bound at
width $d$ gives
\[
 0\leq t_i\leq m_i,\qquad 0<\sum_i t_i\dim\namedset U_i\leq d.
\]
Let $M_d$ count the types \emph{maximal at width $d$},
those for which increasing any one coordinate would violate
these bounds. A maximal type can have dimension less than
$d$ if no further irreducible copy fits.

\begin{examplecontinued}
The $x$- and $y$-axes carry inequivalent representations.
They are the two isotypic components, so $[\namedset E]_{\namedset G}=(1,1)$. At width $d=1$, the
maximal types are $(1,0)$ and $(0,1)$, giving $M_1=2$.
\end{examplecontinued}

For each head $h$, we pair the maximal image types of its
score matrix $\mat M_h$ and its effective OV matrix $\mat D_h$,
\[
 \bm t_h(\mat M):=[\im\mat M_h]_{\namedset G},\qquad
 \bm t_h(\mat D):=[\im\mat D_h]_{\namedset G}.
\]
A \emph{maximal head configuration} is the multiset of $H$
ordered pairs $(\bm t_h(\mat M),\bm t_h(\mat D))$. The $M_d^2$ choices per head give
$L=\binom{M_d^2+H-1}{H}$ configurations.

\begin{examplecontinued}
The four possible pairs are $xx,xy,yx,yy$. The letters
give the score and effective OV axes, respectively. For
example, $xy$ means that $\im\mat M_h$ is the $x$-axis
and $\im\mat D_h$ is the $y$-axis. Choosing two pairs with repetition
and ignoring head order gives $L=\binom{5}{2}=10$
configurations.
\end{examplecontinued}

To construct matrices $\mat M_h$ and $\mat D_h$ with the prescribed image types, fix
a decomposition into irreducible copies. For each head and
each $i$, take as many copies of $\namedset U_i$ as the
corresponding entry of its score type specifies. Set $\mat M_h$
to $h$ times the projection onto their sum. Choose copies for
the OV type in the same way. For $\mat R_h$, sum their
projections, dividing each by the number of heads using that
copy for values. Then $\mat V$ projects onto the sum of all
copies used for values and $\mat D_h=\mat R_h$.
The group fixes each pair at the constructed endpoint.
Since the scores are distinct, it fixes each pair near
every realization, hence everywhere by analyticity.
Each matrix can then attain at most one maximal type, so
different configurations require separate families. At depth
one, our multiset count gives $A_1\geq L\geq M_d^{2H}/H!$.
The last term is the single-layer bound of
\citet[Theorem~2]{ong2026inherent}.

\paragraph{Drift permutations.}
On constant inputs, endpoint equivariance forces
$\mat V^r$ to commute with $\rho(\namedset G)$. It therefore
preserves each isotypic component $\namedset E_i$.
The drift $\mat V$ itself can exchange components between calls. We construct invertible drifts
with $\mat V\namedset E_i=\namedset E_{\pi(i)}$. After $r$
calls every component must return to itself, so $\pi^r=1$.

Call a configuration a \emph{full decomposition} if
\begin{equation}\label{eq:cover-decompositions}
 \sum_{h=1}^H\bm t_h(\mat M)=[\namedset E]_{\namedset G},\quad
 \sum_{h=1}^H\bm t_h(\mat D)=[\namedset E]_{\namedset G}.
\end{equation}
Let $B$ count configurations satisfying both equalities and
$L_{\mathrm{inv}}$ those satisfying the second, including
the $B$ full decompositions. The second equality lets us
assign each irreducible copy to exactly one OV image.
Each copy's projection then appears exactly once in the
sum of the OV matrices, so $\mat V=\sum_h\mat R_h=\mat I$.
Let $\Pi$ be the group of permutations $\pi$ satisfying
$\dim\namedset U_{\pi(i)}=\dim\namedset U_i$ and
$m_{\pi(i)}=m_i$ for every $i$, and put
$N_r(\Pi)=|\{\pi\in\Pi:\pi^r=1\}|$.

For a full decomposition, partition the irreducible copies
among the heads separately for scores and values. Let
$\mat P_h^{\mathrm M}$ and $\mat P_h^{\mathrm D}$ project
onto the two subspaces assigned to head $h$. For each
$\pi\in\Pi$ with $\pi^r=1$, choose distinct positive
scales $s_i$. Let $\mat V$ send an orthonormal basis of
each copy in $\namedset E_i$ to $s_i$ times the corresponding
basis in $\namedset E_{\pi(i)}$. Set $\mat M_h=\mat P_h^{\mathrm M}$ and
$\mat R_h=\mat V\mat P_h^{\mathrm D}$. Then $\mat V^r$ is
scalar on each component, so $\mat D_h=\mat V^r\mat P_h^{\mathrm D}$
has the prescribed image. The normalized stages commute
with $\rho(\namedset G)$, giving equivariant endpoints.

These layers satisfy Assumption~\ref{assump:image}.
For $r\geq2$, the ordered stages and accumulated drift
determine two operators acting on $\namedset E_i$ by
$s_i^2$ and $s_{\pi(i)}^2$. Matching these eigenvalues recovers
$\pi$. Their local separation forces
$\mat V\namedset E_i\subseteq\namedset E_{\pi(i)}$ near each
realization. Analyticity extends these inclusions throughout
the family, excluding every other permutation. Thus the $B$
full decompositions require $B(N_r(\Pi)-1)$ additional families.

\begin{theorem}[Architecture coverage for finite groups]
\label{thm:architecture-cover}
For every $r\geq1$, the minimum number of architectures satisfies
\begin{equation}\label{eq:architecture-cover}
 A_r\geq L+B\bigl(N_r(\Pi)-1\bigr).
\end{equation}
For endpoints with invertible drift, the bound becomes
$A_r^{\mathrm{inv}}\geq L_{\mathrm{inv}}+B(N_r(\Pi)-1)$.
\end{theorem}

Appendix~\ref{app:architecture-cover} gives the full proof.

\begin{examplecontinued}
The configurations with one effective OV on each axis are
\[
 \{xx,xy\},\quad\{xx,yy\},\quad\{yx,xy\},\quad\{yx,yy\}.
\]
Thus $L_{\mathrm{inv}}=4$. The full decompositions are
$\{xx,yy\}$ and $\{xy,yx\}$, giving $B=2$.
For either pairing the drift can preserve or exchange
the axes, giving $N_2(\Pi)=2$.
Thus $A_2\geq10+2(2-1)=12$ and
$A_2^{\mathrm{inv}}\geq4+2(2-1)=6$.
\end{examplecontinued}

\subsection{Exact coverage for independent coordinate signs}
\label{sec:cover-signs}

Let $d_c=Hd$ and let $\namedset G$ act by independent coordinate
sign flips. The isotypic components are the coordinate axes,
so $\Pi=S_{d_c}$, the group of all coordinate permutations.

An equivariant endpoint is \emph{regular} if it admits a
realization in which the drift $\mat V$ and the sum of active
scores $\mat T:=\sum_{\mat M\in\suppM}\mat M$ are invertible and
\({\mat L_0:=\mat T^{-1}\mat V^\top\mat T\mat V}\) has distinct
eigenvalues.
We ask how many equivariant architectures are needed to cover
the class of regular depth-$r$ endpoints.

\begin{theorem}[Exact coverage for coordinate signs]
\label{thm:multihead-cover}
The minimum number of equivariant architectures covering all
regular depth-$r$ endpoints is $K_{H,d}\,N_r(S_{d_c})$, where
\begin{equation}\label{eq:multihead-count}
 K_{H,d}:=
 \begin{cases}
 \displaystyle\frac{(d_c!)^2}{(d!)^{2H}H!}, & d\geq2,\\[6pt]
 \displaystyle\sum_{k=0}^{\lfloor d_c/2\rfloor}
 \frac{d_c!}{2^k k!}, & d=1.
 \end{cases}
\end{equation}
Here $K_{H,d}$ counts head configurations for regular endpoints
up to relabeling the heads. For $d=1$, the index $k$ counts
pairs of heads exchanged by coordinate reflections.
\end{theorem}

\begin{examplecontinued}
For $d_c=H=r=2$ and $d=1$, Theorem~\ref{thm:multihead-cover}
gives
\[
 K_{2,1}N_2(S_2)
 =\left(\frac{2!}{2^0\,0!}+\frac{2!}{2^1\,1!}\right)\cdot2
 =(2+1)\cdot2=6.
\]
\end{examplecontinued}
\section{Minimum Head Counts}\label{sec:theory}

We now ask how many heads suffice to realize a given function
at a fixed value width $d_v$. A score $\mat M$ may
require several heads to realize its aggregate OV matrix
$\mat R_{\mat M}$, since each head contributes a matrix of
rank at most $d_v$. For example, an aggregate OV matrix of
rank five requires at least three heads of value width two.

Fix a value width $d_v$ and a depth $r\geq1$. The \emph{minimum
head count} of a bias-free looped self-attention function
$\fn F_r$ is the smallest number of heads of value width $d_v$
in a shared layer $\fn B$ such that $\fn B^{\circ r}=\fn F_r$
on all input sequences.

Without assuming equivariance, we first compute the minimum
head count for a fixed endpoint $\fn F_r$ with invertible drift
and show that it is the same at every realizable depth
(Section~\ref{sec:count}). Allowing the function to vary,
we derive the minimum for an equivariant single layer with one
prescribed score orbit (Section~\ref{sec:required}). In a loop,
symmetry transport can make the orbit of a required score,
and hence the minimum head count, grow exponentially with depth
(Section~\ref{sec:sign-flips}).

\subsection{Minimum head count for a given function}\label{sec:count}

We fix the endpoint function $\fn F_r$ and the value width
$d_v$ and seek the minimum head count at each realizable depth.

\begin{theorem}[Minimum head count for a fixed function]\label{thm:budget}
Let $n\geq3$ and let $\fn F_r=\fn B^{\circ r}$ be a bias-free
loop of depth $r\geq1$ with invertible drift. At a fixed value
width $d_v$, the minimum head count of $\fn F_r$ is
\begin{equation}
 N=\sum_{\mat M\in\suppM}
 \left\lceil\frac{\rank\mat U_{\mat M}}{d_v}\right\rceil .
 \label{eq:N}
\end{equation}
Here $\suppM$ is the set of active scores in the normalized
table $\mat M\mapsto\mat U_{\mat M}$ determined by $\fn F_r$
(Theorem~\ref{thm:loop-id}).
\end{theorem}

\begin{proof}[Proof sketch]
We have $\rank\mat R_{\mat M}=\rank\mat U_{\mat M}=:k_{\mat M}$.
Each head contributes rank at most $d_v$, so score $\mat M$
requires at least $\lceil k_{\mat M}/d_v\rceil$ heads.
To attain this minimum, split $\mat R_{\mat M}$ into
$k_{\mat M}$ rank-one terms and group them into
$\lceil k_{\mat M}/d_v\rceil$ sets of at most $d_v$ terms.
Each group sum has rank at most $d_v$, so one head with
score $\mat M$ can use it as its OV matrix. The sums recover
$\mat R_{\mat M}$ at every score, preserving $\fn B$ and
hence $\fn F_r$ (Appendix~\ref{app:budget}).
\end{proof}

Neither equivariance nor Assumption~\ref{assump:image} enters the rank
formula. The normalized table alone determines the minimum,
even when the same endpoint admits more than one depth.

\begin{corollary}[Depth invariance of minimum head count]\label{cor:depth-inv}
Let $\fn F_r=\fn B^{\circ r}$ have invertible drift. Suppose
$\widetilde{\fn B}^{\circ s}=\fn F_r$ at another depth $s\geq1$.
Then $\widetilde{\mat V}^{s}=\mat V^r$ and
$\widetilde{\mat V}^{-1}\widetilde{\fn B}=\mat V^{-1}\fn B$.
Consequently, at a fixed value width $d_v$,
the minimum head count is the same at every realizable depth.
\end{corollary}

By Theorem~\ref{thm:loop-id}, different depths are possible
only if every realization fails Assumption~\ref{assump:image}.

\begin{example}[One endpoint at depths three and four]
Appendix~\ref{app:two-depths} constructs two bias-free layers
$\fn B_3$ and $\fn B_4$ with invertible drifts. Both fail
Assumption~\ref{assump:image} and realize the same endpoint
at different depths, $\fn F_3=\fn B_3^{\circ 3}=\fn B_4^{\circ 4}=\fn F_4$.
At value width $d_v=1$, the minimum head count is six at
both depths.
\end{example}

\subsection{Minimum head count for a fixed score orbit}\label{sec:required}
Fix input and output representations $\rin$ and $\rout$ of a
finite group $\namedset G$ on $\namedset E=\R^{d_c}$ and a realizable score
matrix $\mat M$. What is the minimum head count for a bias-free
$(\rin,\rout)$-equivariant single layer with invertible drift
whose active scores are exactly the orbit of $\mat M$ under
$\rin$? The function and the OV matrices are free to vary.

\begin{theorem}[Minimum head count on one score orbit]\label{thm:orbit-rank}
For $n\geq3$ and a realizable $\mat M$, a single bias-free
$(\rin,\rout)$-equivariant self-attention layer with invertible drift
and active score set $\namedset O=\namedset G\cdot\mat M$ exists
if and only if $\rin$ and $\rout$ are isomorphic as
representations of $\namedset G$. In this case, the minimum
number of heads needed for this orbit at value width $d_v$
is $|\namedset O|\lceil\kappa(\namedset E)/d_v\rceil$, where
$\namedset S:=\Stab_{\namedset G}(\mat M)$ is the stabilizer
of $\mat M$ and
\[
 \kappa(\namedset E)=
 \min_{\namedset U\subseteq\namedset E}
 \left\{\dim\namedset U\,\middle|\,
 \begin{array}{@{}l@{}}
  \rin(s)\namedset U=\namedset U\ \ (\forall s\in\namedset S),\\
  \sum_{g\in\namedset G}\rin(g)\namedset U=\namedset E
 \end{array}\right\}.
\]
\end{theorem}

\paragraph{Computing $\kappa(\namedset E)$.}
We can find the minimum in Theorem~\ref{thm:orbit-rank} by counting
irreducible summands.
Let $\namedset V$ be a real representation of the stabilizer $\namedset S$.
The induced representation $\Ind_{\namedset S}^{\namedset G}\namedset V$
has one copy of $\namedset V$ per score.
Appendix~\ref{app:minproof} shows that $\kappa(\namedset E)$ is the smallest
$\dim\namedset V$ for which $\Ind_{\namedset S}^{\namedset G}\namedset V$ contains
at least as many copies of each irreducible representation
of $\namedset G$ as the input representation $\rin$ does.

For each distinct real irreducible
representation $\tau$ of $\namedset S$, let $\namedset V_\tau$ denote
its representation space and $n_\tau$ its multiplicity in $\namedset V$.
Then \(\namedset V\simeq\bigoplus_\tau\namedset V_\tau^{\oplus n_\tau}\)
and \(\dim\namedset V=\sum_\tau n_\tau\dim\namedset V_\tau\).
For each real irreducible representation $\pi$ of $\namedset G$,
let $m_\pi$ count its copies in $\rin$. Write $a_{\pi\tau}$ for its multiplicity
in the representation $\Ind_{\namedset S}^{\namedset G}\tau$ induced from $\tau$.
Inducing $n_\tau$ copies of each $\tau$ gives $\sum_\tau a_{\pi\tau}n_\tau$
copies of $\pi$. We need at least $m_\pi$ copies for every
$\pi$. Minimizing the dimension of $\namedset V$ subject
to these requirements gives
\[
 \begin{aligned}
 \kappa(\namedset E)=\min_{n_\tau\in\mathbb Z_{\geq0}}\quad
 &\sum_\tau n_\tau\dim\namedset V_\tau\\
 \text{subject to}\quad
 &\sum_\tau a_{\pi\tau}n_\tau\geq m_\pi
 \quad\text{for every }\pi.
 \end{aligned}
\]

\subsection{Exponential growth of head counts}\label{sec:sign-flips}

Section~\ref{sec:count} fixes the endpoint and
Section~\ref{sec:required} fixes a score orbit. Here we fix
the input action and one required active score $\mat M$.
As the number $r$ of calls varies, the endpoint and output
action may change. With invertible drift and under
Assumption~\ref{assump:image}, Theorem~\ref{thm:loop} requires
at least one head per score in $\namedset K_r\cdot\mat M$
for equivariance. We construct a stage group whose orbit
$\namedset K_r\cdot\mat M$ grows exponentially with depth.

For an integer $p>1$, let $\mat V$ fix coordinate $0$ in
$\R^{p+1}$ and cyclically permute coordinates $1,\ldots,p$
in that order. The input reflection flips coordinate $1$.
At the input to call $t$, the transported reflection flips
coordinate $1+((t-1)\bmod p)$. For $r\leq p$, each call adds
an independent flip. For $r>p$, the same $p$ flips repeat.
Take $\mat M$ to be the rank-one all-ones matrix. Entry $(0,i)$
of each orbit element records whether coordinate $i$ was
flipped, so each independent flip doubles the orbit. Thus,
for this drift, the minimum head count is bounded below by
\[
 |\namedset K_r\cdot\mat M|=2^{\min\{r,p\}}.
\]
Appendix~\ref{app:sign} gives the proof.
Section~\ref{sec:exp-sign-flips} tests the bound at $r=p$
for $p=2,3$.

\section{Experiments}\label{sec:experiments}
We empirically test our main predictions: black-box recovery of
the normalized layer, symmetry transport and OV balance in vision
models, minimum head counts for fixed functions, and exponential
orbit growth under cyclic transport. Full protocols and additional
tests on depth invariance and architecture coverage appear
in Appendix~\ref{app:experiments}.

\subsection{Recovering the normalized layer}\label{sec:exp-recovery}
Theorem~\ref{thm:loop-id} predicts that evaluating only the looped
endpoint $\fn F_r$ with invertible drift, even at unknown depth,
determines both the accumulated drift $\mat W=\mat V^r$
and the normalized layer $\fn C=\mat V^{-1}\fn B$. We test this as
a black box on a freely trained student from the $p=r=3$ sign-flip
task (Section~\ref{sec:sign-flips}). Querying $\fn F_r$ on constant
basis sequences reads off $\mat W$, and applying the scaled
probe~\eqref{eq:probe} on unseen Gaussian sequences estimates
$\fn C(\mat X)_1$ after undoing $\mat W$. Doubling $\lambda$
reduces the relative Frobenius error against the student's true
normalized layer by a factor of about four, matching the predicted
$O(\lambda^{-2})$ rate, and the recovered outputs closely match the
teacher's normalized layer as well (Appendix~\ref{app:probe-exp}).

\subsection{Symmetry transport in vision models}\label{sec:exp-vision}
\paragraph{Interventions on frozen layers.}
This paragraph describes an intervention experiment on real trained vision attention layers that replaces only the drift $\mat V$ without retraining the weights, directly validating the core prediction of Theorem~\ref{thm:loop}: for a two-call loop to be equivariant, the shared normalized layer $\fn C$ must be equivariant under both the original action $\rho_0$ and the transported second-stage action $\rho_1$.

We consider the dihedral group $D_4$, the group of all symmetries of a square image patch. It consists of 8 elements, including 4 rotations: $e$ ($0^\circ$), $r$ ($90^\circ$), $r^2$ ($180^\circ$), $r^3$ ($270^\circ$)
and 4 reflections: $s$, $rs$, $r^2s$, $r^3s$ (across the horizontal, vertical, and two diagonal axes). It is generated by a $90^\circ$ rotation $r$ and a reflection $s$. We take $9$ frozen 8-head $D_4$-equivariant attention layers trained on the Outex texture dataset~\citep{ojala2002outex} ($3$ head-orbit layouts across $3$ seeds), whose channels consist of $8$ copies of the regular representation of $D_4$. Factoring each layer as $\fn B_0 = \mat V_0 \fn C$, we keep the learned normalized layer $\fn C$ fixed and replace only the drift with either the identity matrix $\mat I$ or a reflection matrix $\mat T$ acting on only half of the channel copies (Appendix~\ref{app:outex}). 

In $D_4$, a reflection reverses a clockwise $90^\circ$ rotation into a counterclockwise $90^\circ$ rotation ($s r s = r^{-1}$). Therefore, after $\mat T$ is applied at Call~1, the symmetry action seen at Call~2, $\rho_1(g) = \mat T\rho_0(g)\mat T$, reverses the rotation direction on the reflected half of the channels while leaving the other half unchanged. Comparing $\rho_0$ and $\rho_1$, their mismatch generates a new transformation $\mat Z = \rho_0(r)\rho_1(r)^{-1}$: a $180^\circ$ half-turn on the reflected half of the channels that fixes the other half. For $g=r^ks^a$, the mismatch is $\rho_0(g)\rho_1(g)^{-1}=\mat Z^k$. Meanwhile, because $\mat T^2 = \mat I$, the original action $\rho_0$ is automatically restored after two calls. By Theorem~\ref{thm:loop}, two-call $D_4$-equivariance holds if and only if the normalized layer is not only $D_4$-equivariant, but also commutes with $\mat Z$.

We compare two $16$-head constructions without retraining. (1) \textbf{Duplicate}: $\frac{1}{2}(\fn C + \fn C)$. Although this assembles $16$ physical heads, it repeats the original $8$ scores and does not commute with $\mat Z$ (Theorem~\ref{thm:budget} certifies that the minimum head count remains $N=8$). (2) \textbf{Partners}: $\frac{1}{2}(\fn C + \mat Z\fn C\mat Z)$. Averaging the original layer equally with its $\mat Z$-conjugated ``symmetry partner'' completes the $\mat Z$-orbit so that it naturally commutes with $\mat Z$ (all 16 scores are distinct, giving a minimum head count of $N=16$; see Appendix~\ref{app:outex}).

\begin{table}[htbp]
\centering\footnotesize
\renewcommand{\arraystretch}{1}
\caption{Frozen Outex layers with 16 heads. We report the minimum head count $N$ and the maximum relative Frobenius equivariance error over eight symmetries at each call on 192 test images. Ranges are over nine checkpoints.}
\label{tab:outex-closure}
\setlength{\tabcolsep}{3pt}
\footnotesize
\begin{tabular}{@{}llrrr@{}}
\toprule
Drift & Second bank & $N$ & Call 1 & Call 2\\
\midrule
$\mat I$ & Duplicate & 8 & $<4{\times}10^{-15}$ & $<6{\times}10^{-15}$\\
$\mat I$ & Partners & 16 & $<4{\times}10^{-15}$ & $<4{\times}10^{-15}$\\
$\mat T$ & Duplicate & 8 & $<4{\times}10^{-15}$ & $[0.00054,0.570]$\\
$\mat T$ & Partners & 16 & $<4{\times}10^{-15}$ & $<4{\times}10^{-15}$\\
\bottomrule
\end{tabular}
\end{table}

All $4$ combinations (drift $\mat I$ or $\mat T$, Duplicate or Partners) strictly respect the transported equivariance at Call~1. However, under drift $\mat T$, Duplicate breaks equivariance at Call~2 under $90^\circ$ rotations and diagonal reflections for every checkpoint (errors up to $0.570$), showing that merely adding physical heads does not help; in contrast, Partners restores the Call-2 equivariance error for all eight $D_4$ group elements without any retraining (Table~\ref{tab:outex-closure}).

\begin{figure}[htbp]
\centering
\includegraphics[width=0.8\columnwidth]{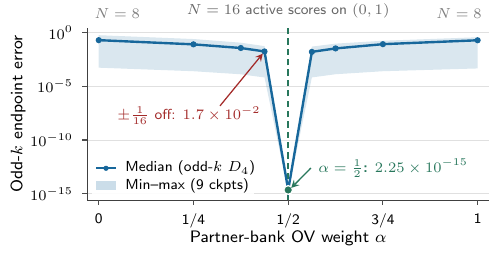}
\caption{Two-call equivariance error as a function of partner-bank weight $\alpha$. All interior weights have 16 active scores, but equal OV weights are necessary and sufficient for exact endpoint equivariance for these nine checkpoints (Appendix~\ref{app:outex-continuum}).}\label{fig:outex-balance}
\end{figure}

\paragraph{Balancing the OV matrices.}
Having all $16$ scores active is not enough on its own for two-call $D_4$-equivariance under drift $\mat T$: the OV weights of each head and its $\mat Z$-partner must also be exactly balanced.
Specifically, we test the OV covariance requirement~\eqref{eq:normalized} from Theorem~\ref{thm:loop} by introducing a mixing weight $\alpha \in [0, 1]$ between the original 8-head bank and its $\mat Z$-partner bank:
$$\fn C_\alpha = (1-\alpha)\fn C + \alpha \mat Z \fn C \mat Z, \qquad \fn B_\alpha = \mat T \fn C_\alpha.$$
Every interior $\alpha\in(0,1)$ keeps all sixteen
scores active, yet exact equivariance holds only at $\alpha=1/2$ since conjugating $\fn C_\alpha$ by $\mat Z$ swaps the two disjoint banks
(Figure~\ref{fig:outex-balance}). 
Appendix~\ref{app:outex-continuum} verifies
Assumption~\ref{assump:image} on all of $[0,1]$, making
$\alpha=1/2$ both necessary and sufficient. At balance, the layer
tracks the transported action through six calls.

\paragraph{End-to-end training.}
When trained from scratch, a single bank under identity drift stays
equivariant through both calls, whereas under $\mat T$ both a
single bank and two untied banks (16 heads) lose Call-2
equivariance and can flip predictions under $90^\circ$ rotations. Tying
the second bank via $\mat Z$ restores exact equivariance and
eliminates rotation flips without adding trainable parameters,
while its effect on test accuracy varies across head layouts
(Table~\ref{tab:outex-e2e}).

\subsection{Minimum head count for a fixed function}\label{sec:exp-budgets}
Theorem~\ref{thm:budget} predicts that the minimum head count of a
fixed endpoint is governed by its canonical normalized table rather
than the teacher's physical width. We test this with two depth-two
equivariant teachers that share the same drift, $d_k=d_v=1$, and
eight physical heads, splitting some aggregate OVs across
multiple heads. Teacher~A uses a four-score orbit, while Teacher~B
adds a fifth score fixed by both stage reflections. Because every
aggregate OV has rank one, Theorem~\ref{thm:budget} gives $N=4$ for
Teacher~A and $N=5$ for Teacher~B despite both having eight
physical heads.

Students restricted to the four-score orbit fit Teacher~A cleanly
with four heads, compressing the teacher's redundant heads to the
canonical minimum. On Teacher~B, however, those same students
plateau at a high error even with ten physical heads, since extra
heads on the four-score orbit cannot supply the missing fifth
score. Allowing the fifth score drives the median relative test MSE
to machine precision at five heads. For unconstrained students
fitting Teacher~B, the median error also drops sharply at five heads
(Figure~\ref{fig:cross-budget} and Table~\ref{tab:cross-width} in
Appendix~\ref{app:cross-exp}).

\subsection{Exponential growth of the score orbit}\label{sec:exp-sign-flips}
When the endpoint varies with depth, symmetry transport can expand
the required score orbit exponentially. At depth $r=p$, the cyclic
drift in Proposition~\ref{prop:sign} transports one reflection
across $p$ coordinates, generating an orbit of $2^p$ scores with
rank-one normalized OVs. At $d_k=d_v=1$, Theorem~\ref{thm:budget}
gives the exact minimum $N=2^p$ for each target, even if a student
learns a different drift. When we train freely parameterized
students on the full teacher outputs for $p=2$ ($N=4$) and $p=3$
($N=8$), the median relative test MSE drops sharply from $H=N-1$
to $H=N$, and nearly all threshold-width runs recover every teacher
score, confirming the predicted minimum head count $N=2^p$
(Table~\ref{tab:free-budgets} in Appendix~\ref{app:flip-exp};
protocol in Appendix~\ref{app:protocol}).

The learned solutions at $p=2$ and $H=4$ illustrate two
consequences of our theory. First, consistent with
Theorem~\ref{thm:loop-id}, the endpoint fixes $\fn C$ and
$\mat V^r$ rather than the single-step drift: three of the four
successful students learn drifts that approximately commute with
the input reflection (splitting the four scores into two two-score
orbits), while only the fourth matches the teacher's second-stage
flip on coordinate~$2$ (Appendix~\ref{app:flip-exp}). Second,
avoiding cyclic transport does not reduce the minimum head count:
Proposition~\ref{prop:sign} generates the $2^p$-score target,
after which Theorem~\ref{thm:budget} fixes $N=2^p$ from $\fn C$
alone, independently of the student's drift. Finally,
Theorem~\ref{thm:budget} concerns exact realization, while
finite-sample test errors also reflect optimization variability.

\section{Conclusion}\label{sec:conclusion}

In looped self-attention with at least three tokens, the
endpoint determines the accumulated drift and the effective
layer even when the depth is unknown. With invertible drift
and a non-degenerate image, the loop is equivariant exactly
when successive calls transport the input action to the
prescribed output action. For finite groups, we use endpoint
identification to derive a depth-dependent lower bound on
the number of equivariant architectures needed to cover all
realizable equivariant endpoints. For a given endpoint with
invertible drift, the minimum head count at fixed value width
is the same at every realizable depth. A natural next step is
to determine whether endpoint equivariance still forces
each call to transport the channel action when the shared
layer includes a residual connection.

\section*{Impact Statement}
This paper analyzes the mathematical conditions under which weight-tied self-attention layers preserve prescribed symmetries. The results are theoretical and mainly inform the design and analysis of recurrent attention architectures; we do not foresee direct negative societal consequences.

\section*{AI Use Statement}
The ideas, theorems, and experimental designs are our own.
GPT-6.2/6.3 Astra helped us in the Lean formulations and the implementation of numerical experiments.

\phantomsection
\addcontentsline{toc}{section}{References}
\bibliography{references}

@article{fefferman1994reconstructing,
  author = {Fefferman, Charles},
  title = {Reconstructing a Neural Net from its Output},
  journal = {Revista Matem{\'a}tica Iberoamericana},
  volume = {10},
  number = {3},
  pages = {507--555},
  year = {1994}
}

@inproceedings{cohen2016group,
  author = {Cohen, Taco S. and Welling, Max},
  title = {Group Equivariant Convolutional Networks},
  booktitle = {Proceedings of the 33rd International Conference on Machine Learning},
  year = {2016}
}

@inproceedings{dehghani2019universal,
  author = {Dehghani, Mostafa and Gouws, Stephan and Vinyals, Oriol and Uszkoreit, Jakob and Kaiser, {\L}ukasz},
  title = {Universal Transformers},
  booktitle = {International Conference on Learning Representations},
  year = {2019}
}

@inproceedings{bai2019deep,
  author = {Bai, Shaojie and Kolter, J. Zico and Koltun, Vladlen},
  title = {Deep Equilibrium Models},
  booktitle = {Advances in Neural Information Processing Systems},
  volume = {32},
  year = {2019}
}

@inproceedings{brunner2020identifiability,
  author = {Brunner, Gino and Liu, Yang and Pascual, Dami{\'a}n and Richter, Oliver and Ciaramita, Massimiliano and Wattenhofer, Roger},
  title = {On Identifiability in Transformers},
  booktitle = {International Conference on Learning Representations},
  year = {2020}
}

@inproceedings{rolnick2020reverse,
  author = {Rolnick, David and K{\"o}rding, Konrad P.},
  title = {Reverse-Engineering Deep {ReLU} Networks},
  booktitle = {Proceedings of the 37th International Conference on Machine Learning},
  year = {2020}
}

@inproceedings{fuchs2020se3,
  author = {Fuchs, Fabian B. and Worrall, Daniel E. and Fischer, Volker and Welling, Max},
  title = {{SE(3)}-Transformers: {3D} Roto-Translation Equivariant Attention Networks},
  booktitle = {Advances in Neural Information Processing Systems},
  volume = {33},
  year = {2020}
}

@inproceedings{romero2021group,
  author = {Romero, David W. and Cordonnier, Jean-Baptiste},
  title = {Group Equivariant Stand-Alone Self-Attention for Vision},
  booktitle = {International Conference on Learning Representations},
  year = {2021}
}

@inproceedings{hutchinson2021lietransformer,
  author = {Hutchinson, Michael and Le Lan, Charline and Zaidi, Sheheryar and Dupont, Emilien and Teh, Yee Whye and Kim, Hyunjik},
  title = {{LieTransformer}: Equivariant Self-Attention for {Lie} Groups},
  booktitle = {Proceedings of the 38th International Conference on Machine Learning},
  year = {2021}
}

@inproceedings{finzi2021practical,
  author = {Finzi, Marc and Welling, Max and Wilson, Andrew Gordon},
  title = {A Practical Method for Constructing Equivariant Multilayer Perceptrons for Arbitrary Matrix Groups},
  booktitle = {Proceedings of the 38th International Conference on Machine Learning},
  year = {2021}
}

@inproceedings{godfrey2022symmetries,
  author = {Godfrey, Charles and Brown, Davis and Emerson, Tegan and Kvinge, Henry},
  title = {On the Symmetries of Deep Learning Models and their Internal Representations},
  booktitle = {Advances in Neural Information Processing Systems},
  volume = {35},
  year = {2022}
}

@inproceedings{giannou2023looped,
  author = {Giannou, Angeliki and Rajput, Shashank and Sohn, Jy-Yong and Lee, Kangwook and Lee, Jason D. and Papailiopoulos, Dimitris},
  title = {Looped Transformers as Programmable Computers},
  booktitle = {Proceedings of the 40th International Conference on Machine Learning},
  year = {2023}
}

@inproceedings{yang2024looped,
  author = {Yang, Liu and Lee, Kangwook and Nowak, Robert D. and Papailiopoulos, Dimitris},
  title = {Looped Transformers are Better at Learning Learning Algorithms},
  booktitle = {International Conference on Learning Representations},
  year = {2024}
}

@inproceedings{fan2025looped,
  author = {Fan, Ying and Du, Yilun and Ramchandran, Kannan and Lee, Kangwook},
  title = {Looped Transformers for Length Generalization},
  booktitle = {International Conference on Learning Representations},
  year = {2025}
}

@inproceedings{saunshi2025reasoning,
  author = {Saunshi, Nikunj and Dikkala, Nishanth and Li, Zhiyuan and Kumar, Sanjiv and Reddi, Sashank J.},
  title = {Reasoning with Latent Thoughts: On the Power of Looped Transformers},
  booktitle = {International Conference on Learning Representations},
  year = {2025}
}

@inproceedings{geiping2025scaling,
  author = {Geiping, Jonas and McLeish, Sean and Jain, Neel and Kirchenbauer, John and Singh, Siddharth and Bartoldson, Brian R. and Kailkhura, Bhavya and Bhatele, Abhinav and Goldstein, Tom},
  title = {Scaling up Test-Time Compute with Latent Reasoning: A Recurrent Depth Approach},
  booktitle = {Advances in Neural Information Processing Systems},
  volume = {38},
  year = {2025}
}

@inproceedings{shahverdi2026identifiable,
  author = {Shahverdi, Vahid and Marchetti, Giovanni Luca and B{\"o}kman, Georg and Kohn, Kathl{\'e}n},
  title = {Identifiable Equivariant Networks Are Layerwise Equivariant},
  booktitle = {Proceedings of the 43rd International Conference on Machine Learning},
  series = {Proceedings of Machine Learning Research},
  volume = {306},
  pages = {109720--109733},
  publisher = {PMLR},
  year = {2026}
}

@article{ong2026inherent,
  author = {{\^O}ng, T{\={i}}kun and B{\"o}kman, Georg},
  title = {Inherent Trade-offs when Enforcing Correct Data Symmetries in Multi-head Self-attention},
  journal = {arXiv preprint arXiv:2608.30417},
  year = {2026}
}

@inproceedings{sesodia2026inside,
  author = {Sesodia, Magnus and Sock, Juil and Torr, Philip and Schroeder de Witt, Christian},
  title = {Inside the Loop: A Mechanistic Study of Looped Transformers on Permutation Traversal},
  booktitle = {Advances in Neural Information Processing Systems},
  year = {2026}
}

@inproceedings{nordstrom2026quick,
  author = {Nordstr{\"o}m, David and Edstedt, Johan and Kahl, Fredrik and B{\"o}kman, Georg},
  title = {Quick {ViTs}: Speeding up Vision Transformers Through Equivariance},
  booktitle = {European Conference on Computer Vision},
  pages = {579--597},
  doi = {10.1007/978-3-032-37044-0_32},
  year = {2026}
}

@article{ong2026unified,
  author = {{\^O}ng, T{\={i}}kun and B{\"o}kman, Georg},
  title = {A Unified Framework for Vision Transformers Equivariant to Discrete Subgroups of {$\mathrm{O}(2)$}},
  journal = {arXiv preprint arXiv:2606.27864},
  year = {2026}
}

@inproceedings{ojala2002outex,
  author = {Ojala, Timo and M{\"a}enp{\"a}{\"a}, Topi and Pietik{\"a}inen, Matti and Viertola, Jaakko and Kyll{\"o}nen, Juha and Huovinen, Sami},
  title = {{Outex}: New Framework for Empirical Evaluation of Texture Analysis Algorithms},
  booktitle = {International Conference on Pattern Recognition},
  year = {2002}
}

@article{konda2026identifiability,
  author = {Konda, Pranav Venkata},
  title = {The Identifiability and Observability of Deep Normalized Attention},
  journal = {arXiv preprint arXiv:2610.09620},
  year = {2026}
}

@article{sarangi2026probes,
  author = {Sarangi, Soutrik and Sverdlov, Yonatan and Dayan, Adir and Maron, Haggai and Dym, Nadav},
  title = {Finite Probes Suffice: Identifiability and Universality for Weight-Space Learning},
  journal = {arXiv preprint arXiv:2609.33901},
  year = {2026}
}
\bibliographystyle{\venueBst}

\clearpage
\onecolumn
\appendix
% Restated theorems keep their original numbers. New results use the appendix letter.
\setcounter{theorem}{0}
\renewcommand{\thetheorem}{\thesection.\arabic{theorem}}
\renewcommand{\theHtheorem}{appendix.\arabic{theorem}}
\setcounter{corollary}{0}
\renewcommand{\thecorollary}{\thesection.\arabic{corollary}}
\renewcommand{\theHcorollary}{appendix.\arabic{corollary}}
\addtocontents{toc}{\protect\setcounter{tocdepth}{2}}
\phantomsection
\pdfbookmark[0]{Appendix Contents}{appendix.contents}
\section*{Appendix Contents}
\makeatletter
\@starttoc{toc}
\makeatother
\setcounter{tocdepth}{2}

\section{Related Work}\label{sec:related}
\paragraph{Looped transformers and recurrent depth.}
Universal Transformers \citep{dehghani2019universal} and Deep Equilibrium Models \citep{bai2019deep} share parameters across depth. Subsequent work shows that looped transformers can emulate general-purpose computers \citep{giannou2023looped}, learn iterative algorithms in context \citep{yang2024looped}, improve length generalization \citep{fan2025looped}, and scale latent reasoning at inference time \citep{geiping2025scaling,saunshi2025reasoning}, while mechanistic studies trace their internal loop trajectories \citep{sesodia2026inside}. For a fixed endpoint with invertible drift, we show that the minimum head count at a fixed value width is the same at every realizable depth (Corollary~\ref{cor:depth-inv}).

\paragraph{Group-equivariant architectures and self-attention.}
Equivariant CNNs, MLPs, and attention layers build symmetry directly into every block \citep{cohen2016group,finzi2021practical,fuchs2020se3,romero2021group,hutchinson2021lietransformer}. In Vision Transformers on square images, rotations by multiples of $90^\circ$ permute patch positions (which pure attention preserves automatically) while acting linearly on feature channels \citep{nordstrom2026quick,ong2026unified}. \citet{ong2026inherent} characterize single-layer channel equivariance and show that each polynomially parameterized equivariant architecture can cover at most one irreducible component in a reduced parameter space. For looped attention, we prove a depth-dependent coverage lower bound by separating endpoints that cannot share a real-analytic architecture (Section~\ref{sec:architecture-cover}).

\paragraph{Identifiability and internal symmetries.}
Prior work studies functional identifiability in analytic MLPs
\citep{fefferman1994reconstructing} and ReLU networks
\citep{rolnick2020reverse}, and internal symmetries via
intertwiner groups \citep{godfrey2022symmetries}.
Under an identifiability assumption, \citet{shahverdi2026identifiable}
connect end-to-end equivariance to layerwise-equivariant parameterizations.
In transformers, a single input can leave attention weights
undetermined \citep{brunner2020identifiability}.
\citet{konda2026identifiability} studies generic recovery of effective
scores and the combined value map in deep single-head attention.
\citet{sarangi2026probes} study finite probes and hidden responses.
For $n\geq3$ tokens, we prove that the exact endpoint of looped multi-head attention
determines the effective table.
With invertible drift, we also recover the normalized table.
If the non-degenerate image assumption holds as well, we recover the depth
and the normalized stage tables.

\section{Proofs of Main Results and Extensions}\label{app:proofs}

\subsection{Proof of Theorem~\ref{thm:loop-id}: looped identification}\label{app:loop-id-proof}\label{app:new-id}
\begin{restatedtheorem}{\ref{thm:loop-id} (Identification)}
Let $n\geq3$, let $\fn B$ be a bias-free self-attention layer
with drift $\mat V$, and let $\fn F_r=\fn B^{\circ r}$ for some
unknown $r\geq1$.
\begin{enumerate}[label=(\roman*),leftmargin=*,nosep]
\item For arbitrary $\mat V$, the endpoint determines the
accumulated drift $\mat W=\mat V^r$ and the canonical table
of the effective layer $\fn B_{\mathrm{eff}}=\mat V^{r-1}\fn B$,
given by $\mat M\mapsto\mat D_{\mat M}=\mat V^{r-1}\mat R_{\mat M}$.
\item If $\mat V$ is invertible, the endpoint also determines
the canonical table of the normalized layer $\fn C=\mat V^{-1}\fn B$.
\item If, in addition, $\fn B$ satisfies Assumption~\ref{assump:image},
the normalized endpoint $\mat W^{-1}\fn F_r$ alone determines
the depth $r$ and the canonical tables of the normalized
stages $\fn C_0,\ldots,\fn C_{r-1}$ in order.
\end{enumerate}
\end{restatedtheorem}

\begin{proof}
\emph{(i) Accumulated drift and effective layer.}
On a constant sequence with token $\vec x$, the endpoint returns
the constant token $\mat V^r\vec x$, determining $\mat W=\mat V^r$.
Fix $\mat X=(\vec x_1,\ldots,\vec x_n)$ and a position $i$.
To recover column $i$ of the effective layer, set
$\vec y_\ell=\lambda\vec x_i+\lambda^{-1}\vec x_\ell$ and
$\mat Y_\lambda=(\vec y_\ell)_{\ell=1}^n$, with $\lambda\to+\infty$.
For a score $\mat M$, the logit in row $k$ and column $\ell$ is
\[
 \vec y_k^\top\mat M\vec y_\ell
 =a_k(\lambda)+\vec x_i^\top\mat M\vec x_\ell
       +\lambda^{-2}\vec x_k^\top\mat M\vec x_\ell,
\]
where $a_k(\lambda)$ is independent of $\ell$ and cancels in softmax.
By smoothness, the weights in each row differ from the weights in
row $i$ on $\mat X$ by $O(\lambda^{-2})$. They sum to one, so
the common term $\lambda\vec x_i$ passes through exactly.
The error in averaging the terms $\lambda^{-1}\vec x_\ell$
is therefore $O(\lambda^{-3})$. Summing over heads gives
\[
 \fn B(\mat Y_\lambda)_k
 =\lambda\mat V\vec x_i+\lambda^{-1}\fn B(\mat X)_i+O(\lambda^{-3}).
\]
If each token is $\vec z_\lambda+O(\lambda^{-3})$, every attention
row is a convex combination of these tokens and has the same form.
A further call thus returns $\mat V\vec z_\lambda+O(\lambda^{-3})$
at every position. Iteration proves~\eqref{eq:probe}. Thus for any $k$,
\[
 \fn B_{\mathrm{eff}}(\mat X)_i
 =\lim_{\lambda\to+\infty}\lambda
   \bigl(\fn F_r(\mat Y_\lambda)_k-\lambda\mat W\vec x_i\bigr).
\]
This recovers the effective layer without knowing $r$ or inverting $\mat V$.
Single-layer identification then gives the effective table
\citep[Theorem~3]{ong2026inherent}.

\smallskip
\noindent\emph{(ii) Normalized layer.}
If $\mat V$ is invertible, then
$\mat W^{-1}\fn B_{\mathrm{eff}}=\mat V^{-1}\fn B=\fn C$.
Thus the normalized table is determined as well.

\smallskip
\noindent\emph{(iii) Depth and ordered stages.}
Choose $\namedset Y$ as in Assumption~\ref{assump:image}.
Writing $\fn C_t=\mat V^{-(t+1)}\fn B\mat V^t$ gives
\[
 \fn T:=\mat W^{-1}\fn F_r=\fn C_{r-1}\circ\cdots\circ\fn C_0 .
\]
Each stage has drift $\mat I$. Moreover, $\mat V^t$ maps
$\namedset Y$ bijectively onto itself, so
$\fn C_t(\namedset Y)=\mat V^{-(t+1)}\fn B(\namedset Y)$
contains a nonempty relatively open subset of $\namedset Y$.

Starting with $\fn G_0=\fn T$, write
$\fn G_t=\fn G_{t+1}\circ\fn C_t$ for $t<r$, with
$\fn G_r=\mathrm{id}$. For any nonempty remainder the argument
in (i) applies to its first stage, since every subsequent drift
is $\mat I$. Thus
\[
 \fn C_t(\mat X)_i=\lim_{\lambda\to+\infty}\lambda
 \bigl(\fn G_t(\mat Y_\lambda)_k-\lambda\vec x_i\bigr)
 \qquad(\mat X\in\namedset Y).
\]
Since $\namedset X_2\subseteq\namedset Y$, this determines the full
table of $\fn C_t$ by Section~\ref{sec:single-layer}.
The identity $\fn G_{t+1}(\fn C_t(\mat X))=\fn G_t(\mat X)$
now determines $\fn G_{t+1}$ on $\fn C_t(\namedset Y)$.
Real analyticity on the connected space $\namedset Y$ determines
it on all of $\namedset Y$. Only the given factorization needs
the image condition for this uniqueness argument.

Finally, at zero every attention row is uniform and the value
vectors vanish. Since each stage has identity drift, its derivative
sends a perturbation $(\vec h_1,\ldots,\vec h_n)$ to the constant
sequence with token $n^{-1}\sum_i\vec h_i$. This averaging map
is idempotent, so it is the derivative of every nonempty remainder.
It annihilates the nonzero mean-zero perturbations in
$\namedset X_2$, whereas the identity preserves them. The first
identity remainder therefore occurs at step $r$, determining
the depth from $\fn T$ alone.
\end{proof}

\phantomsection
\paragraph{One endpoint at depths three and four.}\label{app:two-depths}
Write $\mat X=(x,y,z,w)$ by channel rows and let $\bar u$ repeat
the mean of $u$ across tokens. For scalar attention set
$\fn f=(\fn A_{-2}+\fn A_2)/2$. Define
\[
 \fn C(\mat X)=(\bar x,\fn f(y),\fn f(z),\bar w),\qquad
 \mat V_3\mat X=-(y,z,x,w),\qquad
 \mat V_4\mat X=(y,z,w,-x).
\]
Both layers $\fn B_j=\mat V_j\fn C$ have invertible drift.
Two constant rows confine each image to a proper subspace of
either $\namedset Y$, so both layers fail Assumption~\ref{assump:image}.
Before averaging, $\fn f$ acts once on $y$ and twice on $z$.
All rows are constant after three calls, so the fourth call of
$\fn B_4$ acts by $\mat V_4$. Oddness of $\fn f$ gives
\[
 \fn B_3^{\circ3}(\mat X)=\fn B_4^{\circ4}(\mat X)
 =-(\bar x,\overline{\fn f(y)},\overline{\fn f(\fn f(z))},\bar w).
\]
The normalized table has one rank-two OV at score zero and four
rank-one OVs. At $d_v=1$, \eqref{eq:N} gives six heads at both
depths. Appendix~\ref{app:depth-example} traces the calls and
reports the numerical verification.

\subsection{Proof of Theorem~\ref{thm:loop}: characterization of looped equivariance}\label{app:transport}
\begin{restatedtheorem}{\ref{thm:loop} (Equivariance)}
Let $n\geq3, r\geq 1$. Suppose that $\mat V$ is invertible
and Assumption~\ref{assump:image} holds. Then $\fn F_r$ is
$(\rin,\rout)$-equivariant if and only if both conditions hold.
\begin{enumerate}[nosep,leftmargin=*]\setlength{\itemsep}{1pt}\setlength{\parskip}{0pt}
 \item (Endpoint compatibility). $\rho_r=\rout$,
 or equivalently,
 \begin{equation*}
  \mat V^r\rin(g)=\rout(g)\mat V^r
  \quad\text{for all }g\in\namedset G.
  \tag{\ref{eq:end}}
 \end{equation*}
 \item (Equivariance at each stage). For $1\leq t\leq r$,
 call~$t$ of $\fn B$ is $(\rho_{t-1},\rho_t)$-equivariant.
 By~\eqref{eq:single}, this means that for every $g\in\namedset G$
 and every score matrix $\mat M$,
 \begin{equation*}
  \mat R_{\rho_{t-1}(g)\cdot\mat M}
  =\rho_t(g)\mat R_{\mat M}\rho_{t-1}(g)^{-1}.
  \tag{\ref{eq:raw}}
 \end{equation*}
This condition is equivalent to $\namedset K_r$-equivariance
of the normalized layer $\fn C=\mat V^{-1}\fn B$, where
we define the \emph{stage group} by
\begin{equation*}
 \namedset K_r:=\big\langle\rho_j(\namedset G)\mid 0\leq j<r\big\rangle .
 \tag{\ref{eq:phases}}
\end{equation*}
\end{enumerate}
The two conditions are sufficient without
Assumption~\ref{assump:image}.
\end{restatedtheorem}

\begin{proof}
Composing the $r$ stage identities yields
$\fn F_r\rin(g)=\rho_r(g)\fn F_r$. Thus $\rho_r=\rout$
gives sufficiency without Assumption~\ref{assump:image}.

Conversely, assume endpoint equivariance and fix
$\mat P=\rin(g)$ and $\mat Q=\rout(g)$. Evaluating on the
constant sequence with token $\vec x$ yields
$\mat W\mat P\vec x=\mat Q\mat W\vec x$ for every $\vec x$.
Hence $\mat W\mat P=\mat Q\mat W$, proving~\eqref{eq:end}.
It remains to prove $\namedset K_r$-equivariance of $\fn C$.
For $\fn T=\mat W^{-1}\fn F_r$ we obtain
\[
 \fn T\mat P=\mat W^{-1}\mat Q\fn F_r=\mat P\fn T.
\]
The conjugate layer $\widetilde{\fn B}=\mat P\fn B\mat P^{-1}$
is a bias-free layer by~\eqref{eq:score-action}. It has drift
$\widetilde{\mat V}=\mat P\mat V\mat P^{-1}$ and satisfies the
same image condition because $\mat P$ acts bijectively on
$\namedset Y$. Its normalized endpoint and stages are
\[
 \widetilde{\mat V}^{-r}\widetilde{\fn B}^{\circ r}
 =\mat P\fn T\mat P^{-1}=\fn T,\qquad
 \widetilde{\fn C}_j=\mat P\fn C_j\mat P^{-1}.
\]
By Theorem~\ref{thm:loop-id}(iii), equality of normalized endpoints
identifies the ordered stage tables. Hence
$\mat P\fn C_j\mat P^{-1}=\fn C_j$ for each $0\leq j<r$.
Conjugating by $\mat V^j$ shows that $\fn C$ commutes with
$\rho_j(g)=\mat V^j\mat P\mat V^{-j}$, and therefore with
$\namedset K_r$. By~\eqref{eq:single}, this is equivalent to
\begin{equation*}
 \mat U_{\mat P\cdot\mat M}=\mat P\mat U_{\mat M}\mat P^{-1}
 \qquad(\mat P\in\namedset K_r,\ \mat M\text{ any score}).
 \tag{\ref{eq:normalized}}
\end{equation*}
Finally, $\mat V\rho_{t-1}(g)=\rho_t(g)\mat V$ and $\fn B=\mat V\fn C$,
so commutation with $\rho_{t-1}(g)$ is equivalent to
$\fn B\rho_{t-1}(g)=\rho_t(g)\fn B$ for $1\leq t\leq r$.
This gives~\eqref{eq:raw}.
\end{proof}

\subsection{Checking the non-degenerate image assumption}\label{app:image}

\begin{proposition}[Full-width image criterion]\label{prop:full-width-image}
Let $n\ge 3$, $d_c=Hd_v$, and suppose that the total OV matrix $\mat V$ is invertible. Then $\fn B(\namedset X_2)$ contains a nonempty relatively open subset of $\namedset X_2$ if and only if every physical head satisfies
\[
 \mat M_h+\mat M_h^\top\ne0.
\]
\end{proposition}

\begin{proof}
On $(x_1,x_2,\ldots,x_2)$, put $u=x_1-x_2$ and
$L(s)=(1+(n-1)e^{-s})^{-1}$. Head $h$ averages the tokens as
$x_2+L(s_{h,i})u$, where $s_{h,i}=x_i^\top\mat M_hu$
for $i=1,2$. If $\mat M_h$ is skew-symmetric, then
$s_{h,1}-s_{h,2}=u^\top\mat M_hu=0$. The output difference lies in
$\sum_{j\ne h}\im\mat R_j$, of dimension at most $(H-1)d_v<d_c$,
so the image has empty relative interior.

Conversely, if no score is skew-symmetric, choose $w$ outside the zero
sets of the finitely many nonzero forms $q_h(w)=w^\top\mat M_hw$.
At $(x_1,x_2)=(tw,-tw)$ the gaps are $\pm2t^2q_h(w)$.
As $t\to\infty$, $uL'(s_{h,i})\mathrm D s_{h,i}\to0$ by exponential
decay. The limiting Jacobian applies the stacked value map
$\mat W_{\mathrm V}$, swaps the two value blocks precisely for heads
with $q_h(w)<0$, then applies the concatenated output map
$\mat W_{\mathrm O}$. Both maps are square and invertible since
$d_c=Hd_v$ and $\mat W_{\mathrm O}\mat W_{\mathrm V}=\mat V$.
The inverse function theorem now applies for large finite $t$.
\end{proof}

\begin{proposition}[Jacobian test for arbitrary head widths]\label{prop:jacobian}
Let $n\geq3$ and let $\fn B$ be a bias-free layer with invertible
drift $\mat V$. Define the cubic map
\[
 H(v):=\sum_{\mat M\in\suppM}(v^\top\mat Mv)\mat R_{\mat M}v.
\]
If $\mathrm DH(w)$ is invertible for some $w\in\namedset E$, then
$\fn B(\namedset X_2)$ contains a nonempty relatively open subset of
$\namedset X_2$.
\end{proposition}

\begin{proof}
Write the input as $(a,b,\ldots,b)$ with $a=b+v$, and let
$L(s)=(1+(n-1)e^{-s})^{-1}$.
Writing $y_a,y_b$ for the two output tokens gives
\[
 y_b=\mat V b+\sum_{\mat M} L(b^\top\mat M v)\mat R_{\mat M}v,\qquad
 y_a-y_b=\sum_{\mat M}[L((b+v)^\top\mat M v)-L(b^\top\mat M v)]\mat R_{\mat M}v .
\]
The linear term in the Taylor expansion of $L$ contributes
$L'(0)H(v)$ to $y_a-y_b$. All remaining terms have total degree
at least five in $(b,v)$. At $(0,\varepsilon w)$ the derivative
in the output coordinates $(y_b,y_a-y_b)$ is consequently
\begin{equation}\label{eq:relative-derivative}
 \begin{pmatrix}
  \mat V+O(\varepsilon^2) & \mat V/n+O(\varepsilon^2)\\
  O(\varepsilon^4) & \varepsilon^2 L'(0)\,\mathrm DH(w)+O(\varepsilon^4)
 \end{pmatrix},\qquad L'(0)=(n-1)/n^2 .
\end{equation}
Dividing the lower block row by $\varepsilon^2$ gives a block
upper triangular limit with invertible diagonal blocks $\mat V$
and $L'(0)\mathrm DH(w)$. The Jacobian is therefore invertible
for small $\varepsilon>0$, proving the claim by the inverse
function theorem.
\end{proof}

\subsection{Proof of Theorem~\ref{thm:architecture-cover}: architecture coverage for finite groups}\label{app:architecture-cover}
\begin{restatedtheorem}{\ref{thm:architecture-cover} (Architecture coverage for finite groups)}
For every $r\geq1$, the minimum number of architectures satisfies
\begin{equation*}\tag{\ref{eq:architecture-cover}}
 A_r\geq L+B\bigl(N_r(\Pi)-1\bigr).
\end{equation*}
For endpoints with invertible drift, the bound becomes
$A_r^{\mathrm{inv}}\geq L_{\mathrm{inv}}+B(N_r(\Pi)-1)$.
\end{restatedtheorem}

\begin{proof}
\textbf{1. Maximal head configurations.}
Work in an orthonormal basis for an inner product averaged over
$\namedset G$. This fixed change of basis preserves ranks and
analyticity and makes the score action conjugation.
Let $\mat P_\alpha$ project orthogonally onto the individual
irreducible copies in Section~\ref{sec:cover-bound}.
For a given configuration, choose sets of copies
$\namedset I_h,\namedset J_h$ with the prescribed score and effective
OV types of head $h$. Put $k_\alpha=\#\{h:\alpha\in\namedset J_h\}$
and take
\[
 \mat M_h=h\sum_{\alpha\in\namedset I_h}\mat P_\alpha,\qquad
 \mat R_h=\sum_{\alpha\in\namedset J_h}k_\alpha^{-1}\mat P_\alpha.
\]
Both matrices have rank at most $d$ and commute with the group,
so the layer and its endpoint are equivariant. The drift
$\mat V=\sum_{\alpha:k_\alpha>0}\mat P_\alpha$ is a projection,
and $\mat D_h=\mat V^{r-1}\mat R_h=\mat R_h$. For a configuration
counted by $L_{\mathrm{inv}}$, choose the $\namedset J_h$ to
partition the copies, giving $\mat V=\mat I$.

The $H$ scores are distinct and all effective OVs are nonzero.
Thus Theorem~\ref{thm:loop-id}(i) determines the $H$ pairs
$(\mat M_h,\mat D_h)$ up to permutation in any $H$-head realization.
Suppose an equivariant analytic family realizes this endpoint at
$\vec\theta_*$. Distinctness and activity persist nearby.
Conjugating by any $\rho(g)$ preserves the endpoint and hence
permutes the pairs. The permutation is locally constant by
distinctness and is the identity at $\vec\theta_*$. Analyticity
on the connected parameter space $\R^{d_a}$ therefore forces
each $\mat M_h$ and $\mat D_h$ to commute with every $\rho(g)$
throughout the family.

For $\mat A=\mat M_h$ or $\mat D_h$, the multiplicity of $\namedset U_i$
in its image is $\rank(\mat A|_{\namedset E_i})/\dim\namedset U_i$.
Each restriction attains its maximum rank on an open dense set,
by nonvanishing of a maximal minor. Hence the maxima occur
simultaneously. The resulting type satisfies the width bound
and dominates every attained type componentwise, so at most one
maximal type can occur for each matrix. This fixes the pairing
of maximal types for each head and separates all $L$ configurations.

\paragraph{2. Drift permutations.}
For each full decomposition, take both lists of sets to be
partitions, with respective projectors $\mat P_h^{\mathrm M}$
and $\mat P_h^{\mathrm D}$. For each $\pi\in\Pi$ with $\pi^r=1$,
choose nonzero scales $s_i$ of distinct absolute values.
In orthonormal bases indexed by copy $a$ and coordinate $k$,
set
\[
 \mat V e_{i,a,k}=s_i e_{\pi(i),a,k},\qquad
 \mat M_h=\mat P_h^{\mathrm M},\qquad
 \mat R_h=\mat V\mat P_h^{\mathrm D}.
\]
The dimensions and multiplicities match by definition of $\Pi$.
The OVs sum to $\mat V$, and the accumulated drift $\mat W=\mat V^r$
is scalar on each $\namedset E_i$. Thus $\mat D_h=\mat W\mat P_h^{\mathrm D}$
has the prescribed image. At stage $t$, the scores and normalized OVs
are
\[
 (\mat V^t)^\top\mat P_h^{\mathrm M}\mat V^t,\qquad
 \mat V^{-t}\mat P_h^{\mathrm D}\mat V^t.
\]
Both are scalar on each irreducible copy. Hence every stage
commutes with the group, as does $\mat W$, proving endpoint
equivariance. Step~1 separates these representatives by configuration.

For generic $w$, all $w^\top\mat M_hw$ are positive since the scores
are nonzero orthogonal projectors. At $(tw,-tw)$ each head thus
preserves both values in the limit, as in the proof of
Proposition~\ref{prop:full-width-image}. Since $\sum_h\mat P_h^{\mathrm D}=\mat I$,
the Jacobian of $\fn C|_{\namedset X_2}$ tends to the identity.
By Theorem~\ref{thm:loop-id}(ii), every realization has the same
$\fn C$. At a fixed large $t$ the Jacobian remains invertible near
any realizing parameter, so the ordered stage tables are locally
identifiable by Theorem~\ref{thm:loop-id}(iii).

For $r\geq2$, let $\mat S_t$ be the sum of the symmetric parts of the active
scores at stage $t$. Thus $\mat S_t=(\mat V^t)^\top\mat S_0\mat V^t$,
where for $r=2$ we set $\mat S_2=\mat W^\top\mat S_0\mat W$.
Conjugating by $\rho(g)$ preserves the endpoint, hence its ordered
stage tables and $\mat W$. Thus $\mat S_0,\mat S_1,\mat S_2$ commute
with the group. Since $\mat S_0=\mat I$ at the representative, we
may define locally
\[
 \mat L_0=\mat S_0^{-1}\mat S_1,\qquad
 \mat L_1=\mat S_1^{-1}\mat S_2=\mat V^{-1}\mat L_0\mat V.
\]
Both operators preserve each $\namedset E_i$.
At the representative their restrictions to $\namedset E_i$
are $s_i^2\mat I$ and $s_{\pi(i)}^2\mat I$, respectively.
For the block $\mat V_{ji}:\namedset E_i\to\namedset E_j$ we have
\[
 (\mat L_0|_{\namedset E_j})\mat V_{ji}
 =\mat V_{ji}(\mat L_1|_{\namedset E_i}).
\]
If $j\ne\pi(i)$, the two spectra remain disjoint nearby.
Applying the characteristic polynomial of the left operator
annihilates it and gives an invertible operator on the right.
Hence $\mat V_{ji}$ vanishes locally and, by analyticity, globally.
A representative for a different permutation would force another
block in some column to vanish, contradicting drift invertibility.

Each of the $B$ full decompositions thus requires at least $N_r(\Pi)$
families and each other configuration requires at least one. This gives
$L-B+B N_r(\Pi)$, or $L_{\mathrm{inv}}-B+B N_r(\Pi)$ for
endpoints with invertible drift. For $r=1$, step~1 suffices
since $N_1(\Pi)=1$.
\end{proof}

\subsection{Proof of Theorem~\ref{thm:multihead-cover}: exact coverage for coordinate signs}\label{app:multihead-cover}
\begin{restatedtheorem}{\ref{thm:multihead-cover} (Exact coverage for coordinate signs)}
The minimum number of equivariant architectures covering all
regular depth-$r$ endpoints is $K_{H,d}\,N_r(S_{d_c})$.
Here $d_c=Hd$,
$N_r(S_{d_c})=|\{\pi\in S_{d_c}:\pi^r=1\}|$, and $K_{H,d}$ is given in~\eqref{eq:multihead-count}.
\end{restatedtheorem}

\begin{proof}
Fix a regular realization. Equality holds throughout
$d_c=\rank\mat T\leq\sum_{\mat M\in\suppM}\rank\mat M\leq Hd=d_c$.
Thus all $H$ heads have distinct rank-$d$
matrix scores, and both their column spaces and their row spaces form
direct sums. Likewise $\sum_h\mat U_h=\mat I$ forces
the normalized OVs to be rank-$d$ projections onto complementary images.
Equivariance on constants forces $\mat W=\mat V^r$ to be diagonal.
Conjugation by a sign matrix $g$ preserves the endpoint. By
Theorem~\ref{thm:loop-id}(ii), it permutes the pairs
$(\mat M_h,\mat U_h)\mapsto(g\mat M_hg,g\mat U_hg)$.

For $d\geq2$, a coordinate reflection $g$ cannot exchange two score
images, since $\mat I-g$ would be injective on a $d$-dimensional space
despite having rank one. Thus all scores and normalized OVs are diagonal.
Their supports give two ordered partitions into $d$-element blocks,
up to simultaneous relabeling, hence $(d_c!)^2/((d!)^{2H}H!)$ choices.

For $d=1$, a score image supported on $s$ coordinates has $2^{s-1}$
distinct sign translates. These lines are independent, so $2^{s-1}\leq s$
and $s\leq2$.
Exchanged pairs span coordinate planes on disjoint pairs of axes.
On axes $i,j$, the stabilizer of each line is $\{g:g_{ii}=g_{jj}\}$.
This identifies the plane uniquely, so the corresponding row and OV
image lines, permuted in the same way, span that plane as well.
On that plane the score factors and complementary projections have the form
\[
 \mat M_\pm=(a e_i\pm a'e_j)(f e_i\pm f'e_j)^\top,\qquad
 \mat U_\pm=\tfrac12(e_i\pm t e_j)(e_i\pm t^{-1}e_j)^\top,
 \qquad aa'ff't\ne0.
\]
There are $d_c!/(2^kk!(d_c-2k)!)$ ways to choose $k$ disjoint pairs
and $(d_c-2k)!$ bijections between the remaining score and OV axes.
Summing over $k$ gives~\eqref{eq:multihead-count}.

No nonzero diagonal or rank-one matrix is skew-symmetric. Thus
Proposition~\ref{prop:full-width-image} gives Assumption~\ref{assump:image}.
By Theorem~\ref{thm:loop-id}(iii), each stage table is invariant under
sign conjugation. Hence the score sums
$\mat T_j=(\mat V^j)^\top\mat T\mat V^j$ are diagonal for $0\le j<r$,
as is $\mat T_r=\mat W^\top\mat T\mat W$. For $r=1$, $\mat V$ is
already diagonal. For $r\ge2$, the endpoint determines the diagonal matrices
$\mat L_0=\mat T^{-1}\mat T_1$ and
$\mat L_1=\mat T_1^{-1}\mat T_2=\mat V^{-1}\mat L_0\mat V$.
By simple spectrum, $\mat L_0\mat V=\mat V\mat L_1$ matches each column
to a unique row. Hence $\mat V=\mat P_\pi\operatorname{diag}(v_i)$
where $\mat P_\pi$ is a permutation matrix and $\pi^r=1$ by diagonality of $\mat W$. 

For each configuration and permutation, set
$\mat R_h=\mat V\mat U_h$. On fixed blocks the diagonal scores and
coordinate projections factor through their $d$ coordinates.
On each exchanged plane put $v_i=t z_i$, $v_j=z_j$ and use
$\mat R_\pm=\tfrac12\mat P_\pi(z_i e_i\pm z_j e_j)(t e_i\pm e_j)^\top$.
These polynomial factors realize all the preceding tables and drifts.
Monomial drifts normalize the sign group, so Theorem~\ref{thm:loop}
gives equivariance for nonzero scales and $t$, and continuity extends it
to all parameters. This gives one family per choice.

Conversely, take orthogonal score and normalized OV projections on the prescribed
blocks and on the lines spanned by $e_i\pm e_j$, with distinct positive
$v_i$. Then $\mat T=\mat I$ and $\mat L_0=\operatorname{diag}(v_i^2)$.
At any realization of this endpoint, identification fixes the normalized
table and the matching permutation. Regularity persists locally, so the
permutation and the sign action on distinct heads are locally constant.
The off-permutation entries of $\mat V$ therefore vanish identically
by analyticity. The sign permutation relations for $\mat M_h$ and
$\mat D_h=\mat W\mat U_h$ also extend throughout the family, since
$\mat D_h=\mat V^{r-1}\mat R_h$ remains analytic even at singular drifts.
These relations fix the exchanged planes. For each fixed head, the $d$
nonzero diagonal entries of $\mat M_h$ and of $\mat D_h$ persist locally,
so all other entries vanish identically by the rank bound and analyticity.
Since $\mat W$ is invertible and diagonal at each representative,
this fixes the score and normalized OV supports. One family can therefore
cover at most one representative, giving the matching lower bound.
\end{proof}

\subsection{Proof of Theorem~\ref{thm:budget}: minimum head count for a fixed function}\label{app:budget}
\begin{restatedtheorem}{\ref{thm:budget} (Minimum head count for a fixed function)}
Let $n\geq3$ and let $\fn F_r=\fn B^{\circ r}$ be a bias-free
loop of depth $r\geq1$ with invertible drift. At a fixed value
width $d_v$, the minimum head count of $\fn F_r$ is
\begin{equation*}
 N=\sum_{\mat M\in\suppM}
 \left\lceil\frac{\rank\mat U_{\mat M}}{d_v}\right\rceil .
 \tag{\ref{eq:N}}
\end{equation*}
Here $\suppM$ is the set of active scores in the normalized
table $\mat M\mapsto\mat U_{\mat M}$ determined by $\fn F_r$
(Theorem~\ref{thm:loop-id}).
\end{restatedtheorem}

\begin{proof}
Every realization has invertible drift, since its $r$th power
is the invertible map induced by $\fn F_r$ on constant sequences.
By Theorem~\ref{thm:loop-id}, all realizations have the same
normalized table. Thus at each active score $\mat M$,
\[
 k_{\mat M}:=\rank\mat U_{\mat M}
 =\rank(\mat V\mat U_{\mat M})=\rank\mat R_{\mat M}.
\]
If $h_{\mat M}$ heads share this score, rank subadditivity gives
$k_{\mat M}\leq h_{\mat M}d_v$. Summing the resulting bounds
on $h_{\mat M}$ gives the lower bound in~\eqref{eq:N}.

To attain it, decompose each $\mat R_{\mat M}$ into $k_{\mat M}$
rank-one terms and partition them into $\lceil k_{\mat M}/d_v\rceil$
groups of at most $d_v$ terms. Each group sum has rank at most
$d_v$, so it factors as $\mat W_{\mathrm O,h}\mat W_{\mathrm V,h}$
for one head of value width $d_v$. Give all these heads the
same score $\mat M$ by copying its query and key projections
from the original layer. Their OV matrices sum to $\mat R_{\mat M}$.
This preserves the canonical table of $\fn B$ and hence both
$\fn B$ and $\fn F_r$.
\end{proof}

\begin{trivlist}\item[\hskip\labelsep\bfseries Corollary~\ref{cor:depth-inv} (Depth invariance of minimum head count).]\itshape
Let $\fn F_r=\fn B^{\circ r}$ have invertible drift. Suppose
$\widetilde{\fn B}^{\circ s}=\fn F_r$ at another depth $s\geq1$.
Then $\widetilde{\mat V}^{s}=\mat V^r$ and
$\widetilde{\mat V}^{-1}\widetilde{\fn B}=\mat V^{-1}\fn B$.
Consequently, at a fixed value width $d_v$,
the minimum head count is the same at every realizable depth.
\end{trivlist}

\begin{proof}
On constant sequences, $\fn B^{\circ r}=\widetilde{\fn B}^{\circ s}$
gives $\mat V^r=\widetilde{\mat V}^{s}$, so both drifts are
invertible. Theorem~\ref{thm:loop-id} recovers the same normalized
table at either depth. Thus the normalized layers agree, and
Theorem~\ref{thm:budget} gives the same minimum at both depths.
\end{proof}

For an equivariant normalized layer, conjugation preserves the
OV rank $k_{\namedset O}$ on each active score orbit $\namedset O$
by~\eqref{eq:single}. Hence~\eqref{eq:N} also gives
$N=\sum_{\namedset O}|\namedset O|\lceil k_{\namedset O}/d_v\rceil$.

\subsection{Proof of Theorem~\ref{thm:orbit-rank}: minimum head count on one score orbit}\label{app:minproof}
As in Section~\ref{sec:required}, fix representations $\rin,\rout$
of a finite group $\namedset G$ on $\namedset E$.
For a score $\mat M$, write $g\cdot\mat M=\rin(g)\cdot\mat M$ and
$\namedset S=\Stab_{\namedset G}(\mat M)$. The cosets
$g\namedset S\in\namedset G/\namedset S$ index the distinct scores
$g\cdot\mat M$ in $\namedset O=\namedset G\cdot\mat M$.

\begin{restatedtheorem}{\ref{thm:orbit-rank} (Minimum head count on one score orbit)}
For $n\geq3$ and a realizable $\mat M$, a single bias-free
$(\rin,\rout)$-equivariant self-attention layer with invertible drift
and active score set $\namedset O=\namedset G\cdot\mat M$ exists
if and only if $\rin$ and $\rout$ are isomorphic as
representations of $\namedset G$. In this case, the minimum
number of heads needed for this orbit at value width $d_v$
is $|\namedset O|\lceil\kappa(\namedset E)/d_v\rceil$, where
$\namedset S:=\Stab_{\namedset G}(\mat M)$ is the stabilizer
of $\mat M$ and
\[
 \kappa(\namedset E)=
 \min_{\namedset U\subseteq\namedset E}
 \left\{\dim\namedset U\,\middle|\,
 \begin{array}{@{}l@{}}
  \rin(s)\namedset U=\namedset U\ \ (\forall s\in\namedset S),\\
  \sum_{g\in\namedset G}\rin(g)\namedset U=\namedset E
 \end{array}\right\}.
\]
\end{restatedtheorem}

\begin{proof}
On constant sequences, equivariance gives
$\mat V\rin(g)=\rout(g)\mat V$. Thus the invertible drift
$\mat V$ is an isomorphism of representations. For any such
$\mat V$, write $\mat R_{\mat N}=\mat V\mat U_{\mat N}$ on
$\namedset O$ and set all other OVs to zero. By~\eqref{eq:single},
equivariance with drift $\mat V$ is equivalent to
\[
 \mat U_{g\cdot\mat M}=\rin(g)\mat U_{\mat M}\rin(g)^{-1},
 \qquad \sum_{\mat N\in\namedset O}\mat U_{\mat N}=\mat I.
\]
The first identity makes $\namedset U=\im\mat U_{\mat M}$
$\namedset S$-invariant and identifies its translates with
the images of the other normalized OVs. The second implies
that these translates span $\namedset E$. Each OV therefore
has rank $\dim\namedset U\geq\kappa(\namedset E)$, giving the
claimed lower bound by Theorem~\ref{thm:budget}.

Conversely, suppose the representations are isomorphic. Choose
an isomorphism $\mat V$ and a minimizing subspace $\namedset U$.
Average an inner product over $\namedset G$. In this invariant
inner product, let $\mat P_{g\cdot\mat M}$ be the orthogonal
projection onto $\rin(g)\namedset U$. This is well defined
because $\namedset S$ preserves $\namedset U$. The group permutes
these projections by conjugation, so
$\mat T=\sum_{\mat N\in\namedset O}\mat P_{\mat N}$ commutes
with $\rin(\namedset G)$. The translates span $\namedset E$,
so for every nonzero $\vec x$,
\[
 \langle\vec x,\mat T\vec x\rangle
 =\sum_{\mat N\in\namedset O}\|\mat P_{\mat N}\vec x\|^2>0.
\]
Hence $\mat T$ is invertible. Taking
$\mat U_{\mat N}=\mat P_{\mat N}\mat T^{-1}$ satisfies both
identities above and gives rank $\kappa(\namedset E)$ at every
score. Every score in the orbit has the same rank as $\mat M$
and is therefore realizable. The rank decomposition in the proof
of Theorem~\ref{thm:budget} attains the stated head count.
\end{proof}

\paragraph{Computing $\kappa(\namedset E)$.}
The minimum equals the least dimension of a real
$\namedset S$-representation $\namedset V$ for which
$\Ind_{\namedset S}^{\namedset G}\namedset V$ contains $\rin$
as a direct summand.

\begin{proof}
The induced representation has one copy $g\otimes\namedset V$
for each coset $g\namedset S$, with
$gs\otimes\vec v=g\otimes(s\cdot\vec v)$ for $s\in\namedset S$.
The group acts by left multiplication on the first factor.
For every feasible $\namedset U$ in Theorem~\ref{thm:orbit-rank},
the map
\[
 \Ind_{\namedset S}^{\namedset G}\namedset U\longrightarrow\namedset E,
 \qquad g\otimes\vec u\longmapsto\rin(g)\vec u
\]
is well defined and equivariant. Its image is the span of the
translates of $\namedset U$, hence all of $\namedset E$.
By complete reducibility, $\rin$ occurs as a direct summand.

Conversely, if $\rin$ is a direct summand, let
$\fn P\colon\Ind_{\namedset S}^{\namedset G}\namedset V\to\namedset E$
be the corresponding equivariant projection onto $\namedset E$.
The image $\namedset U=\fn P(e\otimes\namedset V)$ of the identity
coset is $\namedset S$-invariant and has dimension at most
$\dim\namedset V$. Since $\fn P(g\otimes\namedset V)=\rin(g)\namedset U$,
surjectivity implies that the translates span $\namedset E$.
This proves equality of the two minima.

Induction preserves direct sums. If $\tau$ occurs $n_\tau$ times
in $\namedset V$ and $\pi$ occurs $a_{\pi\tau}$ times in
$\Ind_{\namedset S}^{\namedset G}\tau$, then the induced representation
contains all $m_\pi$ copies of each irreducible $\pi$ in $\rin$
exactly when
\begin{equation}\label{eq:required-kappa}
 \sum_\tau a_{\pi\tau}n_\tau\geq m_\pi
 \qquad\text{for every }\pi .
\end{equation}
Minimizing $\dim\namedset V=\sum_\tau n_\tau\dim\namedset V_\tau$
over nonnegative integers $n_\tau$ satisfying~\eqref{eq:required-kappa}
gives the criterion in Section~\ref{sec:required}.
\end{proof}

\subsection{Exponential growth of score orbits under looped transport}\label{app:sign}
Let $p\geq1$ and let $\vec e_0,\ldots,\vec e_p$ be the standard
basis of $\R^{p+1}$. Write $\mat S_i$ for the reflection that
negates coordinate $i$ and fixes all others. Let $g$ generate
$\mathbb Z_2$ and set $\rin(g)=\mat S_1$. Fix the drift
$\mat V\vec e_0=\vec e_0$ and
$\mat V\vec e_i=\vec e_{1+(i\bmod p)}$ for $1\le i\le p$.
Define
\begin{equation}\label{eq:cube}
 \vec u_{\vec\sigma}=\vec e_0+\sum_{i=1}^p\sigma_i\vec e_i,
 \qquad \mat M_{\vec\sigma}=\vec u_{\vec\sigma}\vec u_{\vec\sigma}^\top,
 \qquad \vec\sigma\in\{-1,+1\}^p.
\end{equation}
Write $\mat M_+$ for the score with every sign equal to $+1$.

\begin{proposition}[Exponential head amplification]\label{prop:sign}
Let $n\geq3$ and $r\geq1$. Every equivariant bias-free depth-$r$
loop with the prescribed drift, output action
$\rho_r=\mat V^r\rin\mat V^{-r}$ and active score $\mat M_+$
that satisfies Assumption~\ref{assump:image} requires
\[
 H\geq|\namedset K_r\cdot\mat M_+|=2^{\min\{r,p\}}.
\]
If the input and output actions must coincide, such a realization
exists precisely when $p\mid r$ and $H\geq2^p$. This minimum is
attained with rank-one QK and OV matrices.
\end{proposition}

\begin{proof}
At the input to call $t$, $1\leq t\leq r$, the generator acts by
$\rho_{t-1}(g)=\mat S_{1+((t-1)\bmod p)}$. Thus $\namedset K_r$
flips $\min\{r,p\}$ coordinates independently. Since
$(\mat M_{\vec\sigma})_{0i}=\sigma_i$ for $1\leq i\leq p$,
each choice of flips gives a distinct score. By
Theorem~\ref{thm:loop} and~\eqref{eq:single}, every score in the
orbit is active and requires at least one head. If
$\rho_r=\rin$, the cycle must return coordinate $1$ to itself,
so $p\mid r$ and the orbit has size $2^p$.

For $p\mid r$, assign one head to each $\mat M_{\vec\sigma}$ with
$\mat U_{\mat M_{\vec\sigma}}=2^{-p}\mat M_{\vec\sigma}$ and
$\mat R_{\mat M_{\vec\sigma}}=\mat V\mat U_{\mat M_{\vec\sigma}}$.
Averaging over signs gives $2^{-p}\sum_{\vec\sigma}\mat M_{\vec\sigma}
=\mat I$, so the drift is $\mat V$. Each transported reflection
permutes the scores and normalized OVs in the same way, and
$\rho_r=\rin$. The loop is therefore equivariant. Each QK and OV
matrix has rank one. Extra heads may have zero OV.

For this construction, the cubic in~\eqref{eq:relative-derivative} is
\[
 H(v)=2^{-p}\mat V\sum_{\vec\sigma}
              (\vec u_{\vec\sigma}^\top v)^3\vec u_{\vec\sigma}.
\]
Since $\vec u_{\vec\sigma}^\top\vec e_0=1$ for every sign vector,
$\mathrm DH(\vec e_0)=3\mat V\,2^{-p}\sum_{\vec\sigma}
\mat M_{\vec\sigma}=3\mat V$ is invertible. The Jacobian test
on $\namedset X_2$ gives Assumption~\ref{assump:image}.
\end{proof}

\subsection{Extension to self-attention with biases}\label{app:bias}

We allow query, key, value, and output biases
$\vec b_{\mathrm Q,h}$, $\vec b_{\mathrm K,h}$,
$\vec b_{\mathrm V,h}$, and $\vec b_{\mathrm O}$.
The key bias cancels in softmax. The query bias contributes
$\vec c_h=\mat W_{\mathrm K,h}^{\top}\vec b_{\mathrm Q,h}$,
so head $h$ has score pair $\overline{\mat M}_h=(\mat M_h,\vec c_h)$.
For $\overline{\mat M}=(\mat M,\vec c)$, the attention map
$\fn A_{\overline{\mat M}}$ uses logits
$\vec x_i^\top\mat M\vec x_\ell+\vec c^\top\vec x_\ell$.
The value and output biases contribute the same shift
$\vec b=\vec b_{\mathrm O}+\sum_h\mat W_{\mathrm O,h}\vec b_{\mathrm V,h}$
to every token. Grouping heads by score pair gives
\begin{equation}\label{eq:biased-block}
 \fn B(\mat X)=\sum_{\overline{\mat M}}\mat R_{\overline{\mat M}}
 \fn A_{\overline{\mat M}}(\mat X)+\vec b,\qquad
 \mat R_{\overline{\mat M}}:=
 \sum_{h:\,\overline{\mat M}_h=\overline{\mat M}}\mat R_h.
\end{equation}
All translations act tokenwise. We set missing entries to zero and write
$\suppM^{\mathrm{aff}}=\{\overline{\mat M}:\mat R_{\overline{\mat M}}\ne0\}$.
On constant sequences, each token undergoes the affine drift
$\psi(\vec x)=\mat V\vec x+\vec b$, where
$\mat V=\sum_{\overline{\mat M}}\mat R_{\overline{\mat M}}$.
Thus $\psi^{\circ t}(\vec x)=\mat V^t\vec x+\vec b_{[t]}$ with
$\vec b_{[t]}=\sum_{j=0}^{t-1}\mat V^j\vec b$.
For invertible $\mat V$, write $\psi^{-\circ t}=(\psi^{\circ t})^{-1}$.
The normalized layer $\fn C=\psi^{-1}\circ\fn B$ has zero net bias
and table $\mat U_{\overline{\mat M}}=\mat V^{-1}\mat R_{\overline{\mat M}}$
summing to $\mat I$.

\begin{center}
\small
\renewcommand{\arraystretch}{1.18}
\begin{tabular}{@{}lll@{}}
\toprule
 & Bias-free self-attention & Self-attention with biases\\
\midrule
Score index & $\mat M$ & $(\mat M,\vec c)$\\
Drift on each token & $\mat V\vec x$ & $\psi(\vec x)=\mat V\vec x+\vec b$\\
Accumulated drift & $\mat V^r\vec x$ & $\mat V^r\vec x+\vec b_{[r]}$\\
Channel action & $\mat P\vec x$ & $\mat P\vec x+\vec a$\\
Normalized layer & $\mat V^{-1}\fn B$ & $\psi^{-1}\circ\fn B$\\
Normalized stage $t$ & $\mat V^{-t}\fn C\mat V^t$ &
$\psi^{-\circ t}\circ\fn C\circ\psi^{\circ t}$\\
\bottomrule
\end{tabular}
\end{center}

Write $\xi=(\mat P,\vec a)$ for the invertible affine map
$\vec x\mapsto\mat P\vec x+\vec a$. Let
$\phin(g)=(\rin(g),\vec a_{\mathrm{in}}(g))$ and
$\phout(g)=(\rout(g),\vec a_{\mathrm{out}}(g))$
be the input and output actions of $\namedset G$.
For invertible $\mat V$, define the stage actions and the stage group by
\begin{equation}\label{eq:aff-stages}
 \rho_t^{\mathrm{aff}}(g):=\psi^{\circ t}\circ\phin(g)\circ\psi^{-\circ t}
 \quad(0\le t\le r),\qquad
 \namedset K_r^{\mathrm{aff}}:=
 \langle\rho_t^{\mathrm{aff}}(g):g\in\namedset G,\ 0\le t<r\rangle.
\end{equation}
The linear part of $\rho_t^{\mathrm{aff}}(g)$ is
$\rho_t(g)=\mat V^t\rin(g)\mat V^{-t}$ and its translation part is
$\mat V^t\vec a_{\mathrm{in}}(g)+(\mat I-\rho_t(g))\vec b_{[t]}$.
The induced action on score pairs is
\begin{equation}\label{eq:aff-action}
 \xi\cdot(\mat M,\vec c)
 =(\mat P^{-\top}\mat M\mat P^{-1},\,
 \mat P^{-\top}(\vec c-\mat M^\top\mat P^{-1}\vec a)).
\end{equation}
Substitution in the logits gives
$\fn A_{\overline{\mat M}}(\xi\mat X)=
\mat P\fn A_{\xi^{-1}\cdot\overline{\mat M}}(\mat X)+\vec a$.
Reindexing the sum in~\eqref{eq:biased-block} yields
\begin{equation}\label{eq:bias-reindex}
 \fn B(\xi\mat X)=
 \sum_{\overline{\mat M}\in\xi^{-1}\cdot\suppM^{\mathrm{aff}}}
 \mat R_{\xi\cdot\overline{\mat M}}\mat P
 \fn A_{\overline{\mat M}}(\mat X)+\mat V\vec a+\vec b.
\end{equation}

Proposition~\ref{prop:full-width-image} remains valid with biases.
The query bias adds $\vec c_h^\top u$ to both gaps $s_{h,i}$,
leaving their difference unchanged. At $(tw,-tw)$ this term is
only $O(t)$, so the limiting Jacobian is unchanged. The shift
$\vec b$ cancels in output differences and has zero derivative.
\subsubsection{Looped identification and characterization of equivariance}

On the input used in~\eqref{eq:probe}, the query bias adds
$\lambda^{-1}\vec c^\top\vec x_\ell$ to the logit for key $\ell$
after the common offset cancels. The limiting weights therefore
agree for all pairs with the same $\mat M$. We use higher powers
of $\lambda^{-1}$ to distinguish their contributions.

\begin{theorem}[Identification with biases]\label{thm:bias-extract}
Let $n\geq3$ and let $\fn F_r=\fn B^{\circ r}$ for some unknown
$r\geq1$, where $\fn B$ is a self-attention layer with affine drift $\psi$.
\begin{enumerate}[label=(\roman*),leftmargin=*,nosep]
\item For arbitrary $\mat V$, the endpoint determines the accumulated
drift $\psi^{\circ r}=(\mat V^r,\vec b_{[r]})$ and the canonical table
of the effective layer $\fn B_{\mathrm{eff}}=\psi^{\circ(r-1)}\circ\fn B$,
given by $\overline{\mat M}\mapsto\mat D_{\overline{\mat M}}
=\mat V^{r-1}\mat R_{\overline{\mat M}}$.
\item If $\mat V$ is invertible, the endpoint also determines the
canonical table of the normalized layer $\fn C=\psi^{-1}\circ\fn B$.
\item If, in addition, $\fn B$ satisfies Assumption~\ref{assump:image},
the normalized endpoint $\psi^{-\circ r}\circ\fn F_r$ alone determines
the depth $r$ and the canonical tables of the normalized stages
$\fn C_t=\psi^{-\circ t}\circ\fn C\circ\psi^{\circ t}$ in order
for $0\leq t<r$.
\end{enumerate}
\end{theorem}

\begin{proof}
\emph{(i) Accumulated drift and effective layer.}
On a constant sequence with token $\vec x$, the endpoint returns
the constant token $\psi^{\circ r}(\vec x)$, determining both
$\mat V^r$ and $\vec b_{[r]}$. For use in (iii), let $\fn G$ be $\fn B$
followed by any finite sequence of biased layers. Write $\Phi$
for the drift of $\fn G$ on constants and $\mat P$ for the
linear part of the drift of the subsequent layers alone, with
$\mat P=\mat I$ if there are none. We show that $\fn G$ on
$\namedset X_2$ determines $\mat P\mat R_{(\mat M,\vec c)}$
for every score pair.

Consider two compositions that agree on $\namedset X_2$ and take
the union of their first-layer score pairs, setting missing entries
to zero. Choose $\vec u,\vec v\in\namedset E$ so that distinct
nonzero matrices $\mat M$ give distinct nonzero values
$\gamma_{\mat M}=\vec u^\top\mat M\vec v$, and distinct nonzero
vectors $\vec c$ give distinct nonzero values
$\beta_{\vec c}=\vec c^\top\vec v$. The admissible choices form a dense
open set since each of the finitely many excluded equalities
is the zero set of a nonzero polynomial in $(\vec u,\vec v)$.

For real $z$ and $\varepsilon=\lambda^{-1}>0$, set
$\vec y=z\vec u/\varepsilon$ and
$\mat Y=(\vec y+\varepsilon\vec v,\vec y,\ldots,\vec y)$.
Write $L(a)=(1+(n-1)e^{-a})^{-1}$ for the weight of the
first key when the logit gap between that key and each of
the others is $a$. Then
\[
 \fn A_{(\mat M,\vec c)}(\mat Y)_k
 =\vec y+\varepsilon L\bigl(\gamma_{\mat M}z+
 \varepsilon\beta_{\vec c}+
 \mathbf 1_{\{k=1\}}\varepsilon^2\vec v^\top\mat M\vec v\bigr)\vec v .
\]
Take $\vec w=\fn B(\mat Y)_2$ and write
$\fn B(\mat Y)_k=\vec w+\vec\eta_k$. Expanding the common
term in $\varepsilon$ gives
$\vec w=\psi(\vec y)+\sum_{j\geq1}\varepsilon^j\vec a_j(z)$ with
\[
 \vec a_j(z)=\sum_{(\mat M,\vec c)}
 \frac{\beta_{\vec c}^{\,j-1}}{(j-1)!}
 L^{(j-1)}(\gamma_{\mat M}z)\mat R_{(\mat M,\vec c)}\vec v .
\]

For $\mat M\ne\mat 0$, we separate the terms in this sum by
their poles in $z$. The poles of $L$ are simple, with residue
one, at $\log(n-1)+(2m+1)\pi\mathrm i$ for $m\in\mathbb Z$.
Since $n\geq3$, the real part $\log(n-1)/\gamma_{\mat M}$
of a pole of $L(\gamma_{\mat M}z)$ identifies $\mat M$.
At each such pole, $\vec a_j$ has pole order
at most $j$. The error $\vec\eta_k$ starts at order
$\varepsilon^3$, and its coefficient of $\varepsilon^j$ has
pole order at most $j-1$. Indeed, a term using the quadratic
shift $q\geq1$ times has derivative $L^{(j-1-q)}$, of pole
order $j-q$.

We show that each subsequent layer preserves these bounds.
Write its input tokens as $\vec w+\vec\eta_k$, where $\vec w$
is now the common term from the first layer transformed by the
intervening affine drifts. These drifts preserve the pole
bound on each $\vec a_j$.
For a score pair $(\mat N,\vec d)$, the logits after removing
the common offset in row $k$ are
$((\vec w+\vec\eta_k)^\top\mat N+\vec d^\top)\vec\eta_\ell$.
They start at order $\varepsilon^2$. The coefficient of
$\varepsilon^m$ has pole order at most $m$. In particular,
the $\varepsilon^{-1}$ term of $\vec w$ has no pole in $z$
and multiplies the degree-$(m+1)$ coefficient of $\vec\eta_\ell$,
whose pole order is at most $m$. Taylor expansion of softmax at
zero preserves this bound since the degrees in each product
add to $m$. The weights sum to one, so the layer applies its
affine drift to $\vec w$. The weighted sums of $\vec\eta_\ell$
still start at order $\varepsilon^3$ and have pole order at
most $j-1$ in degree $j$.

Thus the coefficient of $\varepsilon^j$ in
$\fn G(\mat Y)_k-\Phi(\vec y)$ equals $\mat P\vec a_j(z)$
up to terms of pole order at most $j-1$. For real $z$,
subtracting $\Phi(\vec y)$ leaves a function analytic in
$\varepsilon$ at zero. The two compositions therefore give the
same coefficients for real $z$. Each coefficient is meromorphic
in $z$, so its Laurent coefficients also agree at every pole.
In particular, at
$z_{\mat M}=(\log(n-1)+\pi\mathrm i)/\gamma_{\mat M}$ the
coefficient of $(z-z_{\mat M})^{-j}$ is
\[
 \frac{(-1)^{j-1}}{\gamma_{\mat M}^{\,j}}
 \sum_{\vec c}\beta_{\vec c}^{\,j-1}
 \mat P\mat R_{(\mat M,\vec c)}\vec v .
\]
For $j=1$ this gives only the sum over $\vec c$. If $q$
distinct vectors $\vec c$ occur with $\mat M$, the equations
for $j=1,\ldots,q$ form a Vandermonde system with distinct
nodes $\beta_{\vec c}$. Its invertibility gives equality of
each $\mat P\mat R_{(\mat M,\vec c)}\vec v$, even when the sum
vanishes.

It remains to recover the pairs with $\mat M=\mat 0$. Fix $s>0$
and take $\mat X_t=(t\vec u+s\vec v,t\vec u,\ldots,t\vec u)$.
As $t\to+\infty$, the first key receives weight tending to one
if $\gamma_{\mat M}>0$ and to zero if $\gamma_{\mat M}<0$.
For $\mat M=\mat 0$ its weight is exactly $L(s\beta_{\vec c})$.
The first layer thus returns the same token at every position
up to $o(1)$. As in Appendix~\ref{app:loop-id-proof}, convex
averaging preserves this error while each subsequent layer
applies its affine drift to the common term. Hence
\[
 \lim_{t\to+\infty}\frac{\fn G(\mat X_t)_k-\Phi(t\vec u)}{s}
 =\sum_{(\mat M,\vec c):\,\gamma_{\mat M}>0}
 \mat P\mat R_{(\mat M,\vec c)}\vec v
 +\sum_{\vec c}L(s\beta_{\vec c})\mat P\mat R_{(\mat 0,\vec c)}\vec v .
\]
The first sum is known. In the second, distinct nonzero
$\beta_{\vec c}$ give disjoint poles in $s$, so the residues
determine each coefficient. The remaining pair $(\mat 0,\vec 0)$
has weight $L(0)=1/n$. Varying $\vec v$ over a dense set now
determines every matrix $\mat P\mat R_{(\mat M,\vec c)}$.
For a loop, $\mat P=\mat V^{r-1}$, so these are precisely
the entries of $\fn B_{\mathrm{eff}}$, whose shift is
$\vec b_{[r]}$.

\smallskip
\noindent\emph{(ii) Normalized layer.}
For invertible $\mat V$, multiplying each recovered entry on the
left by $(\mat V^r)^{-1}$ gives
$\mat U_{\overline{\mat M}}=(\mat V^r)^{-1}\mat D_{\overline{\mat M}}
=\mat V^{-1}\mat R_{\overline{\mat M}}$. This determines
$\fn C=\psi^{-1}\circ\fn B$ since its net bias is zero.

\smallskip
\noindent\emph{(iii) Depth and ordered stages.}
Choose $\namedset Y$ as in Assumption~\ref{assump:image}.
Writing $\fn C_t=\psi^{-\circ(t+1)}\circ\fn B\circ\psi^{\circ t}$
gives $\fn T:=\psi^{-\circ r}\circ\fn F_r
=\fn C_{r-1}\circ\cdots\circ\fn C_0$. By~\eqref{eq:bias-reindex},
each stage is a biased layer with identity drift. Since
$\psi^{\circ t}$ maps $\namedset Y$ bijectively onto itself,
$\fn C_t(\namedset Y)=\psi^{-\circ(t+1)}(\fn B(\namedset Y))$
contains a nonempty relatively open subset of $\namedset Y$.

Starting with $\fn G_0=\fn T$, write
$\fn G_t=\fn G_{t+1}\circ\fn C_t$ for $t<r$, with
$\fn G_r=\mathrm{id}$. Since $\namedset X_2\subseteq\namedset Y$
and every subsequent drift is the identity, (i) recovers the
table of $\fn C_t$ from $\fn G_t$ on $\namedset Y$. The identity
$\fn G_{t+1}(\fn C_t(\mat X))=\fn G_t(\mat X)$ now gives
$\fn G_{t+1}$ on $\fn C_t(\namedset Y)$. Real analyticity on
the connected space $\namedset Y$ determines the remainder
on all of $\namedset Y$.

At zero the weights are uniform and the tokens being averaged
in~\eqref{eq:biased-block} vanish. Each stage fixes zero and has
identity drift, so its derivative averages tokens. As in
Appendix~\ref{app:loop-id-proof}, this averaging map is idempotent
and differs from the identity on $\namedset X_2$. The first
identity remainder therefore occurs at step $r$, determining
the depth from $\fn T$ alone.
\end{proof}

\begin{theorem}[Affine symmetry transport]\label{thm:bias-transport}
Let $n\geq3$ and $r\geq1$. Suppose that $\mat V$ is invertible and
Assumption~\ref{assump:image} holds. Then $\fn F_r=\fn B^{\circ r}$
is $(\phin,\phout)$-equivariant if and only if both conditions hold.
\begin{enumerate}[nosep,leftmargin=*]
\item \emph{Endpoint compatibility.}
For every $g\in\namedset G$, $\rho_r^{\mathrm{aff}}(g)=\phout(g)$.
Equivalently,
\[
 \mat V^r\rin(g)=\rout(g)\mat V^r,\qquad
 \mat V^r\vec a_{\mathrm{in}}(g)+(\mat I-\rout(g))\vec b_{[r]}
 =\vec a_{\mathrm{out}}(g).
\]
\item \emph{Equivariance at each stage.}
For $1\leq t\leq r$, call~$t$ of $\fn B$ is
$(\rho_{t-1}^{\mathrm{aff}},\rho_t^{\mathrm{aff}})$-equivariant.
Equivalently, $\fn C$ is $\namedset K_r^{\mathrm{aff}}$-equivariant,
which means that for every $(\mat P,\vec a)\in\namedset K_r^{\mathrm{aff}}$
and every score pair $\overline{\mat M}$,
\begin{equation}\label{eq:bias-norm}
 \mat U_{(\mat P,\vec a)\cdot\overline{\mat M}}
 =\mat P\mat U_{\overline{\mat M}}\mat P^{-1}.
\end{equation}
\end{enumerate}
The two conditions are sufficient without Assumption~\ref{assump:image}.
\end{theorem}

\begin{proof}
Composing the stage identities gives
$\fn F_r\circ\phin(g)=\rho_r^{\mathrm{aff}}(g)\circ\fn F_r$.
Thus $\rho_r^{\mathrm{aff}}=\phout$ suffices without
Assumption~\ref{assump:image}.

Conversely, assume endpoint equivariance and fix
$\xi=\phin(g)$ and $\zeta=\phout(g)$. On constant sequences we
obtain $\psi^{\circ r}\circ\xi=\zeta\circ\psi^{\circ r}$, which
gives $\rho_r^{\mathrm{aff}}(g)=\zeta$ by~\eqref{eq:aff-stages}.
It follows that $\fn T=\psi^{-\circ r}\circ\fn F_r$ commutes
with $\xi$. By~\eqref{eq:bias-reindex}, the conjugate layer
$\widetilde{\fn B}=\xi\circ\fn B\circ\xi^{-1}$ has affine drift
$\widetilde\psi=\xi\circ\psi\circ\xi^{-1}$. It satisfies the
same image condition since $\xi$ acts bijectively on $\namedset Y$.
Its normalized endpoint and stages are
\[
 \widetilde\psi^{-\circ r}\circ\widetilde{\fn B}^{\circ r}
 =\xi\circ\fn T\circ\xi^{-1}=\fn T,\qquad
 \widetilde{\fn C}_t=\xi\circ\fn C_t\circ\xi^{-1}.
\]
Theorem~\ref{thm:bias-extract}(iii) identifies the ordered stage
tables, so $\xi\circ\fn C_t\circ\xi^{-1}=\fn C_t$ for $0\leq t<r$.
Conjugating by $\psi^{\circ t}$ shows that $\fn C$ commutes with
each $\rho_t^{\mathrm{aff}}(g)$ and hence with $\namedset K_r^{\mathrm{aff}}$.
Since $\fn B=\psi\circ\fn C$ and
$\psi\circ\rho_t^{\mathrm{aff}}(g)=\rho_{t+1}^{\mathrm{aff}}(g)\circ\psi$,
commutation with $\rho_t^{\mathrm{aff}}(g)$ is equivalent to
the stage identity for call $t+1$.

Finally, let $\eta=(\mat P,\vec a)\in\namedset K_r^{\mathrm{aff}}$.
By~\eqref{eq:bias-reindex}, $\fn C\circ\eta$ and $\eta\circ\fn C$
have the same shift $\vec a$. Their entries at $\overline{\mat M}$
are $\mat U_{\eta\cdot\overline{\mat M}}\mat P$ and
$\mat P\mat U_{\overline{\mat M}}$, respectively.
Theorem~\ref{thm:bias-extract}(i) at depth one therefore gives
$\fn C\circ\eta=\eta\circ\fn C$ if and only if~\eqref{eq:bias-norm}
holds for every score pair.
\end{proof}

\subsubsection{Architecture coverage}\label{app:biased-cover}

Both bounds in Theorem~\ref{thm:architecture-cover} hold when the
target layers and the families allow query, key, value, and output
biases. Use the same representatives as in
Appendix~\ref{app:architecture-cover} with zero biases.
Theorem~\ref{thm:bias-extract}(i) identifies the effective table
indexed by $(\mat M_h,\vec c_h)$ even for singular drift.
Distinct matrix parts therefore suffice in step~1.
In step~2, Theorem~\ref{thm:bias-extract}(ii)--(iii) identifies the
normalized layer and, under Assumption~\ref{assump:image}, its ordered
stages. Substituting $\psi^{\circ t}(\vec x)=\mat V^t\vec x+\vec b_{[t]}$
in the logits gives the stage labels
\begin{equation}\label{eq:cover-stage-pair}
 \big((\mat V^t)^\top\mat M_h\mat V^t,\;
      (\mat V^t)^\top(\vec c_h+\mat M_h^\top\vec b_{[t]})\big).
\end{equation}
The matrix parts transform as before, so the same spectral argument separates the drift permutations.

For independent coordinate signs, the exact count in
Theorem~\ref{thm:multihead-cover} also holds with full biases.
Define $\mat T$ by summing the matrix parts of the active pairs,
once per pair. As in Appendix~\ref{app:multihead-cover}, regularity
forces the matrix scores to be distinct. By
Theorem~\ref{thm:bias-extract}(ii), conjugation by $-\mat I$
preserves the normalized table. It fixes each matrix score and
negates $\vec c_h$, so every $\vec c_h=0$. The same classification
of heads and image criterion give Assumption~\ref{assump:image}.
For $r\geq2$, applying $-\mat I$ at stage $t=1$ in
Theorem~\ref{thm:bias-extract}(iii) and~\eqref{eq:cover-stage-pair}
gives $\mat V^\top\mat M_h^\top\vec b=0$ for every $h$.
Summing and using invertibility of $\mat T$ and $\mat V$ gives
$\vec b=0$. For $r=1$ this follows from equivariance on constants.
Thus the same constructions and analytic separation argument apply.

For a finite common affine action, translating the origin to the
fixed point $\vec x_*=|\namedset G|^{-1}\sum_{g\in\namedset G}g(\vec 0)$
linearizes the action. Adding each input projection of $\vec x_*$
to its bias and subtracting $\vec x_*$ from the output bias implements
this translation by an invertible analytic change of weights
that preserves widths and drift invertibility.

\subsubsection{Minimum head counts with biases}

\begin{theorem}[Minimum head count with biases]\label{thm:bias-budget}
Let $n\geq3$ and let $\fn F_r=\fn B^{\circ r}$ be a biased loop
of depth $r\geq1$ with invertible $\mat V$. Fix the value width
$d_v$ and allow the query/key width to vary. The minimum head count is
\begin{equation}
 N=\sum_{\overline{\mat M}\in\suppM^{\mathrm{aff}}}
 \left\lceil\frac{\rank\mat U_{\overline{\mat M}}}{d_v}\right\rceil .
 \label{eq:N-bias}
\end{equation}
This minimum is the same at every depth at which the same
endpoint $\fn F_r$ can be realized. If~\eqref{eq:bias-norm} holds,
conjugation preserves rank, so $k_{\namedset O}:=\rank\mat U_{\overline{\mat M}}$
is constant as $\overline{\mat M}$ ranges over a
$\namedset K_r^{\mathrm{aff}}$-orbit $\namedset O$ of active pairs.
Grouping these pairs by orbit gives
$N=\sum_{\namedset O}|\namedset O|\lceil k_{\namedset O}/d_v\rceil$.

For a single layer, prescribe an invertible $\mat V$, a net bias
$\vec b$, and a finitely supported normalized table summing to $\mat I$.
A realization with $H$ heads of fixed widths $(d_k,d_v)$ exists
if and only if $H\geq N$ and
$\rank\bigl[\begin{smallmatrix}\mat M\\ \vec c^\top\end{smallmatrix}\bigr]\leq d_k$
for each active pair $(\mat M,\vec c)$. The net bias requires no
additional heads, even when $\vec b_{\mathrm O}=\vec 0$.
\end{theorem}

\begin{proof}
Every realization has invertible drift, since the linear part of
its accumulated drift is invertible. By
Theorem~\ref{thm:bias-extract}(ii), all realizations have the same
normalized table, even at different depths. At each active pair
$\overline{\mat M}$, the aggregate OV
$\mat R_{\overline{\mat M}}=\mat V\mat U_{\overline{\mat M}}$
has rank $k=\rank\mat U_{\overline{\mat M}}$. If $h$ heads share this pair,
then $k\leq h d_v$ by rank subadditivity. We need at least
$\lceil k/d_v\rceil$ heads at this pair. Summing over the
active pairs gives the lower bound in~\eqref{eq:N-bias}.

As in Appendix~\ref{app:budget}, split a rank-one decomposition of
$\mat R_{\overline{\mat M}}$ into $\lceil k/d_v\rceil$ groups
of at most $d_v$ terms. Each group sum factors as
$\mat W_{\mathrm O,h}\mat W_{\mathrm V,h}$ for one head.
To give these heads the pair $(\mat M,\vec c)$, we need exactly
the factorization
$\bigl[\begin{smallmatrix}\mat M\\ \vec c^\top\end{smallmatrix}\bigr]
=\bigl[\begin{smallmatrix}\mat W_{\mathrm Q,h}^\top\\
\vec b_{\mathrm Q,h}^\top\end{smallmatrix}\bigr]\mat W_{\mathrm K,h}$.
It exists at width $d_k$ if and only if the augmented matrix
has rank at most $d_k$. We may set every key bias to zero.

To realize the shift without an output bias, set
$\vec b_{\mathrm V,h}=\mat W_{\mathrm V,h}\mat V^{-1}\vec b$.
Then $\sum_h\mat W_{\mathrm O,h}\vec b_{\mathrm V,h}
=\sum_h\mat R_h\mat V^{-1}\vec b=\vec b$.
At each realizable depth,
this construction preserves the chosen layer with exactly $N$
heads. For $H>N$, set the extra output projections to zero.
Under~\eqref{eq:bias-norm}, conjugation preserves rank on each
orbit, giving the stated orbit sum.
\end{proof}

\subsection{Scope and limitations}\label{app:limitations}\label{sec:discussion}
We study pure self-attention on continuous inputs, without residuals,
normalization layers or MLPs. Exact head bounds apply to fixed functions
or prescribed active scores, not arbitrary task-level learning (e.g.,
the unpooled Outex map versus classification). Singular drift can destroy
identifiability. The unbounded
probe~\eqref{eq:probe} and analytic continuation do not resolve
identification on lower-dimensional bounded manifolds or quantitative
stability under approximation and noise.

\begingroup
\setlist[itemize,enumerate]{nosep,leftmargin=*,itemsep=2pt}
\section{Experimental Details}\label{app:experiments}
This appendix documents the protocols behind Section~\ref{sec:experiments} and presents additional experiments on biased self-attention, depth-invariant minimum head counts, and architecture coverage. In the synthetic regression experiments, we train each student on the outputs of a fixed teacher and measure its error on held-out sequences. This error depends in part on optimization. The theoretical bounds on head counts and architecture coverage concern exact equality of functions on the full input domain.

\paragraph{Roadmap of Appendix~\ref{app:experiments}.}
\begin{itemize}
\item Appendix~\ref{app:protocol}: Shared three-token endpoint-regression, metric, and canonical-table matching protocol used across synthetic suites.
\item Appendix~\ref{app:probe-exp}: Black-box recovery of $\mat W=\mat V^r$ and $\fn C=\mat V^{-1}\fn B$ from endpoint queries alone (Theorem~\ref{thm:loop-id}).
\item Appendix~\ref{app:outex}: Frozen drift interventions, exact head-count certification, OV-balance continuum verification, multi-depth readouts, and end-to-end training in $D_4$-equivariant vision transformers (Theorems~\ref{thm:loop} and~\ref{thm:budget}, Corollary~\ref{cor:depth-inv}).
\item Appendix~\ref{app:cross-exp}: Canonical minimum head count vs.\ physical teacher width at fixed depth (Theorem~\ref{thm:budget}).
\item Appendix~\ref{app:flip-exp}: Exponential sign-flip orbit growth ($N=2^p$), learned stage actions, and drift non-uniqueness (Proposition~\ref{prop:sign}, Theorems~\ref{thm:loop-id} and~\ref{thm:budget}).
\item Appendix~\ref{app:new-exp}: Full-bias regression testing augmented QK rank and orbits of the key-linear term (Theorems~\ref{thm:bias-transport} and~\ref{thm:bias-budget}).
\item Appendix~\ref{app:matched-depths}: Depth-invariant minimum head count ($N=6$) for a non-idempotent endpoint realized at both depths $3$ and $4$ (Theorem~\ref{thm:budget}, Corollary~\ref{cor:depth-inv}).
\item Appendix~\ref{app:coverage-exp}: Pairwise separation and recovery of regular family representatives under coordinate sign flips (Theorems~\ref{thm:multihead-cover} and~\ref{thm:loop-id}).
\end{itemize}

\subsection{Three-token endpoint regression and head-matching protocol}\label{app:protocol}
The two-teacher, sign-flip, and full-bias regression experiments in Appendices~\ref{app:cross-exp}--\ref{app:new-exp} share a three-token training and evaluation protocol. The endpoint probes in Appendix~\ref{app:probe-exp} use one of the trained sign-flip students.

\paragraph{Data generation and precision.}
\begin{itemize}
\item Inputs and targets: Each input sequence consists of $n=3$ tokens drawn i.i.d.\ from $\mathcal N(\vec 0,\mat I_{d_c})$, and the regression target is the full endpoint output $\mat Y=\fn F_r(\mat X)\in\R^{d_c\times 3}$.
\item Attention logits: Following~\eqref{eq:attention}, all synthetic regression models use unscaled dot-product logits (no $1/\sqrt{d_k}$ factor).
\item Seeds and matched batches: We train each student configuration with five random seeds ($2026\text{--}2030$). For each seed, fresh minibatches of size $64$ are drawn at every update from a dedicated generator seeded at $\text{seed}+50000$, so students with different head counts see the same batches in the same order.
\item Held-out evaluation: For each input dimension, we evaluate all students on the same $4{,}096$ held-out triples (seed $843145$). We train in float32 and compute the sign-flip structural diagnostics in float64. The probes in Appendix~\ref{app:probe-exp} use $256$ separate triples (seed $843146$).
\end{itemize}

\paragraph{Initialization and optimization.}
\begin{itemize}
\item Parameter initialization: Freely parameterized students draw $\mat W_{\mathrm Q,h},\mat W_{\mathrm K,h},\mat W_{\mathrm V,h}$ i.i.d.\ from $\mathcal N(0,1/d_c)$ and $\mat W_{\mathrm O,h}$ i.i.d.\ from $\mathcal N(0,1/(Hd_v))$. When biases are enabled, $\vec b_{\mathrm K,h},\vec b_{\mathrm V,h},\vec b_{\mathrm O}$ start at zero, while query biases $\vec b_{\mathrm Q,h}$ are initialized randomly as specified in Appendix~\ref{app:new-exp}.
\item Optimizer and schedule: Students minimize MSE with Adam ($\beta_1=0.9$, $\beta_2=0.999$, $\epsilon=10^{-8}$). In the sign-flip and two-teacher suites, we train for $4{,}000$ updates and then for another $8{,}000$. Within each phase of length $T$, the learning rate at update $t$ is
\[
 \eta_t = 10^{-4} + \frac{9.9\times 10^{-3}}{2}\bigl(1+\cos(\pi t/(T-1))\bigr),\qquad 0\le t<T.
\]
At the start of the second phase, we reset $t$ to zero and retain the learned weights, Adam moments, and minibatch generator state. The analytic controls use closed-form factors. Appendix~\ref{app:new-exp} specifies the single-phase schedules for the full-bias suites.
\end{itemize}

\paragraph{Evaluation metrics.}
Writing $\widehat{\mat Y}$ for the student output and $\mat Y$ for the teacher output across the $4{,}096$ held-out test sequences, we evaluate two quantities:
\begin{itemize}
\item Relative test MSE:
\[
 \text{RelMSE} = \frac{\sum \|\widehat{\mat Y}-\mat Y\|_{\mathrm F}^2}{\sum \|\mat Y\|_{\mathrm F}^2}.
\]
\item Functional equivariance error: for each group element $g$,
\[
 \epsilon_r(g) = \sqrt{\frac{\sum \|\fn F_r(\rin(g)\mat X)-\rout(g)\fn F_r(\mat X)\|_{\mathrm F}^2}{\sum \|\rout(g)\fn F_r(\mat X)\|_{\mathrm F}^2}},
\]
where the sums run over the test sequences. We report $\epsilon_r$ for the input reflection $\mat S_1$ in the synthetic experiments that test equivariance. Appendix~\ref{app:outex} specifies which elements of $D_4$ enter each maximum for the vision experiments.
\end{itemize}

\paragraph{Canonical-table recovery and score matching.}
In Appendix~\ref{app:flip-exp}, several student heads can learn nearly identical scores. We approximate the canonical table by clustering these heads. We use tolerance $\delta=0.10$ unless specified and repeat the procedure at $\delta=0.05$ and $0.20$ to check sensitivity.
\begin{enumerate}
\item Cluster physical QK matrices: Group student QKs using complete-linkage hierarchical clustering under the normalized Frobenius distance
\[
 d(\mat A,\mat B) = \frac{\|\mat A-\mat B\|_{\mathrm F}}{\max(\|\mat A\|_{\mathrm F},\|\mat B\|_{\mathrm F})}
\]
(defined as $0$ when both matrices vanish). Use $\delta$ as the clustering threshold and summarize each cluster by its mean QK matrix and the sum of its member OV matrices.
\item Match against teacher scores: Solve a minimum-cost one-to-one assignment (the Hungarian algorithm) between cluster means and teacher QKs, counting pairs with distance at most $\delta$ as recovered teacher scores.
\item Verify learned stage actions: Discard near-inactive clusters whose squared aggregate OV norm is at most $10^{-12}$ times that of the largest cluster. At each stage, match transported QKs to the remaining student QKs by minimum-cost assignment. Accept a pair if both the QK distance and the aggregate OV distance under~\eqref{eq:raw} are at most $\delta$.
\end{enumerate}

\subsection{Endpoint-only normalized-layer recovery}\label{app:probe-exp}
For a layer with invertible drift, we can probe the endpoint $\fn F_r=\fn B^{\circ r}$ without knowing the depth $r$. By Theorem~\ref{thm:loop-id}, the endpoint determines both the accumulated drift $\mat W=\mat V^r$ and the normalized layer $\fn C=\mat V^{-1}\fn B$. The probe in~\eqref{eq:probe} has truncation error $O(\lambda^{-2})$ as $\lambda\to\infty$.

We query only the trained student's endpoint and evaluate the resulting estimate against two reference layers.
\begin{enumerate}
\item Each doubling of $\lambda$ from $16$ to $32$ to $64$ reduces the \hyperref[exp:probe-student]{relative error against the student's normalized layer} by a factor of about four, consistent with the predicted $O(\lambda^{-2})$ rate.
\item At $\lambda=64$, the same estimate matches the \hyperref[exp:probe-teacher]{teacher's normalized layer} to a relative error of $9.41\times10^{-5}$ on $256$ input triples.
\end{enumerate}
These measurements describe the accuracy of the probe at finite $\lambda$ on one trained network. Appendix~\ref{app:loop-id-proof} proves exact identifiability on the full input domain.

\paragraph{Setup.}
We take the $p=r=3$ sign-flip teacher and the freely initialized seed-$2026$ student from Appendix~\ref{app:flip-exp} ($d_c=4$, $d_k=d_v=1$, $H=8$, trained for $12{,}000$ updates on endpoint outputs alone). The recovery routine queries only $\fn F_r$ as a black box; the student and teacher weights are accessed solely to compute ground-truth reference values of $\fn C(\mat X)_1$.

\paragraph{Two-step black-box probe procedure.}
\begin{enumerate}
\item Read off the accumulated drift $\mat W=\mat V^r$: Query $\fn F_r$ on the four constant basis sequences $(\vec e_j,\vec e_j,\vec e_j)$ ($j=0,\dots,3$); each output directly yields column $j$ of $\mat W$.
\item Estimate the normalized layer $\fn C$: On $256$ fresh standard Gaussian triples $\mat X=(\vec x_1,\vec x_2,\vec x_3)$, form the scaled probes $\mat Y_\lambda=(\lambda\vec x_1+\lambda^{-1}\vec x_\ell)_{\ell=1}^3$ and evaluate the first-token estimator from~\eqref{eq:probe} (with $i=k=1$):
\[
 \widehat{\vec c}_\lambda(\mat X)
 = \lambda\mat W^{-1}\bigl(\fn F_r(\mat Y_\lambda)_1-\lambda\mat W\vec x_1\bigr)
 = \fn C(\mat X)_1+O(\lambda^{-2}).
\]
Stacking the $256$ estimates $\widehat{\vec c}_\lambda(\mat X^{(m)})$ and reference outputs $\fn C(\mat X^{(m)})_1$ ($m=1,\dots,256$) as columns of $\widehat{\mat C}_\lambda,\mat C_{\mathrm{ref}}\in\R^{4\times 256}$, we measure the relative Frobenius error $\|\widehat{\mat C}_\lambda-\mat C_{\mathrm{ref}}\|_{\mathrm F}/\|\mat C_{\mathrm{ref}}\|_{\mathrm F}$.
\end{enumerate}

\paragraph{Results.}
\begin{itemize}
\item \phantomsection\label{exp:probe-student}Convergence against the student: Relative Frobenius errors against the student's true normalized layer are $1.51\times10^{-3}$ at $\lambda=16$, $3.77\times10^{-4}$ at $\lambda=32$, and $9.42\times10^{-5}$ at $\lambda=64$. Doubling $\lambda$ reduces the error by factors of $4.01$ and $4.00$, consistent with the predicted $O(\lambda^{-2})$ rate.
\item \phantomsection\label{exp:probe-teacher}Agreement with the teacher's normalized layer: Comparing the same $\lambda=64$ black-box estimate against the \emph{teacher's} normalized layer gives a relative error of $9.41\times10^{-5}$. This comparison includes both finite-$\lambda$ probe error and any discrepancy between the two normalized layers on these triples.
\end{itemize}

\subsection{Looped attention in \texorpdfstring{$D_4$}{D4}-equivariant vision transformers}\label{app:outex}
Theorem~\ref{thm:loop} predicts that a two-call loop $\fn B^{\circ 2}=(\mat V\fn C)^{\circ 2}$ with invertible drift $\mat V$ and non-degenerate image is $D_4$-equivariant if and only if $\mat V^2$ commutes with $D_4$ and the shared normalized layer $\fn C$ commutes with the entire stage group $\namedset K_2(\mat V)=\langle G(D_4),\,\mat V G(D_4)\mat V^{-1}\rangle$. When $\mat V=\mat T$ is a reflection acting on only half the channels, $\mat T^2=\mat I$ automatically restores the input action after two calls, but the mismatch between Call~1 and Call~2 generates a new symmetry $\mat Z\notin G(D_4)$ that $\fn C$ must also commute with.

We test these predictions on Outex (Section~\ref{sec:exp-vision}). Experiments~1--3 use nine frozen $D_4$-equivariant checkpoints. Experiment~4 trains $36$ models from scratch.
\begin{enumerate}
\item In \hyperref[exp:outex-frozen]{Experiment~1}, replacing the identity drift with $\mat T$ breaks two-call equivariance for the duplicated bank. Adding $\mat Z$-partners restores it without retraining and raises the exact minimum head count from $8$ to $16$.
\item In \hyperref[exp:outex-balance]{Experiment~2}, two-call equivariance holds exactly at equal OV weights ($\alpha=1/2$). The measured defects across the weight sweep agree with~\eqref{eq:outex-defect}.
\item In \hyperref[exp:outex-readouts]{Experiment~3}, the balanced layer follows the transported action through six calls and recovers the original action at depths $2$, $4$, and $6$.
\item In \hyperref[exp:outex-training]{Experiment~4}, doubling the number of untied heads under drift $\mat T$ leaves measurable Call-2 errors. Tying $\mat Z$-partners restores equivariance to numerical precision and eliminates prediction flips under $90^\circ$ rotations (Table~\ref{tab:outex-e2e}).
\end{enumerate}
Appendix~\ref{app:outex-continuum} establishes the necessity of equal weights in Experiment~2 by certifying Assumption~\ref{assump:image} algebraically across the entire interval $\alpha\in[0,1]$.

\paragraph{Base models: dataset, architecture, and training.}
\begin{itemize}
\item Dataset: We use the regenerated Outex TC\_00010-r texture classification benchmark \citep{ojala2002outex}, containing $24$ classes of $128\times128$ grayscale images: $20$ training images per class at $0^\circ$ ($480$ total) and $160$ test images per class across eight rotation angles from $5^\circ$ to $90^\circ$ ($3{,}840$ total). Pixels are standardized using the training-set mean and population standard deviation.
\item Equivariant patch embedding: Eight learned $16\times16$ base filters are rotated and reflected by all eight elements of $D_4$ and applied over an $8\times8$ non-overlapping patch grid, producing $n=64$ tokens of dimension $d_c=64$ (eight copies of the eight-dimensional regular representation of $D_4$). Learned $D_4$-equivariant $8\times8$ positional features are added once at the input $\mat X_0$.
\item Looped attention and head-orbit layouts: A single bias-free, eight-head softmax attention layer $\mat X_{t+1}=\fn B(\mat X_t)$ is applied for $r=2$ calls with head widths $d_k=d_v=8$. Unlike the unscaled synthetic suites, these vision models use standard scaled dot-product attention with logit factor $1/\sqrt{d_k}=1/\sqrt{8}$. After the final call, token features are averaged over all $64$ patches and all eight orientations and passed to a linear classifier. Within the attention layer, $\mat W_{\mathrm Q},\mat W_{\mathrm K},\mat W_{\mathrm V},\mat W_{\mathrm O}$ are built from $D_4$-equivariant group-linear intertwiners acting on the eight regular-representation copies. Assigning heads to left cosets of the trivial stabilizer $\{e\}$, a reflection stabilizer $\{e,s\}$, or the full group $D_4$ yields three head-orbit layouts: one orbit of eight ($1\times8$), two orbits of four ($2\times4$), and eight invariant singletons ($8\times1$).
\item Frozen checkpoints: For each layout, we train three models with seeds $2026\text{--}2028$ (nine checkpoints total) using matched initialization and minibatch order (shuffled with seed $\text{seed}+4000$). At initialization, $\mat W_{\mathrm Q}$ and $\mat W_{\mathrm K}$ share the same uniform weights on $[-1/\sqrt{64},1/\sqrt{64}]$ and update independently thereafter, while $\mat W_{\mathrm V}$ and $\mat W_{\mathrm O}$ start at the identity. Each model has $4{,}824$ trainable parameters and trains for $100$ epochs with cross-entropy loss and AdamW (learning rate $10^{-3}$, weight decay $0.01$, batch size $32$, no augmentation or dropout) using bfloat16 autocast on an RTX A6000 and float32 evaluation, achieving mean test accuracies of $55.89\%$ ($1\times8$), $59.63\%$ ($2\times4$), and $51.31\%$ ($8\times1$).
\end{itemize}

\paragraph{Constructing the reflection drift $\mat T$ and mismatch generator $\mat Z$.}
Given any trained checkpoint with attention layer $\fn B_0$ and total OV $\mat V_0$, let $\fn C=\mat V_0^{-1}\fn B_0$ be its normalized layer. Index the $d_c=64$ channels of each token as $(h,c)\in D_4\times\{0,\dots,7\}$, corresponding to eight copies of the eight-dimensional left regular representation of $D_4=\{e,r,r^2,r^3,s,rs,r^2s,r^3s\}$ (with $r^4=s^2=e$ and $srs=r^{-1}$). For each $g\in D_4$, let $L_g\in\{0,1\}^{8\times 8}$ denote the left regular permutation matrix acting on $\R^8$ by $(L_g\vec v)_h=v_{g^{-1}h}$. For the block matrices below, we list the channels with $c<4$ first and those with $c\ge4$ second, ordering each block by $h$ and then by $c$. The channel action $G(g)\in\{0,1\}^{64\times 64}$ takes the block-diagonal Kronecker form
\[
 G(g)=\operatorname{diag}(L_g\otimes\mat I_4,\;L_g\otimes\mat I_4),
 \qquad (G(g)\vec x)_{h,c}=x_{g^{-1}h,\,c}.
\]
Define the reflection drift $\mat T\in\{0,1\}^{64\times 64}$ and mismatch generator $\mat Z\in\{0,1\}^{64\times 64}$ as channel permutations acting only on the first four copies ($c\in\{0,1,2,3\}$) while fixing the remaining four copies ($c\in\{4,5,6,7\}$) and leaving spatial patch positions untouched:
\[
 \mat T=\operatorname{diag}(L_s\otimes\mat I_4,\;\mat I_8\otimes\mat I_4),
 \qquad
 \mat Z=\operatorname{diag}(L_{r^2}\otimes\mat I_4,\;\mat I_8\otimes\mat I_4).
\]
Since $s^{-1}=s$ and $(r^2)^{-1}=r^2$, their coordinate-wise actions on $\vec x\in\R^{64}$ are
\[
 (\mat T\vec x)_{h,c}=
 \begin{cases}
  x_{sh,\,c}, & c\in\{0,1,2,3\},\\
  x_{h,\,c}, & c\in\{4,5,6,7\},
 \end{cases}
 \qquad
 (\mat Z\vec x)_{h,c}=
 \begin{cases}
  x_{r^2h,\,c}, & c\in\{0,1,2,3\},\\
  x_{h,\,c}, & c\in\{4,5,6,7\}.
 \end{cases}
\]
On each reflected copy $c\in\{0,1,2,3\}$, $L_s$ swaps $(e\leftrightarrow s)$, $(r\leftrightarrow r^3s)$, $(r^2\leftrightarrow r^2s)$, and $(r^3\leftrightarrow rs)$, whereas $L_{r^2}$ swaps $(e\leftrightarrow r^2)$, $(r\leftrightarrow r^3)$, $(s\leftrightarrow r^2s)$, and $(rs\leftrightarrow r^3s)$. Both $\mat T$ and $\mat Z$ are symmetric orthogonal involutions ($\mat T^\top=\mat T$, $\mat Z^\top=\mat Z$, $\mat T^2=\mat Z^2=\mat I_{64}$). Because $sr^ks^as=r^{-k}s^a=r^{2k}r^ks^a$ in $D_4$, conjugating $G(g)$ for $g=r^ks^a$ ($0\le k<4$, $a\in\{0,1\}$) by $\mat T$ reverses rotations on the reflected half of the channels while leaving the other half unchanged:
\[
 \mat T G(g)\mat T=\mat Z^k G(g),\qquad
 \namedset K_2(\mat T)=\langle G(D_4),\mat Z\rangle\cong D_4\times\mathbb Z_2 .
\]
Because $r^2$ lies in the center of $D_4$, $\mat Z$ commutes with all of $G(D_4)$ yet lies outside it. Both calls still permute spatial patches identically, while their channel actions disagree on precisely the four group elements with odd $k$ (the quarter-turns $r,r^3$ and the diagonal reflections $rs,r^3s$).

\paragraph{Experiment 1: Frozen interventions and exact head-count certification.}\phantomsection\label{exp:outex-frozen}
We construct the four $16$-head frozen interventions of Table~\ref{tab:outex-closure} by replacing $\fn B_0$ with $\fn B=\mat A\fn C_j$, choosing drift $\mat A\in\{\mat I,\mat T\}$ and normalized layer
\[
 \fn C_{\mathrm{dup}}=\tfrac12(\fn C+\fn C),\qquad
 \fn C_{\mathrm{orb}}=\tfrac12(\fn C+\mat Z\fn C\mat Z).
\]
Both terms are fused into a single $16$-head pure self-attention layer (verified against two-branch evaluation to $10^{-10}$), where each eight-head bank carries half the output weight and $\mat A$ is folded directly into the joint output projection. Thus all four variants have $16$ physical heads, total OV $\mat A$, and two calls to the same layer without any refitting. We use the first official test image in each of the $24\times8$ texture-class and acquisition-angle combinations ($192$ images). We apply each $g\in D_4$ to the pixels and write $\mat G_g$ for the resulting patch permutation and channel action $G(g)$ on the embedded tokens. We compare Call~1 with $\mat A\mat G_g\mat A$ and Call~2 with $\mat G_g$, measuring the batch-relative Frobenius error in float64 over all $64$ unpooled tokens.

We verify three properties across all nine checkpoints:
\begin{itemize}
\item Call-1 transport always holds: Because both $\fn C_{\mathrm{dup}}$ and $\fn C_{\mathrm{orb}}$ commute with $G(D_4)$, the first call intertwines $G(g)$ and $\mat A G(g)\mat A$. The maximum measured error is below $4\times10^{-15}$ (Table~\ref{tab:outex-closure}).
\item Odd-$k$ errors at Call~2: Under drift $\mat T$ with $\fn C_{\mathrm{dup}}$, the errors for all four even-$k$ elements stay below $5\times10^{-15}$, whereas every odd-$k$ element breaks equivariance at every checkpoint, with relative errors spanning $5.40\times10^{-4}$ to $0.570$ across layouts (Figure~\ref{fig:outex-actions} and Table~\ref{tab:outex-layout}). Averaging with $\mat Z\fn C\mat Z$ ensures $\fn C_{\mathrm{orb}}$ commutes with $\mat Z$, restoring Call-2 equivariance below $4\times10^{-15}$ for all eight symmetries by the sufficiency direction of Theorem~\ref{thm:loop}.
\item Exact head-count certification ($N=8$ vs.\ $N=16$): To certify the minimum head counts in Table~\ref{tab:outex-closure} without floating-point ambiguity, we interpret each stored float32 weight as an exact dyadic rational, omit the common $1/\sqrt{8}$ scaling factor, verify the score permutations exactly on integer numerators, and reduce modulo the prime $65537$. Nonzero residues certify across all nine checkpoints that $\det\mat V_0\ne0$, all eight learned scores carry nonzero OVs, and all sixteen scores (the eight originals and their $\mat Z$-conjugates) are pairwise distinct. Because multiplying by $\mat V_0^{-1}$ and $\mat A$ preserves OV ranks and $d_v=8$, every active score has OV rank $1\le k\le 8$, so Theorem~\ref{thm:budget} assigns $\lceil k/d_v\rceil=1$ head per active score. Duplicating the bank leaves the eight aggregate OVs unchanged, whereas adding $\mat Z$-partners doubles the orbit sizes under $\namedset K_2(\mat T)$ to $1\times16$, $2\times8$, and $8\times2$. Since $\mat I^2=\mat T^2=\mat I$, Corollary~\ref{cor:depth-inv} guarantees that $N=8$ (duplicated) and $N=16$ (partners) are the exact minimum head counts of the full endpoint maps on all token sequences, even without invoking Assumption~\ref{assump:image}.
\end{itemize}

\begin{figure}[H]
\centering
\includegraphics[width=.45\textwidth]{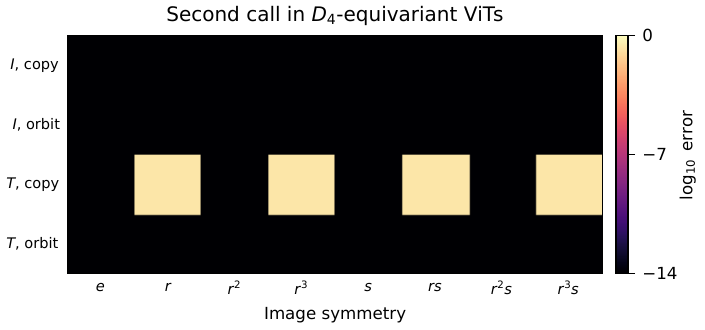}
\caption{Median second-call equivariance error for the eight $D_4$ image symmetries over all nine Outex checkpoints, with a display floor of $10^{-14}$. The duplicated bank under drift $\mat T$ breaks equivariance under the two quarter-turns and two diagonal reflections. The partner bank restores it.}\label{fig:outex-actions}
\end{figure}

\begin{table}[htbp]
\centering\footnotesize
\caption{Per-layout breakdown of Call-2 max relative Frobenius error over $D_4$ on 192 Outex test images under total OV $\mat T$ (float64). Non-trivial head orbits ($1{\times}8$, $2{\times}4$) exhibit large defects under the duplicated bank, while individually $D_4$-invariant singletons ($8{\times}1$) still show strictly nonzero defects ($>5\times10^{-4}$) that vanish to machine precision with orbit partners.}
\label{tab:outex-layout}
\setlength{\tabcolsep}{4pt}
\begin{tabular}{@{}l rrr rrr@{}}
\toprule
& \multicolumn{3}{c}{Duplicated bank ($N=8$)} & \multicolumn{3}{c}{Orbit partners ($N=16$)}\\
\cmidrule(lr){2-4}\cmidrule(lr){5-7}
Head layout & Seed 2026 & Seed 2027 & Seed 2028 & Seed 2026 & Seed 2027 & Seed 2028\\
\midrule
One orbit of eight ($1{\times}8$) & $0.293$ & $0.570$ & $0.470$ & $3.37{\times}10^{-15}$ & $3.06{\times}10^{-15}$ & $3.14{\times}10^{-15}$\\
Two orbits of four ($2{\times}4$) & $0.150$ & $0.280$ & $0.197$ & $2.25{\times}10^{-15}$ & $2.17{\times}10^{-15}$ & $2.34{\times}10^{-15}$\\
Eight singletons ($8{\times}1$) & $8.93{\times}10^{-4}$ & $5.40{\times}10^{-4}$ & $6.16{\times}10^{-4}$ & $1.99{\times}10^{-15}$ & $1.60{\times}10^{-15}$ & $2.04{\times}10^{-15}$\\
\bottomrule
\end{tabular}
\end{table}

\paragraph{Experiment 2: OV balance sweep at fixed score support.}\phantomsection\label{exp:outex-balance}
Having all sixteen scores present is not enough on its own: Theorem~\ref{thm:loop} also requires the OV covariance relation~\eqref{eq:normalized}. To isolate this condition at fixed score support, we sweep the output weight $\alpha\in[0,1]$ placed on the $\mat Z$-partner bank:
\begin{equation}
 \fn C_\alpha=(1-\alpha)\fn C+\alpha\mat Z\fn C\mat Z,\qquad
 \fn B_\alpha=\mat T\fn C_\alpha ,
 \label{eq:outex-balance}
\end{equation}
with two-call endpoint $\fn F_\alpha=\fn B_\alpha^{\circ2}$. Whenever $0<\alpha<1$, all sixteen scores remain active ($N=16$), dropping to $N=8$ only at $\alpha\in\{0,1\}$. Since conjugation by $\mat Z$ swaps the two disjoint banks and their OVs are nonzero,~\eqref{eq:normalized} holds if and only if $1-\alpha=\alpha$, i.e., $\alpha=1/2$. Combined with the continuum verification of Assumption~\ref{assump:image} in Appendix~\ref{app:outex-continuum}, Theorem~\ref{thm:loop} applies in both directions:

\begin{corollary}[OV balance for two-call $D_4$ equivariance]\label{cor:outex-balance}
For each of the nine checkpoints and every $\alpha\in[0,1]$, $\fn B_\alpha^{\circ2}$ is $D_4$-equivariant on all patch sequences if and only if $\alpha=1/2$.
\end{corollary}

Let $z=\fn B_\alpha(\mat X)$ denote the first-call state. For $g=r^ks^a$, the first call maps $\mat G_g\mat X$ to $\mat T\mat G_g\mat T z=\mat Z^k\mat G_g z$. Since $\fn C_\alpha$ commutes with $\mat G_g$, applying $\fn B_\alpha=\mat T\fn C_\alpha$ a second time gives the endpoint equivariance defect
\[
 D_g=\fn F_\alpha(\mat G_g\mat X)-\mat G_g\fn F_\alpha(\mat X)
 =\mat T\mat G_g\bigl[\fn C_\alpha(\mat Z^k z)-\mat Z^k\fn C_\alpha(z)\bigr].
\]
For even $k$, $\mat Z^k=\mat I$ and $D_g=0$. For odd $k$, conjugation by $\mat Z^k=\mat Z$ exchanges the two banks in $\fn C_\alpha$, so the defect simplifies to
\begin{equation}
 D_g=(1-2\alpha)\mat T\mat G_g
       \bigl[\fn C(\mat Z z)-\mat Z\fn C(z)\bigr].
 \label{eq:outex-defect}
\end{equation}
Since $\mat T\mat G_g$ is orthogonal, the four odd-$k$ defects have identical norms for each image and each $\alpha$. The bracket in~\eqref{eq:outex-defect} also depends on $\alpha$ through $z=\fn B_\alpha(\mat X)$. Thus the defect is $O(|1-2\alpha|)$ near balance, with a nonzero linear term whenever the bracket is nonzero at $\alpha=1/2$.

\begin{table}[htbp]
\centering\footnotesize
\caption{The partner bank receives OV weight $\alpha$ at fixed scores. The minimum head count is $N$. Entries summarize nine checkpoints' maximum relative endpoint errors over the four odd-$k$ symmetries on 192 Outex test images.}
\label{tab:outex-balance}
\setlength{\tabcolsep}{3pt}
\begin{tabular}{@{}ccrrr@{}}
\toprule
Partner weight $\alpha$ & $N$ & Min. & Median & Max.\\
\midrule
$0$ & 8 & $5.40{\times}10^{-4}$ & $0.197$ & $0.57$\\
$1/4$ & 16 & $2.54{\times}10^{-4}$ & $0.0804$ & $0.252$\\
$3/8$ & 16 & $1.31{\times}10^{-4}$ & $0.0367$ & $0.115$\\
$7/16$ & 16 & $6.65{\times}10^{-5}$ & $0.0177$ & $0.055$\\
$1/2$ & 16 & $1.55{\times}10^{-15}$ & $2.25{\times}10^{-15}$ & $3.35{\times}10^{-15}$\\
$9/16$ & 16 & $6.73{\times}10^{-5}$ & $0.0162$ & $0.0496$\\
$5/8$ & 16 & $1.33{\times}10^{-4}$ & $0.0337$ & $0.0942$\\
$3/4$ & 16 & $2.53{\times}10^{-4}$ & $0.084$ & $0.173$\\
$1$ & 8 & $4.60{\times}10^{-4}$ & $0.192$ & $0.369$\\
\bottomrule
\end{tabular}
\end{table}

We vary the weight without refitting (Table~\ref{tab:outex-balance}). At $\alpha=0$ and $\alpha=1/2$, the errors agree with those for the duplicate and balanced banks, respectively, in Table~\ref{tab:outex-closure}.
\begin{itemize}
\item Sharp minimum at $\alpha=1/2$: Shifting just $1/16$ of the OV weight away from $\alpha=1/2$ raises the median error from $2.25\times10^{-15}$ to $0.0177$ ($\alpha=7/16$) or $0.0162$ ($\alpha=9/16$), even though all sixteen scores remain active.
\item Agreement with the analytical defect: At each checkpoint and weight, the four odd-$k$ batch-relative errors agree to within $9.0\times10^{-16}$. We independently evaluate~\eqref{eq:outex-defect} using the original eight-head $\fn C$ on $z$ and $\mat Z z$. On every image, the residual between the measured and predicted defect vectors is below $3.6\times10^{-14}$ times the endpoint norm.
\end{itemize}

\paragraph{Experiment 3: Readouts beyond two calls.}\phantomsection\label{exp:outex-readouts}
We embed each transformed image once and record the state after each of six calls to the balanced layer $\fn B_{1/2}$. Theorem~\ref{thm:loop} gives the transported action $\mat T^j\mat G_g\mat T^{-j}$ at depth $j$. Across $j=1,\dots,6$, all eight symmetries and all nine checkpoints, the maximum batch-relative error is $4.60\times10^{-14}$. Since $\mat T^2=\mat I$, the original action returns at depths $2$, $4$ and $6$, by Theorem~\ref{thm:loop}.

\paragraph{Experiment 4: End-to-end training under non-commuting drift.}\phantomsection\label{exp:outex-training}
We test whether training from scratch can compensate for a non-commuting drift $\mat T$ without partner tying. We train $36$ two-call vision transformers across all three head layouts, seeds $2026\text{--}2028$, and four architectural arms. On every forward pass, each model computes the differentiable normalization $\fn C_0=\mat V_0^{-1}\fn B_0$ of its learned $D_4$-equivariant eight-head layer ($\mat V_0=\mat W_{\mathrm O}\mat W_{\mathrm V}$):
\begin{itemize}
\item \textnormal{identity\_8h} ($4{,}824$ params): single eight-head bank $\fn C_0$ with identity drift $\mat I$.
\item \textnormal{drift\_8h} ($4{,}824$ params): single eight-head bank $\mat T\fn C_0$ with reflection drift $\mat T$.
\item \textnormal{drift\_free\_16h} ($6{,}872$ params): two independently parameterized $D_4$-equivariant eight-head banks $\mat T(\fn C_1+\fn C_2)/2$ (16 physical heads, untied).
\item \textnormal{drift\_closed\_16h} ($4{,}824$ params): symmetry-closed tied-partner layer $\mat T(\fn C_0+\mat Z\fn C_0\mat Z)/2$ (16 physical heads, no extra trainable parameters).
\end{itemize}
All $36$ runs train for $100$ epochs in float32 on CPU with AdamW (learning rate $10^{-3}$, weight decay $0.01$, batch size $32$, no augmentation). Table~\ref{tab:outex-e2e} reports the results for each layout.
\begin{itemize}
\item Untied training breaks Call-2 equivariance: Both \textnormal{drift\_8h} and \textnormal{drift\_free\_16h} lose second-call equivariance under odd-$k$ symmetries in all three layouts, even with $6{,}872$ trainable parameters in the untied $16$-head model.
\item Downstream rotation flips: Under exact $90^\circ$ pixel rotations, both untied drift arms exhibit prediction flips in the $1\times8$ ($15.49\%$ and $12.99\%$) and $2\times4$ ($7.52\%$ and $1.79\%$) layouts; in $8\times1$, we observe no flips with eight heads and one flip ($0.01\%$) with sixteen untied heads across the three seeds.
\item Tied partners: \textnormal{drift\_closed\_16h} keeps the maximum odd-$k$ Call-2 error below $9\times10^{-15}$ and eliminates rotation flips ($0.00\%$) across all layouts and seeds while keeping the same $4{,}824$ parameter count as the eight-head models.
\end{itemize}

\begin{table}[htbp]
\centering\scriptsize
\setlength{\tabcolsep}{3.5pt}
\caption{End-to-end training on Outex. We average accuracy and prediction flip rates over three seeds. Test accuracy and flips under $90^\circ$ pixel rotation use all 3,840 images. The $90^\circ$ accuracy uses images acquired at that angle. We measure unpooled equivariance errors in float64 on the 192 images from Table~\ref{tab:outex-closure}. Call-1 max is the maximum over all eight symmetries and three seeds. Call-2 odd range gives the range across seeds of the maximum over the four odd-$k$ symmetries.}
\label{tab:outex-e2e}
\resizebox{\textwidth}{!}{\begin{tabular}{@{}l l r r r r r r@{}}
\toprule
Layout & Arm (total OV) & Params & Test Acc & $90^\circ$ Acc & $90^\circ$ Flip & Call-1 max & Call-2 odd range\\
\midrule
$1{\times}8$ & \textnormal{identity\_8h} ($\mat I$) & 4,824 & $56.70\%$ & $69.65\%$ & $0.00\%$ & $6.77{\times}10^{-15}$ & $[7.96{\times}10^{-15},\,1.11{\times}10^{-14}]$\\
$1{\times}8$ & \textnormal{drift\_8h} ($\mat T$) & 4,824 & $57.98\%$ & $68.33\%$ & $15.49\%$ & $5.23{\times}10^{-15}$ & $[0.212,\,0.289]$\\
$1{\times}8$ & \textnormal{drift\_free\_16h} ($\mat T$) & 6,872 & $54.47\%$ & $70.56\%$ & $12.99\%$ & $4.19{\times}10^{-15}$ & $[0.130,\,0.244]$\\
$1{\times}8$ & \textnormal{drift\_closed\_16h} ($\mat T$) & 4,824 & $48.86\%$ & $66.39\%$ & $0.00\%$ & $6.37{\times}10^{-15}$ & $[6.58{\times}10^{-15},\,8.95{\times}10^{-15}]$\\
\midrule
$2{\times}4$ & \textnormal{identity\_8h} ($\mat I$) & 4,824 & $55.24\%$ & $61.74\%$ & $0.00\%$ & $8.28{\times}10^{-15}$ & $[5.24{\times}10^{-15},\,6.34{\times}10^{-15}]$\\
$2{\times}4$ & \textnormal{drift\_8h} ($\mat T$) & 4,824 & $58.40\%$ & $67.99\%$ & $7.52\%$ & $4.88{\times}10^{-15}$ & $[0.121,\,0.233]$\\
$2{\times}4$ & \textnormal{drift\_free\_16h} ($\mat T$) & 6,872 & $58.26\%$ & $66.88\%$ & $1.79\%$ & $4.72{\times}10^{-15}$ & $[0.0775,\,0.0809]$\\
$2{\times}4$ & \textnormal{drift\_closed\_16h} ($\mat T$) & 4,824 & $55.91\%$ & $62.22\%$ & $0.00\%$ & $3.72{\times}10^{-15}$ & $[3.61{\times}10^{-15},\,7.49{\times}10^{-15}]$\\
\midrule
$8{\times}1$ & \textnormal{identity\_8h} ($\mat I$) & 4,824 & $49.40\%$ & $52.57\%$ & $0.00\%$ & $2.10{\times}10^{-15}$ & $[2.74{\times}10^{-15},\,4.35{\times}10^{-15}]$\\
$8{\times}1$ & \textnormal{drift\_8h} ($\mat T$) & 4,824 & $49.47\%$ & $51.53\%$ & $0.00\%$ & $2.08{\times}10^{-15}$ & $[3.28{\times}10^{-5},\,3.19{\times}10^{-4}]$\\
$8{\times}1$ & \textnormal{drift\_free\_16h} ($\mat T$) & 6,872 & $55.40\%$ & $56.74\%$ & $0.01\%$ & $2.85{\times}10^{-15}$ & $[3.73{\times}10^{-5},\,1.31{\times}10^{-4}]$\\
$8{\times}1$ & \textnormal{drift\_closed\_16h} ($\mat T$) & 4,824 & $55.00\%$ & $59.65\%$ & $0.00\%$ & $2.20{\times}10^{-15}$ & $[2.33{\times}10^{-15},\,2.94{\times}10^{-15}]$\\
\bottomrule
\end{tabular}}
\end{table}

\subsubsection{Certifying equivariance across the weight interval}\label{app:outex-continuum}
To establish the ``only if'' direction of Corollary~\ref{cor:outex-balance}, we must certify that every layer $\fn B_\alpha$ in~\eqref{eq:outex-balance} satisfies Assumption~\ref{assump:image} on the $128$-dimensional subspace $\namedset X_2$ for all $\alpha\in[0,1]$, across all nine frozen checkpoints. Since spatial patch permutations commute with pure self-attention and left composition with the invertible matrix $\mat T$ preserves relative openness on $\namedset X_2$, it suffices to apply the Jacobian test~\eqref{eq:relative-derivative} directly to $\fn C_\alpha$, whose OV matrices sum to $\mat I$ for every $\alpha$.

\paragraph{Three-step exact algebraic certification.}
\begin{enumerate}
\item Form a determinant polynomial to test Assumption~\ref{assump:image}: For a checkpoint's original normalized layer $\fn C$, define the cubic map $H(v)=\sum_h(v^\top\mat M_h v)\mat U_h v$ and its Jacobian $J(w)=\mathrm DH(w)$. The partner bank $\mat Z\fn C\mat Z$ has cubic $\mat Z H(\mat Z v)$, so taking the Jacobian determinant of the combined cubic of $\fn C_\alpha$ at any test direction $w\in\R^{64}$ yields a univariate polynomial of degree at most $64$:
\[
 p_w(\alpha)=\det\!\left((1-\alpha)J(w)+\alpha\mat Z J(\mat Z w)\mat Z\right),\qquad \deg p_w\le64.
\]
By~\eqref{eq:relative-derivative}, if $p_{w_1}(\alpha)$ and $p_{w_2}(\alpha)$ never vanish simultaneously for two directions $w_1,w_2$, then at every $\alpha\in[0,1]$ at least one of $(0,\varepsilon w_1)$ or $(0,\varepsilon w_2)$ has an invertible restricted Jacobian for small $\varepsilon>0$, certifying Assumption~\ref{assump:image}.
\item Reconstruct $p_{w_1},p_{w_2}$ exactly modulo $65537$: We fix two integer directions $w_1,w_2\in\{-9,\dots,9\}^{64}$ (drawn once with NumPy \textnormal{default\_rng(723)} and shared across all nine checkpoints) and omit the common $1/\sqrt{8}$ attention scale, which multiplies each determinant by the same nonzero constant. Because the stored float32 weights are dyadic rationals and $\det\mat V_0\not\equiv 0\pmod{65537}$ for every checkpoint, all coefficients of $p_{w_1}$ and $p_{w_2}$ are rational numbers with denominators invertible modulo $65537$. Evaluating $p_w(\alpha)\bmod 65537$ at the $65$ points $\alpha=0,1,\dots,64$ reconstructs both polynomials exactly in the Newton basis; both have full degree $64$ at every checkpoint.
\item Check the Sylvester resultant: Computing the Sylvester resultant of $(p_{w_1},p_{w_2})$ modulo $65537$ gives nonzero residues for all nine checkpoints:
\end{enumerate}
\begin{center}
\small
\begin{tabular}{lrrr}
\toprule
Head orbits & Seed 2026 & Seed 2027 & Seed 2028\\
\midrule
One orbit of eight & 43589 & 47832 & 30153\\
Two orbits of four & 61060 & 54687 & 38059\\
Eight singletons & 10624 & 62379 & 62891\\
\bottomrule
\end{tabular}
\end{center}
Because every residue is nonzero modulo $65537$, the corresponding rational Sylvester resultants are nonzero as well, so $p_{w_1}$ and $p_{w_2}$ share no common root over $\mathbb C$. This certifies Assumption~\ref{assump:image} for every $\alpha\in[0,1]$. Since $\mat T^2=\mat I$ gives endpoint compatibility and each $\fn C_\alpha$ already commutes with $G(D_4)$, Theorem~\ref{thm:loop} makes commutation with $\mat Z$ both necessary and sufficient for two-call $D_4$-equivariance. As the two disjoint score banks carry nonzero OVs, this holds precisely at $\alpha=1/2$, proving Corollary~\ref{cor:outex-balance}. We record $w_1,w_2$, checkpoint hashes, leading coefficients, and resultants for reproducibility.

\subsection{Holding the teacher's physical width fixed}\label{app:cross-exp}
Theorem~\ref{thm:budget} predicts that the minimum head count of a fixed endpoint is determined solely by its canonical normalized table, regardless of the teacher's physical head count. To isolate this prediction at fixed depth $r=2$, we build two equivariant teachers that both use $H_{\mathrm T}=8$ physical heads and the same drift $\mat V$ from Proposition~\ref{prop:sign} ($p=r=2$, $d_c=3$, $d_k=d_v=1$), yet have different canonical minimum head counts ($N=4$ vs.\ $N=5$).
\begin{enumerate}
\item Four-head students fit the eight-head Teacher~A with median relative test MSE below $10^{-13}$ both with and without the orbit constraint (Table~\ref{tab:cross-width}).
\item On Teacher~B, students restricted to four scores retain a median relative test MSE of $0.0683$ even with ten heads. Students that allow the fifth score and unconstrained students both reach median errors below $10^{-13}$ with five heads (Table~\ref{tab:cross-width}).
\end{enumerate}
Appendix~\ref{app:matched-depths} separately tests depth invariance of $N$ (Corollary~\ref{cor:depth-inv}).

\paragraph{Teacher construction.}
Both teachers have rank-one aggregate OVs at every active score, so at $d_v=1$ Theorem~\ref{thm:budget} sets $N$ equal to the number of active scores:
\begin{itemize}
\item Teacher~A ($N=4$): Uses the four scores $\mat M_{\vec\sigma}$ from~\eqref{eq:cube} with normalized OVs $\mat U_{\mat M_{\vec\sigma}}=\mat M_{\vec\sigma}/4$.
\item Teacher~B ($N=5$): Sets $\boldsymbol\Pi_0=\vec e_0\vec e_0^\top$ and $c=0.6$; scales the $\vec e_0$-component of the four orbit OVs to $(\mat I-c\boldsymbol\Pi_0)\mat M_{\vec\sigma}/4$ (summing to $\mat I-c\boldsymbol\Pi_0$), and adds a fifth score $-1.5\boldsymbol\Pi_0$ with normalized OV $c\boldsymbol\Pi_0$ so that the total normalized OV remains $\mat I$. Because both transported reflections commute with $\boldsymbol\Pi_0$ and fix $-1.5\boldsymbol\Pi_0$, Teacher~B remains equivariant.
\item Realizing both teachers with $H_{\mathrm T}=8$ distinct physical heads: Without changing either function, we assign physical heads $h\in\{0,\dots,7\}$ to the active scores in reversed cyclic order, split each score's aggregate OV using unequal positive weights proportional to $1+h/8$ within each score group, and apply reciprocal gauge rescalings $g_h$ linearly spaced over $[0.7,1.4]$ ($\mat W_{\mathrm Q,h}\leftarrow g_h\mat W_{\mathrm Q,h}$, $\mat W_{\mathrm K,h}\leftarrow \mat W_{\mathrm K,h}/g_h$, $\mat W_{\mathrm V,h}\leftarrow \mat W_{\mathrm V,h}/g_h$, $\mat W_{\mathrm O,h}\leftarrow g_h s_h\mat W_{\mathrm O,h}$, where $s_h$ is head $h$'s normalized OV share). Every physical head is therefore nonzero and distinct in parameter space, even though the canonical tables have only four and five active scores.
\end{itemize}

\paragraph{Student families and matching.}
We compare three student parameterizations trained for $4{,}000+8{,}000=12{,}000$ updates using the two-phase cosine schedule of Appendix~\ref{app:protocol} (teacher labels computed in float64 and cast to float32):
\begin{itemize}
\item Orbit (up to $4$ active scores, $c=0$): Enforces the stage identities by construction while allowing OV splitting across heads. For each sign pair $\vec\sigma$, let $\mat D_{\vec\sigma}=\operatorname{diag}(1,\sigma_1,\sigma_2)$. With learned $\vec a,\vec b,\vec z\in\R^3$ ($\vec z>0$ entrywise) and $\vec w=(1-c,1,1)^\top$, the four-score orbit heads use score $(\mat D_{\vec\sigma}\vec a)(\mat D_{\vec\sigma}\vec b)^\top$ and normalized OV $(\mat D_{\vec\sigma}(\vec w/\vec z))(\mat D_{\vec\sigma}\vec z)^\top/4$ (elementwise division), with $c$ fixed to $0$.
\item Orbit + fixed (up to $5$ active scores): Uses the same four-score orbit while also learning $c$ and a fifth score $\beta\boldsymbol\Pi_0$ carrying normalized OV $c\boldsymbol\Pi_0$. Structured parameters initialize with $\vec a,\vec b\sim\mathrm{Unif}[0.5,1.5]^3$, $\log\vec z\sim\mathcal N(\vec 0,0.4^2\mat I_3)$, $c=0.15$, and $\beta\sim\mathcal N(0,1)$.
\item Free: Learns all four projection matrices independently per head as in Appendix~\ref{app:protocol}.
\end{itemize}
For Figure~\ref{fig:cross-budget}, we match distinct teacher QKs to individual student heads without clustering. We use minimum-cost one-to-one assignment under the normalized Frobenius distance of Appendix~\ref{app:protocol}. We count a match only if the distance is below $0.10$.

\begin{figure}[H]
\centering
\includegraphics[width=.92\textwidth]{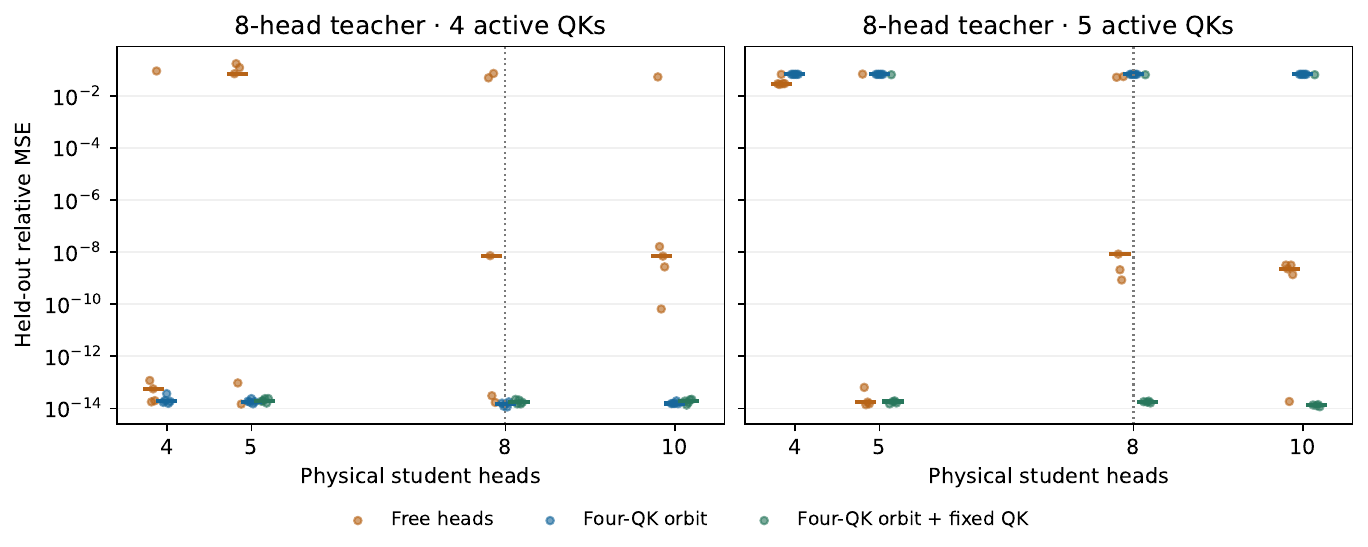}
\caption{Two endpoint functions, each supplied by an eight-head teacher (dotted line). Points show individual seeds and bars show medians after 12,000 updates. For teacher B, a four-score-only student remains equivariant but misses the fixed QK whether it has four, five, eight or ten physical heads. All five free ten-head students find its five QKs.}\label{fig:cross-budget}
\end{figure}

\begin{table}[H]
\centering\small
\caption{Endpoint regression at depth two with two eight-head teachers. We report median relative MSE over five seeds after 12,000 updates. Orbit students use four scores, and Orbit + fixed also allows a score fixed by both flips.}\label{tab:cross-width}
\begin{tabular}{r l r r @{\qquad} r l r r}
\toprule
$H$ & Score family & Teacher A & Teacher B & $H$ & Score family & Teacher A & Teacher B\\
\midrule
4 & Orbit & $1.85\times10^{-14}$ & 0.0683
 & 4 & Free & $5.62\times10^{-14}$ & 0.0300\\
5 & Orbit & $1.80\times10^{-14}$ & 0.0683
 & 5 & Free & 0.0716 & $1.73\times10^{-14}$\\
5 & Orbit + fixed & $1.95\times10^{-14}$ & $1.83\times10^{-14}$
 & 8 & Free & $7.34\times10^{-9}$ & $8.44\times10^{-9}$\\
8 & Orbit & $1.44\times10^{-14}$ & 0.0683
 & 10 & Free & $7.09\times10^{-9}$ & $2.28\times10^{-9}$\\
8 & Orbit + fixed & $1.71\times10^{-14}$ & $1.80\times10^{-14}$ &&&&\\
10 & Orbit & $1.54\times10^{-14}$ & 0.0683 &&&&\\
10 & Orbit + fixed & $1.90\times10^{-14}$ & $1.35\times10^{-14}$ &&&&\\
\bottomrule
\end{tabular}
\end{table}

\paragraph{Results.}
Table~\ref{tab:cross-width} and Figure~\ref{fig:cross-budget} compare the three student families on each teacher.
\begin{itemize}
\item Compression on Teacher~A ($N=4$): Both the four-head Orbit student ($1.85\times10^{-14}$) and the four-head Free student ($5.62\times10^{-14}$) fit Teacher~A to near machine precision despite the teacher having eight physical heads. The Orbit + fixed family also fits Teacher~A, with $|c|<1.4\times10^{-7}$ across all seeds and head budgets.
\item Plateau without the fifth score on Teacher~B ($N=5$): The Orbit family plateaus at $0.0683$ relative MSE even at $H=8$ or $H=10$ heads (while staying equivariant, with median $\epsilon_2=1.83\times10^{-7}$ at $H=8$), because extra physical heads on the four-score orbit cannot supply the missing fixed score.
\item Sharp threshold at $H=5$: Allowing the fixed score drops median error to $1.83\times10^{-14}$ at $H=5$ and $1.35\times10^{-14}$ at $H=10$ (worst seed $0.066$). Freely parameterized students likewise drop sharply at $H=5$ ($1.73\times10^{-14}$; at $H=10$, the five seeds span $1.8\times10^{-14}$ to $3.2\times10^{-9}$ and all five locate all five teacher QKs).
\end{itemize}

\subsection{Exponential sign-flip budgets and stage actions}\label{app:flip-exp}
Fix the cyclic drift that transports the input reflection across $p$ coordinates in $r=p$ calls. Under Assumption~\ref{assump:image}, Proposition~\ref{prop:sign} forces an equivariant loop with the all-plus score active to have all $2^p$ scores in its orbit active. Our teacher attains this bound with rank-one normalized OVs. At $d_k=d_v=1$, Theorem~\ref{thm:budget} gives an exact minimum of $N=2^p$ heads for its endpoint, even when the drift is free to vary. Theorem~\ref{thm:loop-id} identifies $\fn C$ and $\mat V^r$ from the endpoint, while $\mat V$ itself can vary across realizations.

We test both predictions with freely parameterized students trained from endpoint outputs alone.
\begin{enumerate}
\item In \hyperref[exp:flip-threshold]{Experiment~1}, median relative test MSE drops sharply from $H=N-1$ to $H=N$ for both $p=2$ and $p=3$. At $H=N$, students recover all $N$ scores in four of five runs for $p=2$ and all five for $p=3$ (Table~\ref{tab:free-budgets}).
\item In \hyperref[exp:flip-drift]{Experiment~2}, successful four-head students at $p=2$ learn two distinct patterns of stage actions. Replacing the teacher's cyclic drift with $\mat I$ preserves its endpoint and minimum head count $N=2^p$.
\end{enumerate}
The two cases, $p=2$ ($d_c=3$) and $p=3$ ($d_c=4$), differ in both dimension and target endpoint. The comparison therefore measures orbit growth across problems, with a different target at each depth.

\paragraph{Experiment 1: Threshold-width regression at $p=2$ and $p=3$.}\phantomsection\label{exp:flip-threshold}
We train freely parameterized bias-free students at depth $r=p$ and widths $H\in\{N-1,N,N+1\}$ under the five-seed protocol of Appendix~\ref{app:protocol}. We measure held-out relative MSE after $4{,}000$ and $12{,}000$ updates. At the threshold width ($H=N$), we count how many runs recover all $N$ teacher scores using the clustering and Hungarian matching in Appendix~\ref{app:protocol}.

\begin{table}[H]
\centering\small
\caption{Free sign-flip students. $N=2^p$ is the exact teacher minimum. Entries are median held-out relative MSE over five initializations. The final column counts threshold-width runs recovering all $N$ teacher QKs after 12,000 updates.}\label{tab:free-budgets}
\begin{tabular}{c c rrr rrr c}
\toprule
& &\multicolumn{3}{c}{4,000 updates}&\multicolumn{3}{c}{12,000 updates}&All QKs\\
$p$&$N$&$N-1$&$N$&$N+1$&$N-1$&$N$&$N+1$&at $N$\\
\midrule
2&4 &0.130&$7.36\times10^{-9}$&0.0718&0.130&$2.77\times10^{-14}$&0.0716&4/5\\
3&8 &0.0163&0.0168&$1.98\times10^{-7}$&0.0163&$3.04\times10^{-11}$&$5.38\times10^{-10}$&5/5\\
\bottomrule
\end{tabular}
\end{table}

Table~\ref{tab:free-budgets} shows how the test error changes around the exact minimum $N=2^p$:
\begin{itemize}
\item Sharp drop at $H=N$: After $12{,}000$ updates, median relative MSE drops from $0.130$ ($H=3$) to $2.77\times10^{-14}$ ($H=4$) at $p=2$, and from $0.0163$ ($H=7$) to $3.04\times10^{-11}$ ($H=8$) at $p=3$.
\item Full score recovery: At threshold width $H=N$, $4/5$ seeds at $p=2$ and $5/5$ seeds at $p=3$ recover all $N$ teacher scores (at $p=3$, all $5/5$ nine-head runs also recover all eight teacher scores). At $p=2, H=N+1$, the median error of $0.0716$ reflects variability in fitting with Adam. A five-head student can represent any four-head solution by setting the fifth OV to zero.
\end{itemize}

\paragraph{Experiment 2: Learned drifts, stage actions, and identity-drift equivalence.}\phantomsection\label{exp:flip-drift}
After $4{,}000$ updates at $p=2$ and $H=4$, the four successful runs recover all four teacher scores with matched normalized-OV relative Frobenius error between $1.9\times10^{-5}$ and $3.9\times10^{-4}$. All three tolerances give the same two stage-orbit patterns for these four runs (Figure~\ref{fig:learned-stages}):
\begin{itemize}
\item Commuting-drift pattern (seeds $2026\text{--}2028$): The learned drift $\widetilde{\mat V}$ approximately commutes with the input reflection ($\widetilde{\mat V}\mat S_1\widetilde{\mat V}^{-1}\approx\mat S_1$), so both calls induce the same permutation of the four scores, splitting them into two orbits of size two.
\item Cyclic-transport pattern (seed $2029$): Even though $\widetilde{\mat V}$ differs from the teacher's coordinate swap, $\widetilde{\mat V}\mat S_1\widetilde{\mat V}^{-1}\approx\mat S_2$. As in the teacher, the two calls flip different signs in $\vec\sigma$, linking all four scores into one orbit.
\item Exact identity-drift equivalence: Because the cyclic shift $\mat V$ permutes the teacher's sign table, it commutes with $\fn C$, and $\mat V^p=\mat I$ gives $(\mat V\fn C)^{\circ p}=\mat V^p\fn C^{\circ p}=\fn C^{\circ p}$. Replacing $\mat V\fn C$ by $\fn C$ (identity drift) therefore preserves both the endpoint and the minimum head count $N=2^p$ while keeping the input reflection fixed at every stage. Checked in float64 on $64$ Gaussian triples, the two realizations agree to $1.43\times10^{-16}$ ($p=2$) and $2.47\times10^{-16}$ ($p=3$).
\end{itemize}

\begin{figure}[H]
\centering
\includegraphics[width=\textwidth]{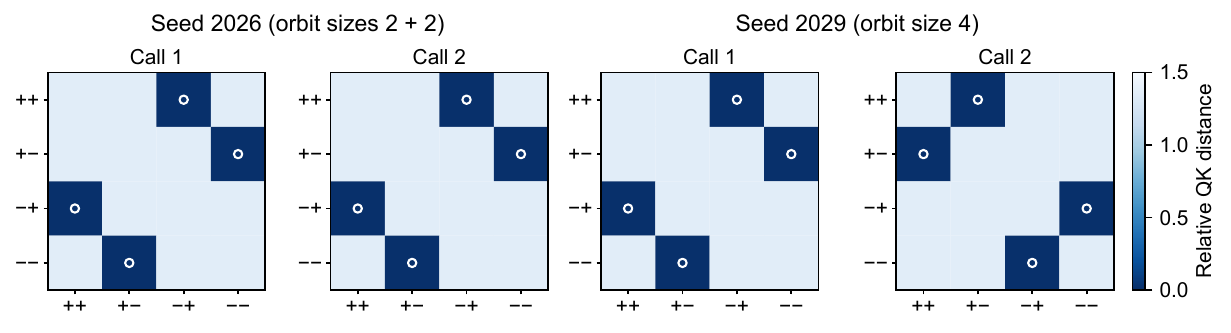}
\caption{Learned stage actions at $p=2$, $H=4$, after 4,000 updates. Rows identify source QKs in teacher coordinates and columns identify candidate destination QKs. Circles mark the assigned pairs. Seeds 2026--2028 give two orbits of size two (left pair), while seed 2029 gives one orbit of size four (right pair). Seed 2030 has relative MSE $0.0915$ and matches $0$, $1$, and $1$ teacher scores at tolerances $0.05$, $0.10$, and $0.20$, respectively.}\label{fig:learned-stages}
\end{figure}

\subsection{Full-bias regression}\label{app:new-exp}
Theorems~\ref{thm:bias-extract}, \ref{thm:bias-transport}, and~\ref{thm:bias-budget} extend our identification, symmetry-transport, and minimum-head-count results to layers with query, key, value, and output biases. In this setting, each head's effective score is the pair $\overline{\mat M}_h=(\mat M_h,\vec c_h)$ with $\vec c_h=\mat W_{\mathrm K,h}^\top\vec b_{\mathrm Q,h}$, and realizing a score pair at query/key width $d_k$ requires the augmented matrix $[\mat M;\vec c^\top]$ to have rank at most $d_k$.

Two regression experiments test the effects of biases on score rank and head count.
\begin{enumerate}
\item In \hyperref[exp:bias-rank]{Experiment~1}, the matrix score has rank one and the augmented score has rank two. None of the five runs recovers the score pair at $d_k=1$, and all five recover it at $d_k=2$.
\item In \hyperref[exp:bias-orbit]{Experiment~2}, four distinct key-linear terms force $N=4$ even though all heads share one matrix score. Students recover all four pairs in $0/5$, $3/5$, and $4/5$ runs at $H=3,4,5$, respectively (Table~\ref{tab:new-summary}).
\end{enumerate}

\paragraph{Shared biased-regression protocol.}
Both suites follow the three-token protocol of Appendix~\ref{app:protocol} with five seeds ($2026\text{--}2030$) and batch size $64$. We train with Adam and a single cosine learning-rate decay from $10^{-2}$ to $10^{-4}$ over the full run. We use float32 for evaluation on $4{,}096$ test triples and float64 for complete-linkage clustering of the score pairs $\overline{\mat M}_h=(\mat M_h,\vec c_h)$ at tolerance $0.10$ (filtering clusters whose aggregate OV norm is at most $10^{-6}$ of the largest). We count a full recovery when a minimum-cost assignment matches every teacher pair to an active cluster mean within tolerance $0.10$. Full-bias students learn all four projections and all four bias vectors, initializing $\vec b_{\mathrm Q,h}\sim\mathcal N(\vec 0,0.5^2\mat I_{d_k})$ to break symmetry at step~$0$. Both teachers use depth $r=2$ and zero net bias.

\paragraph{Experiment 1: Augmented QK rank ($d_k=1$ vs.\ $d_k=2$).}\phantomsection\label{exp:bias-rank}
We set $d_c=2$, $H=1$, and $d_v=2$, training students for $4{,}000$ steps. The teacher has $\mat M=\vec e_1\vec e_1^\top$, $\vec c=\vec e_2$, and $\mat R=\mat V=\mat I_2$. Although $\rank\mat M=1$, stacking $\vec c^\top$ yields $\rank[\mat M;\vec c^\top]=2$, so Theorem~\ref{thm:bias-budget} requires $d_k\ge 2$. As shown in Figure~\ref{fig:bias-exp} and Table~\ref{tab:new-summary}, students with $d_k=1$ achieve a median relative MSE of $0.157$ ($0/5$ full recoveries), whereas increasing to $d_k=2$ drops median relative MSE to $1.90\times10^{-14}$ with $5/5$ full recoveries.

\paragraph{Experiment 2: Query-bias orbit ($H=3,4,5$).}\phantomsection\label{exp:bias-orbit}
We set $d_c=3$, $d_k=2$, and $d_v=1$, training students for $8{,}000$ steps. The drift $\mat V$ fixes $\vec e_0$ and swaps $\vec e_1,\vec e_2$, and all four teacher heads share $\mat M_{\vec\sigma}=\vec e_0\vec e_0^\top$ and $\vec b_{\mathrm Q,\vec\sigma}=(0,1)^\top$. Their key projections give distinct key-linear terms $\vec c_{\vec\sigma}=(0,2\sigma_1,2\sigma_2)^\top$. The heads have OVs $\mat R_{\vec\sigma}=\mat V\vec u_{\vec\sigma}\vec u_{\vec\sigma}^\top/4$ ($\vec\sigma\in\{-1,1\}^2$, $\vec u_{\vec\sigma}$ from~\eqref{eq:cube}). We use $\mat S_1$ as both the input and output action. The stage actions on the scores are $\mat S_1$ and $\mat V\mat S_1\mat V^{-1}=\mat S_2$, flipping $\sigma_1$ and $\sigma_2$, respectively. The four score pairs form one orbit, each with a rank-one OV, so~\eqref{eq:N-bias} gives $N=4$. In Figure~\ref{fig:bias-exp} and Table~\ref{tab:new-summary}, students at $H=3$ fail with median relative MSE $0.0487$ and equivariance error $0.229$ ($0/5$ recoveries), whereas reaching $H=4$ drops median MSE to $2.14\times10^{-13}$ (equivariance error $3.3\times10^{-7}$, $3/5$ full recoveries) and $H=5$ reaches $3.61\times10^{-14}$ ($4/5$ full recoveries).

\begin{figure}[H]
\centering
\includegraphics[width=.45\textwidth]{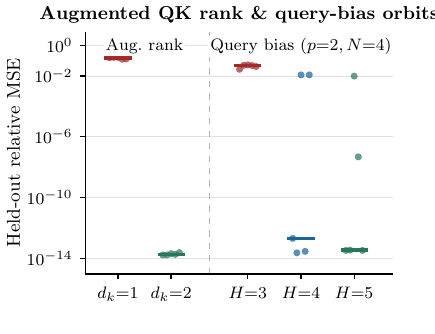}
\caption{Full-bias endpoint regression over five seeds. Bars show medians.
The augmented QK rank test uses $\mat M=\vec e_1\vec e_1^\top$
and $\vec c_h=\vec e_2$, requiring $d_k\geq2$. The query-bias orbit at
$p=2$ has four heads sharing $\mat M=\vec e_0\vec e_0^\top$ with
$\vec c_{\vec\sigma}=(0,2\sigma_1,2\sigma_2)^\top$.}\label{fig:bias-exp}
\end{figure}

\subsubsection{Five-seed summary of biased regression suites}\label{app:practical-exp}
Table~\ref{tab:new-summary} summarizes median and minimum relative test MSE, median equivariance error, and score-pair recovery across the five seeds for both biased regression suites.

\begin{table}[H]
\centering\scriptsize
\setlength{\tabcolsep}{3.5pt}
\caption{Five-seed results for augmented-rank and query-bias orbit regression.}
\label{tab:new-summary}
\resizebox{\textwidth}{!}{\begin{tabular}{@{}l c c c c c c@{}}
\toprule
Suite & Setting & Budget & Med.\ MSE & Min.\ MSE & Med.\ $\epsilon_r$ & Full rec.\\
\midrule
Aug.\ rank & $\rank[\mat{M};\vec c_h^\top]=2$ & $d_k=1,2$ & $0.157\,/\,1.90\text{e-}14$ & $0.126\,/\,1.73\text{e-}14$ & --- & $0/5,\;5/5$\\
Query bias & $p=2$ ($N=4$) & $H=3,4,5$ & $0.0487\,/\,2.14\text{e-}13\,/\,3.61\text{e-}14$ & $0.027\,/\,2.43\text{e-}14\,/\,3.5\text{e-}14$ & $0.229\,/\,3.3\text{e-}7\,/\,2.4\text{e-}7$ & $0/5,\;3/5,\;4/5$\\
\bottomrule
\end{tabular}}
\end{table}

\subsection{Minimum head counts across depths}\label{app:matched-depths}
Theorem~\ref{thm:budget} and Corollary~\ref{cor:depth-inv} establish that when a fixed endpoint with invertible drift admits realizations at multiple depths, every realization shares the same normalized layer $\fn C$ and therefore the same minimum head count $N$ at fixed head widths $(d_k,d_v)$. By Theorem~\ref{thm:loop-id}, multiple depths can occur only when every realization violates Assumption~\ref{assump:image}.

We use the non-idempotent endpoint from Section~\ref{sec:count}.
\begin{enumerate}
\item The \hyperref[app:depth-example]{channel-by-channel calculation} shows that loops with different drifts at depths three and four realize the same non-idempotent endpoint as the lifted teacher on every input.
\item Both loops violate Assumption~\ref{assump:image} because \hyperref[exp:depth-image]{two channels become constant across tokens} after one call. After three calls all four channels are constant, so the extra normalized stage leaves the state unchanged.
\item At $d_k=d_v=1$, the aggregate OV ranks give a minimum of six heads at both depths. Both \hyperref[exp:depth-six]{six-head realizations} match the teacher to relative error below $1.4\times10^{-16}$ on $4{,}096$ triples.
\end{enumerate}

\paragraph{Lifted eight-dimensional ground-truth teacher.}
We generate labels independently of both four-dimensional students using a frozen eight-dimensional, five-head teacher $\fn B_{\mathrm T}$ at higher widths $(d_k,d_v)=(2,4)$. Each eight-dimensional token splits into four two-dimensional channels $(\vec a,\vec b,\vec c,\vec e)$. Writing $\fn G=(\fn A_{-\mat I_2}+\fn A_{\mat I_2})/2$ for two-dimensional self-attention on a single channel and a bar for token averaging broadcast across positions, the teacher's normalized layer maps $(\vec a,\vec b,\vec c,\vec e)$ to $(\bar{\vec a},\fn G(\vec b),\fn G(\vec c),\bar{\vec e})$, followed by a signed permutation sending $(\vec a,\vec b,\vec c,\vec e)\mapsto -(\vec b,\vec c,\vec a,\vec e)$. Here the zero score carries a rank-four OV (averaging $\vec a$ and $\vec e$) and the four nonzero scores $\pm\mat I_2$ on $\vec b$ and $\vec c$ each carry a rank-two OV. To connect this lifted teacher to four-dimensional inputs $\vec u_i=(x_i,y_i,z_i,w_i)^\top$, let $\mat J\in\R^{8\times 4}$ duplicate each coordinate into a two-dimensional pair and let $\mat L=\mat J^\top/2$ average each pair back down; the ground-truth endpoint labels are $\mat L\fn B_{\mathrm T}^{\circ 3}(\mat J\mat X)$.

\phantomsection
\paragraph{Tracing one endpoint through depths three and four.}\label{app:depth-example}
Write $\mat X=[\vec x,\vec y,\vec z,\vec w]^\top\in\R^{4\times n}$ with one row per channel and one column per token. Because $\fn B_{\mathrm T}$ preserves equal-coordinate pairs, the logits on any duplicated pair simplify to $\binom{u}{u}^{\!\top}(\pm\mat I_2)\binom{v}{v}=\pm 2uv$, reducing $\fn G$ to the scalar attention map $\fn f=(\fn A_{-2}+\fn A_2)/2$ and inducing the three-call drift $\mat V_3$ below. We pair $\mat V_3$ with a four-call drift $\mat V_4$ chosen so that both accumulated drifts equal $-\mat I$:
\[
 \mat V_3\mat X=-[\vec y,\vec z,\vec x,\vec w]^\top,\qquad
 \mat V_4\mat X=[\vec y,\vec z,\vec w,-\vec x]^\top,\qquad
 \mat V_3^3=\mat V_4^4=-\mat I.
\]
Let $\bar{\vec u}$ denote the constant sequence whose entries all equal $n^{-1}\sum_{i=1}^n u_i$. Both shared layers $\fn B_3=\mat V_3\fn C$ and $\fn B_4=\mat V_4\fn C$ apply the same normalized layer $\fn C$ before permuting channels:
\[
 \begin{aligned}
 \fn C(\mat X)&=[\bar{\vec x},\fn f(\vec y),\fn f(\vec z),\bar{\vec w}]^\top,\\
 \fn B_3(\mat X)&=-[\fn f(\vec y),\fn f(\vec z),\bar{\vec x},\bar{\vec w}]^\top,\\
 \fn B_4(\mat X)&=[\fn f(\vec y),\fn f(\vec z),\bar{\vec w},-\bar{\vec x}]^\top .
 \end{aligned}
\]
Both $\fn f$ and token averaging are odd functions that fix constant sequences. In both loops, channel $\vec y$ passes through $\fn f$ once and then moves into position $1$, where the next call averages it; channel $\vec z$ passes through position $2$ first and therefore receives two applications of $\fn f$ before averaging. Setting
\[
 \vec a=\bar{\vec x},\qquad \vec b=\overline{\fn f(\vec y)},\qquad
 \vec c=\overline{\fn f(\fn f(\vec z))},\qquad \vec d=\bar{\vec w},
 \qquad \vec q=\fn f(\fn f(\vec z)),
\]
we trace the states across calls:
\[
 \begin{aligned}
 \fn B_3^{\circ2}(\mat X)&=[\vec q,\vec a,\vec b,\vec d]^\top,
 &\fn B_4^{\circ2}(\mat X)&=[\vec q,\vec d,-\vec a,-\vec b]^\top,\\
 \fn B_3^{\circ3}(\mat X)&=-[\vec a,\vec b,\vec c,\vec d]^\top,
 &\fn B_4^{\circ3}(\mat X)&=[\vec d,-\vec a,-\vec b,-\vec c]^\top .
 \end{aligned}
\]
After three calls, every row of $\fn B_4^{\circ 3}(\mat X)$ is already constant across tokens, so the fourth call of $\fn B_4$ leaves $\fn C$ acting as the identity and applies only $\mat V_4$, shifting $\vec d$ to the last row with a minus sign. Both loops therefore realize the same endpoint as the lifted teacher on every input:
\[
 \mat L\fn B_{\mathrm T}^{\circ3}(\mat J\mat X)
 =\fn B_3^{\circ3}(\mat X)
 =\fn B_4^{\circ4}(\mat X)=-[\vec a,\vec b,\vec c,\vec d]^\top .
\]
On any nonzero constant sequence $\mat X$, the common endpoint $\fn F$ satisfies $\fn F(\mat X)=-\mat X$ and hence $\fn F(\fn F(\mat X))=\mat X\ne\fn F(\mat X)$. Thus $\fn F$ is non-idempotent even though its output tokens agree.

\paragraph{Why depth identification fails.}\phantomsection\label{exp:depth-image}
After the first call of $\fn C$, rows $1$ and $4$ are constant across tokens, confining $\fn C(\namedset Y)$ to a proper linear subspace of $\namedset Y$ for both $\namedset Y=\namedset X$ and $\namedset Y=\namedset X_2$. Since both invertible drifts map that subspace to another proper subspace, neither realization satisfies Assumption~\ref{assump:image}. Undoing the drift after three calls yields the same constant state in both loops,
\[
 \mat V_3^{-3}\fn B_3^{\circ3}(\mat X)
 =\mat V_4^{-3}\fn B_4^{\circ3}(\mat X)
 =[\vec a,\vec b,\vec c,\vec d]^\top.
\]
The extra normalized stage $\mat V_4^{-3}\fn C\mat V_4^3$ fixes every reachable constant state, even though its derivative at zero is token averaging rather than the identity on $\namedset X_2$. Thus agreement on reachable states no longer rules out an extra call, while Theorem~\ref{thm:loop-id} and Theorem~\ref{thm:budget} still uniquely pin down $\fn C$ and its minimum head count.

\paragraph{Explicit six-head realization and numerical verification.}\phantomsection\label{exp:depth-six}
We construct minimal width-one ($d_k=d_v=1$) realizations at both depths $s\in\{3,4\}$ and verify them numerically:
\begin{itemize}
\item Six-head construction: Index six heads by $h=(i,a)\in\{(1,0),(4,0),(2,\pm2),(3,\pm2)\}$, setting $\mat W_{\mathrm Q,h}=\mat W_{\mathrm V,h}=\vec e_i^\top$ and $\mat W_{\mathrm K,h}=a\vec e_i^\top$. The two zero-score heads average channels $1$ and $4$, while the two pairs with scores $\pm2\vec e_i\vec e_i^\top$ implement $\fn f$ on channels $2$ and $3$. Taking $\alpha_0=1$ and $\alpha_{\pm 2}=1/2$ gives per-head normalized OVs $\mat U_h=\alpha_a\vec e_i\vec e_i^\top$. Switching between depth $s=3$ and depth $s=4$ changes only the output projections to $\mat W_{\mathrm O,h}=\alpha_a\mat V_s\vec e_i$, giving $\mat R_h=\mat V_s\mat U_h$ and $\sum_h\mat R_h=\mat V_s$.
\item Minimality ($N=6$): The aggregate OV has rank $2$ at score $\mat 0$ and rank $1$ at each of the four nonzero scores, so Theorem~\ref{thm:budget} certifies that $2+4=6$ heads is minimal at both depths.
\item Numerical verification: On $4{,}096$ standard Gaussian test triples in float64 (seed $843145$), both six-head students match the lifted eight-dimensional teacher to relative error below $1.4\times10^{-16}$; after three calls all tokens agree, and the fourth call of $\fn B_4$ acts purely by $\mat V_4$.
\end{itemize}

\subsection{Fixed-depth architecture coverage verification}\label{app:coverage-exp}
By Theorem~\ref{thm:multihead-cover}, the minimum number of architectures
covering all regular depth-$r$ endpoints equivariant under independent
coordinate sign flips is $K_{H,d}N_r(S_{d_c})$.
This count is the product of two discrete choices: a \emph{head configuration}
($K_{H,d}$ choices), which specifies how score blocks pair with normalized OV
blocks and which heads are exchanged by coordinate reflections, and an
admissible \emph{drift permutation} $\pi\in S_{d_c}$ satisfying $\pi^r=1$
($N_r(S_{d_c})$ choices). The theorem splits into two regimes: for $d\ge 2$,
every coordinate reflection fixes every head; for $d=1$, reflections can also
exchange pairs of heads.

We test both cases of Theorem~\ref{thm:multihead-cover} using one
representative per family. We check whether the outputs distinguish
the representatives and whether endpoint queries recover the head
configuration and drift permutation (Theorem~\ref{thm:loop-id}).
\begin{enumerate}
\item At $d=2$, all $180$ representatives in \hyperref[exp:coverage-separation]{Experiment~1} satisfy regularity and pass the equivariance checks. Their outputs on the same $64$ triples distinguish all $16{,}110$ pairs.
\item At $d=1$, \hyperref[exp:coverage-recovery]{Experiment~2} recovers the head configuration and drift permutation of all $780$ representatives from endpoint queries given the depth, candidate scores, allowed OV entries, and drift scales (Table~\ref{tab:width-one}).
\end{enumerate}
These checks apply only to the chosen representatives.
Appendix~\ref{app:multihead-cover} proves the global lower bound
over all real-analytic equivariant architectures and gives a
construction that attains it.

\paragraph{Experiment 1: Exhaustive separation of the $180$ families at $d=2$.}\phantomsection\label{exp:coverage-separation}
For $d_c=4$, $H=d=2$, and $r=2$, Theorem~\ref{thm:multihead-cover} predicts
$K_{2,2}N_2(S_4)=18\times 10=180$ regular analytic families. The $18$ head
configurations come from $3$ partitions of $\{1,2,3,4\}$ into two QK blocks of
size $2$, $3$ partitions into two normalized-OV blocks of size $2$, and $2$
ways to pair QK blocks with OV blocks; the $10$ drift permutations are the
involutions $\pi\in S_4$ with $\pi^2=1$. By Theorem~\ref{thm:loop-id}(ii),
even changing only the QK--OV pairing alters the normalized table and must
therefore yield a different endpoint function.

We build one representative per family
using fixed coordinate-indexed score scales $(1.13,1.47,1.89,2.37)$ and drift
scales $(0.71,1.19,1.63,2.17)$, and verify three properties:
\begin{itemize}
\item Regularity: across all $180$ representatives, the operator
$\mat T^{-1}\mat V^\top\mat T\mat V$ has four distinct eigenvalues with minimum
gap $0.172$.
\item Equivariance: evaluated on $64$ float64 Gaussian triples (seed
$843145$), every representative achieves zero relative equivariance error under
the four generating single-coordinate flips and under all $16$ sign changes.
\item Pairwise separation: comparing all $\binom{180}{2}=16{,}110$ pairs
on the same inputs separates every pair ($16{,}110/16{,}110$), with minimum
pairwise relative Frobenius distance $0.0896$.
\end{itemize}

\paragraph{Experiment 2: Width-one family construction ($d=1$, $780$ families).}\phantomsection\label{exp:coverage-recovery}
In the second case of Theorem~\ref{thm:multihead-cover}, a coordinate
reflection can exchange two heads (Section~\ref{sec:cover-signs}).
We set $d_c=H=4$, $d=1$, and
$\namedset G=\mathbb Z_2^4$. For each exchanged
pair on coordinates $i,j$, we take the orthogonal projectors onto
$(\vec e_i\pm\vec e_j)/\sqrt{2}$ as both scores and normalized OVs, so flipping
either coordinate swaps the two projectors. Each remaining coordinate supplies
one axis score projector and one axis normalized OV projector, which can be
paired in any order. Counting by the number $k$ of exchanged pairs gives
$K_{4,1}=39$ head configurations:
\begin{itemize}
\item $k=0$: $4!=24$ matchings of the four axes;
\item $k=1$: $\binom{4}{2}\cdot 2=12$ ways to choose one exchanged pair and
match the two remaining axes;
\item $k=2$: $3$ ways to partition the four coordinates into two exchanged
pairs.
\end{itemize}
For the drift permutation $\pi\in S_4$ satisfying $\pi^r=1$, there are
$N_1(S_4)=1$ (identity), $N_2(S_4)=10$ (identity, $6$ transpositions, and $3$
disjoint pairs of transpositions), and $N_3(S_4)=9$ (identity and $8$
three-cycles). Multiplying by $K_{4,1}=39$ yields $39$, $390$, and $351$
families at depths $r=1,2,3$ ($780$ total). For each family, we set all biases
to zero and choose $\mat V=\mat P_\pi\operatorname{diag}(0.8,1.0,1.2,1.4)$ with
permutation matrix $\mat P_\pi$. Since $\mat T=\mat I$, $\mat L_0=\mat V^\top\mat V$
has four distinct eigenvalues, confirming regularity.

\paragraph{Two-step black-box recovery.}
We recover the normalized table of $\fn C$ and the drift permutation $\pi$
from endpoint queries for these representatives. We know the depth $r$,
the drift scales, and the $16$ candidate scores ($4$ axis projectors and
$2$ diagonal-line projectors per coordinate plane). We also know that the
normalized OV entries are multiples of $1/2$. The four active scores,
their normalized OVs, and $\pi$ are unknown.
\begin{enumerate}
\item Recover $\mat W$ and the head configuration: querying the endpoint
on four constant basis sequences directly returns the accumulated drift
$\mat W=\mat V^r$. Applying the probe~\eqref{eq:probe} with $\lambda=64$ and
inverting $\mat W$ estimates $\fn C(\mat X)_1$ on $256$ Gaussian triples.
Because $\fn C(\mat X)_1=\sum_{\mat M}\mat U_{\mat M}\fn A_{\mat M}(\mat X)_1$
is linear in the unknown normalized OVs, we recover them via least squares
using a full-column-rank $256\times 64$ design matrix. Every true normalized OV
entry is a multiple of $1/2$, so an entrywise error below $1/4$ guarantees
exact recovery by rounding. The nonzero normalized OVs and their active scores
identify the head configuration (Theorem~\ref{thm:loop-id}(i)--(ii)).
\item Disambiguate the drift permutation $\pi$: knowing $\mat W=\mat V^r$
and $\fn C$ alone can still leave $\pi$ ambiguous. For instance, at depth
$r=3$, the three-cycles $(1\,2\,3)$ and $(1\,3\,2)$ produce the same $\mat V^3$
because each of the first three axes returns to itself scaled by the same
product of three drift scales. Here $Hd_v=d_c$, $\mat V$ is invertible,
and each score is a nonzero orthogonal projector. Proposition~\ref{prop:full-width-image}
therefore gives Assumption~\ref{assump:image}. At depth $3$,
Theorem~\ref{thm:loop-id}(iii) identifies the three stage tables in order.
Their score sums determine $\mat L_0$ and $\mat L_1=\mat V^{-1}\mat L_0\mat V$.
Matching their distinct diagonal entries identifies $\pi$
(Appendix~\ref{app:multihead-cover}). In the finite experiment, we pair
each admissible $\pi$ with the recovered table and select the one whose
endpoint outputs on $16$ fresh triples match the observations within
$10^{-10}$ in Frobenius norm.
\end{enumerate}

\begin{table}[H]
\centering\small
\caption{Width-one recovery by number $k$ of exchanged pairs. We report the largest absolute error in a normalized OV entry before rounding. We divide the Frobenius distance between two outputs by the larger of their norms.}
\label{tab:width-one}
\begin{tabular}{@{}c r rrr r r r@{}}
\toprule
$r$ & Recovered / total & \multicolumn{3}{c}{Recovered by $k$} & Max.\ error & Comparisons & Min.\ distance\\
\cmidrule(lr){3-5}
 & & $0$ & $1$ & $2$ & & &\\
\midrule
1 & 39/39  & 24  & 12  & 3  & $2.14\times10^{-4}$ & 741    & 0.163\\
2 & 390/390 & 240 & 120 & 30 & $1.06\times10^{-4}$ & 75,855 & 0.0545\\
3 & 351/351 & 216 & 108 & 27 & $1.06\times10^{-4}$ & 61,425 & 0.00217\\
\bottomrule
\end{tabular}
\end{table}

Across all three depths, this procedure recovers both the head configuration
and the drift permutation for all $780/780$ representatives with maximum
pre-rounding OV error at most $2.14\times 10^{-4}$ (Table~\ref{tab:width-one}),
and only the true $\pi$ matches within $10^{-10}$. On $64$ separate float64
Gaussian triples (seed $843145$), all $780$ representatives achieve zero
equivariance error under all $16$ sign changes, and every same-depth pair
computes distinct outputs.

\endgroup
\end{document}